\documentclass[11pt]{article}
\usepackage[letterpaper,margin=1in]{geometry}
\usepackage[T1]{fontenc}
\usepackage[utf8]{inputenc}
\usepackage{times}
\usepackage{microtype}
\usepackage{inconsolata}
\usepackage{amsmath,amssymb,amsthm}
\newtheorem{proposition}{Proposition}
\usepackage{booktabs}
\usepackage{multirow}
\usepackage{graphicx}
\usepackage{adjustbox}
\usepackage{tikz}
\usetikzlibrary{arrows.meta,positioning}
\usepackage{pgfplots}
\pgfplotsset{compat=1.17}
\usepackage{algorithm}
\usepackage{algpseudocode}
\newcommand{\maxwide}[1]{\adjustbox{max width=\linewidth}{#1}}
\newcommand{\fitwide}[1]{\adjustbox{max width=\linewidth}{#1}}
\newcommand{\fitcol}[1]{\adjustbox{max width=\linewidth}{#1}}
\newlength{\cw}\AtBeginDocument{\setlength{\cw}{0.62\textwidth}}
\usepackage{natbib}
\usepackage[colorlinks=true,linkcolor=blue!60!black,citecolor=blue!60!black,urlcolor=blue!60!black]{hyperref}

\title{Keep What Will Be Read, Merge What Does Not Conflict:\\Learned KV Cache Compression for Streaming Inference}
\author{Yanxi Xu\\Fudan University\\\texttt{26213090237@m.fudan.edu.cn}}
\date{}
\begin{document}
\maketitle

\begin{abstract}
When text streams into a language model, its KV cache must be compressed before the question is known. A method must decide which tokens stay exact, which others share an entry, and what this entry holds. We let one prediction steer all three: a small scorer predicts how strongly later queries will read each token. The highest-scored tokens stay exact. The others form \emph{conflict groups}: tokens share an entry, neighbours or not, unless their contents differ and both will be read. The same prediction weights them inside the entry. On frozen Qwen3-8B and Llama-3.1-8B at $8\times$ compression, KL to the full cache is 51--78\% lower than with learned cuts (DMC-style), fixed runs (NCA-style) or learned eviction (KVzap), and task scores are on par or higher. At $16\times$, our method still recalls more facts than they do at $8\times$. KL stays lower from $4\times$ to $16\times$ and up to 128K tokens. With our scorer and merger in every layout, conflict groups lower KL by 10--26\% at 8K tokens and raise retrieval recall by 1.7--11.4 points at $16\times$. The $8\times$ gains repeat on 760 new questions. Pass rules were fixed in advance; unmet ones are reported.

\end{abstract}

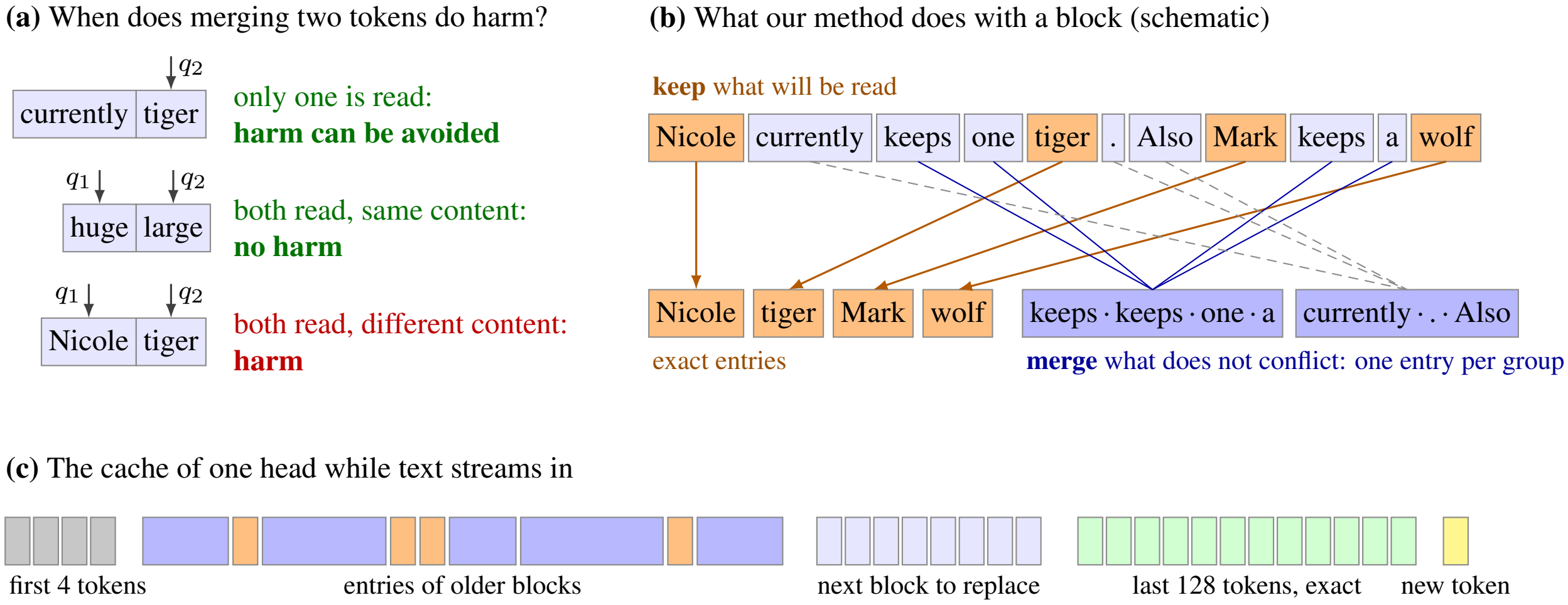
\begin{figure*}[t]
\centering
\begin{tikzpicture}[font=\footnotesize,
  tk/.style={draw=black!45, fill=blue!10, minimum height=0.50cm, inner xsep=2.2pt, inner ysep=0pt, outer sep=0pt, text height=1.5ex, text depth=.45ex},
  ex/.style={tk, fill=orange!50},
  run/.style={tk, fill=blue!28},
  rd/.style={-{Latex[length=1.5mm]}, semithick, black!75},
  small/.style={font=\scriptsize, inner sep=1pt}]
\node[anchor=west, inner sep=0pt] at (0, 1.35) {\textbf{(a)} When does merging two tokens do harm?};
\foreach \y/\l/\r/\one/\verd/\col in {0.35/currently/tiger/0/{only one is read:\\\textbf{harm can be avoided}}/green!45!black, -0.85/huge/large/1/{both read, same content:\\\textbf{no harm}}/green!45!black, -2.05/Nicole/tiger/1/{both read, different content:\\\textbf{harm}}/red!75!black} {
  \node[tk, anchor=east] (L) at (1.38,\y) {\l};
  \node[tk, anchor=west] (R) at (1.38,\y) {\r};
  \ifnum\one=1 \draw[rd] ([yshift=0.36cm]L.north) -- (L.north); \node[small, anchor=east] at ([yshift=0.24cm,xshift=-1pt]L.north) {$q_1$}; \fi
  \draw[rd] ([yshift=0.36cm]R.north) -- (R.north); \node[small, anchor=west] at ([yshift=0.24cm,xshift=1pt]R.north) {$q_2$};
  \node[anchor=west, text=\col, inner sep=0pt, align=left] at (2.40,\y) {\verd};
}
\begin{scope}[xshift=6.78cm]
\node[anchor=west, inner sep=0pt] at (0, 1.35) {\textbf{(b)} What our method does with a block (schematic)};
\node[ex, anchor=west] (a) at (0,0.10) {Nicole};
\node[tk, right=1.5pt of a] (b) {currently};
\node[tk, right=1.5pt of b] (c) {keeps};
\node[tk, right=1.5pt of c] (d) {one};
\node[ex, right=1.5pt of d] (e) {tiger};
\node[tk, right=1.5pt of e] (f) {.};
\node[tk, right=1.5pt of f] (g) {Also};
\node[ex, right=1.5pt of g] (i) {Mark};
\node[tk, right=1.5pt of i] (j) {keeps};
\node[tk, right=1.5pt of j] (k) {a};
\node[ex, right=1.5pt of k] (l) {wolf};
\node[small, orange!60!black, anchor=south west] at ([yshift=3pt]a.north west) {\textbf{keep} what will be read};
\node[ex, anchor=west] (A) at (0,-1.75) {Nicole};
\node[ex, right=3pt of A] (E) {tiger};
\node[ex, right=3pt of E] (I) {Mark};
\node[ex, right=3pt of I] (L2) {wolf};
\node[run, right=9pt of L2] (R1) {keeps\,\textperiodcentered\,keeps\,\textperiodcentered\,one\,\textperiodcentered\,a};
\node[run, right=4pt of R1] (R2) {currently\,\textperiodcentered\,.\,\textperiodcentered\,Also};
\foreach \p/\q in {a/A, e/E, i/I, l/L2} \draw[rd, orange!70!black] (\p.south) -- (\q.north);
\foreach \n in {c,d,j,k} \draw[blue!65!black] (\n.south) -- (R1.north);
\foreach \n in {b,f,g} \draw[black!45, densely dashed] (\n.south) -- (R2.north);
\node[small, orange!60!black, anchor=north west] at ([yshift=-3pt]A.south west) {exact entries};
\node[small, blue!60!black, anchor=north west] at ([yshift=-3pt]R1.south west) {\textbf{merge} what does not conflict: one entry per group};
\end{scope}
\begin{scope}[yshift=-4.15cm]
\node[anchor=west, inner sep=0pt] at (0, 0.75) {\textbf{(c)} The cache of one head while text streams in};
\foreach \i in {0,...,3} \draw[draw=black!45, fill=black!22] (0.30*\i, -0.25) rectangle ++(0.26,0.5);
\foreach \x/\w/\c in {1.45/0.9/blue!28, 2.40/0.26/orange!50, 2.71/1.3/blue!28, 4.06/0.26/orange!50, 4.37/0.26/orange!50, 4.68/0.7/blue!28, 5.43/1.5/blue!28, 6.98/0.26/orange!50, 7.29/0.9/blue!28} \draw[draw=black!45, fill=\c] (\x,-0.25) rectangle ++(\w,0.5);
\foreach \i in {0,...,7} \draw[draw=black!45, fill=blue!10] (8.55+0.30*\i, -0.25) rectangle ++(0.26,0.5);
\foreach \i in {0,...,11} \draw[draw=black!45, fill=green!18] (11.30+0.30*\i, -0.25) rectangle ++(0.26,0.5);
\draw[draw=black!45, fill=yellow!55] (15.15,-0.25) rectangle ++(0.26,0.5);
\node[small, anchor=north west] at (0,-0.32) {first 4 tokens};
\node[small, anchor=north] at (4.82,-0.32) {entries of older blocks};
\node[small, anchor=north] at (9.73,-0.32) {next block to replace};
\node[small, anchor=north] at (13.08,-0.32) {last 128 tokens, exact};
\node[small, anchor=north] at (15.28,-0.32) {new token};
\end{scope}
\end{tikzpicture}
\caption{Overview. (a) If different queries ($q_1$, $q_2$) read two tokens and the contents of these tokens differ, one entry cannot serve both queries. (b) Our method keeps the tokens that a scorer expects to be read and merges the others in groups with little conflict. The tokens of a group need not be neighbours. The example is schematic; Figure~\ref{fig:groups} shows a real layout. (c) The entries of a block of 64 tokens take its place once it has left the window of exact tokens. Later tokens read the first 4 tokens, the entries and the window.}
\label{fig:overview}
\end{figure*}

\section{Introduction}
\label{sec:intro}

A language model stores a key and a value for every token it has read. In long contexts this KV cache dominates memory, and every new token attends to all of it. Compression is hardest when the text arrives as a stream: a passage must be compressed before anyone has asked a question, and what is lost then cannot be recovered. The first stage of compressed sparse attention~\citep{deepseekv4,nca} faces the same problem.

A compressed cache consists of \emph{entries}. An entry is either a single token, kept exactly, or a group of tokens merged into one key and one value. With a fixed number of entries, a method has to make three decisions: which tokens stay exact, which of the others share an entry, and what this entry holds. Current methods make them separately and leave some of them to chance. KVzap~\citep{kvzap} predicts which tokens matter and drops the others. NCA~\citep{nca} keeps important tokens, but merges the others in runs of fixed length, which may straddle two unrelated phrases. DMC~\citep{dmc} learns where runs begin, but judges one position at a time. Other methods merge tokens whose keys~\citep{kvmerger,centroidkv,semanticache} or values~\citep{selkv} are similar. At most, they weight these tokens by the attention observed so far~\citep{weightedkv,ecm}; which of them will be read later, they do not ask.

\paragraph{When does merging do harm?} Suppose that two tokens share one entry. If only one of them is read later, that is, attended to by a later token, the entry could simply carry its content. If both are read but say the same, nothing is lost either. But if different queries read the two tokens and their contents differ, no entry can serve them all. We call this a \emph{conflict} (\S\ref{sec:damage}). Conflicts depend on later queries, so they have to be predicted.

\paragraph{One prediction, three decisions.} We train a small \emph{write-time scorer}. From a token's hidden state and the attention it has received so far, the scorer predicts how strongly later queries will read it. This one prediction steers every step (Figure~\ref{fig:overview}):
\begin{itemize}
\item \textbf{Keep what will be read.} The tokens with the highest scores stay exact.
\item \textbf{Merge what does not conflict.} Two of the other tokens conflict if both are likely to be read and both their keys and their values are far apart, so that different queries read different contents. We join the tokens that conflict least, whether they are neighbours or not. All heads share one budget, which goes where conflict is largest.
\item \textbf{Weight by the predicted reads.} In a merged entry, a token counts the more, the more strongly we expect it to be read.
\end{itemize}

\paragraph{Our contributions.} Keeping some tokens and merging the rest~\citep{nca}, predicting reads~\citep{kvzap}, grouping distant tokens~\citep{centroidkv} and cutting by content~\citep{dmc} are known. Our distinct contributions are (i) the conflict, derived from the error that no merged entry can avoid; (ii) one prediction for all three decisions; and (iii) merge weights that follow future instead of past reads.

\paragraph{What we find.} We compare layouts on two frozen 8B models at equal cache size, each with its own merger.
\begin{enumerate}
\item At 8$\times$ compression the method beats a DMC-style control, an NCA-style layout and KVzap. KL to the full cache is 51--78\% lower and recall of short facts 5--22 points higher; task scores are on par or higher. On retrieval tasks in the style of RULER it recalls almost as much as the full cache.
\item The gain does not come from the scorer alone. With our scorer and our merger in every layout, conflict groups still have the lowest KL on both models: 10--17\% below learned DMC-style cuts, 15--17\% below groups formed by key distance alone, and 16--26\% below fixed runs.
\item The gains repeat on 760 questions per model, drawn after the groups were final. Compared with every other layout that has our scorer and our merger, KL is 15--27\% lower on long texts and 13--35\% lower on retrieval tasks. At $8\times$ task scores and recall hardly change; at $16\times$, on further new questions, retrieval recall is 1.7--11.4 points higher and short-fact recall up to 7.8 points (\S\ref{sec:new}). Against the three controls, KL is 51--79\% lower and short-fact recall 5.5--23 points higher.
\item The lead over the three controls holds from 8K to 128K tokens and from $4\times$ to $16\times$ compression; even at $16\times$, our method recalls more facts than they do at $8\times$. Over the other layouts with our scorer and our merger it also holds at $4\times$, on a third, smaller model and at 16K, 32K and 128K tokens. Against DMC-style cuts, however, it is lost at 64K tokens and only 2--5\% at $16\times$ (not significant on Llama). Beyond 64K tokens the conflict omits the predicted reads (\S\ref{sec:long}).
\end{enumerate}
Every main comparison had a pass rule, fixed before any result existed and judged once; Appendix~\ref{app:history} lists all of them, met or not.

\section{Related Work}
\label{sec:related}

\paragraph{Predicting reads to drop the rest.} H2O~\citep{h2o} and SnapKV~\citep{snapkv} keep the tokens that received most attention so far. Other methods look ahead. KVzip~\citep{kvzip} scores tokens by how well the context can be reconstructed from them; KVzap~\citep{kvzap} and Fast KVzip~\citep{fastkvzip} train small models to predict such scores. Expected Attention~\citep{expectedattention} estimates the attention of future queries in closed form. LookaheadKV~\citep{lookaheadkv}, ForesightKV~\citep{foresightkv} and KVpop~\citep{kvpop} learn from the attention that tokens really receive later, TRIM-KV~\citep{trimkv} and KV-Retriever~\citep{kvretriever} from the model's loss, and Learning to Evict~\citep{learnedevict} trains agents; an analysis of write-time scores~\citep{limitsscoring} shows how hard the task is. Our scorer is of the same kind, but also sees how strongly a token has been read so far. These methods only decide which tokens to keep, and drop the rest. We merge the rest; with the same scores, this lowers KL by 68--72\% (Appendix~\ref{app:drop}). The same prediction also decides which of them share an entry and how much each counts there. Ada-KV~\citep{adakv}, PyramidKV~\citep{pyramidkv} and DuoAttention~\citep{duoattention} divide the budget over heads or layers, LU-KV~\citep{lukv} by the strongest later reads, measured offline; \citet{dbtrimkv} rank the tokens of all heads under one budget, as we do.

\paragraph{Merging tokens.} DMC~\citep{dmc} learns for each position whether to append a token or to merge it into the last entry; DMS~\citep{dms} delays eviction instead. Activation Beacon~\citep{beacon} trains the model to compress chunks of activations, and Ledger~\citep{ledger}, concurrent with our work, writes evicted tokens into a fixed set of slots. Without training, CaM~\citep{cam}, D2O~\citep{d2o}, EMS-GL~\citep{ems}, KeepKV~\citep{keepkv} and ZSMerge~\citep{zsmerge} merge similar tokens, or evicted tokens into retained ones. KVMerger~\citep{kvmerger} groups neighbours with similar keys, while SubGen~\citep{subgen}, CentroidKV~\citep{centroidkv} and SemantiCache~\citep{semanticache} cluster tokens by their keys, neighbours or not. Grouping non-neighbours is thus not new; our criterion, the conflict, is. With the same exact tokens, groups by key distance alone do clearly worse (\S\ref{sec:which}). WeightedKV~\citep{weightedkv}, SelKV~\citep{selkv} and ECM~\citep{ecm} weight merged values by the attention received so far; we weight them by the reads still to come. SelKV also merges a token only as far as its value resembles its target's, and ECM argues against averaging keys, whose errors the softmax amplifies; our key weights are trained on the model's predictions. AsymKV~\citep{asymkv} and KVSlimmer~\citep{kvslimmer} derive how to merge two neighbours with similar keys but different values. A recent study of frozen models~\citep{limitsmerging} and GRKV~\citep{grkv} write evicted tokens into retained ones; the study finds no resolved gain over dropping them, mainly because rewriting a retained key hurts. We never rewrite a kept token: merged entries have their own slots.

\paragraph{Cutting by content.} SABlock~\citep{sablock}, DynSplit-KV~\citep{dynsplit}, SeKV~\citep{sekv} and GraceKV~\citep{gracekv} let the content decide where a run of tokens begins, by semantic segments, delimiters, surprisal or the curvature of the hidden states. They need the whole prompt first. We decide while reading, separately for each head, and by the keys and values that a merge would mix.

\paragraph{Compressed sparse attention.} NSA~\citep{nsa} and Quest~\citep{quest} select cache blocks or pages by the query; DeepSeek-V4~\citep{deepseekv4} first compresses blocks at a fixed stride. NCA~\citep{nca}, concurrent with our work, keeps anchor tokens and merges the others in runs of 32. Both train the whole model; we compare layouts on frozen models.

\section{Method}
\label{sec:method}

\subsection{Setting: entries under a fixed budget}
We compress the KV cache of a frozen model while text streams in. Text is processed in blocks of $n=64$ tokens. Every attention layer keeps the first $4$ tokens and the last $W=128$ tokens exactly, as in StreamingLLM~\citep{streamingllm}. The entries of a block are computed once 64 further tokens have been read. They replace its tokens when the whole block has left the window (Figure~\ref{fig:overview}c). Each KV head of each layer stores its own keys and values and is compressed on its own. We index these heads by $r$ and write $H$ for their number over all layers ($36\times8=288$ for Qwen3-8B). Table~\ref{tab:notation} in the appendix lists all symbols.

\paragraph{Budget.} A block holds $n$ tokens in each head, hence $nH$ key--value pairs. At compression rate $R$, exactly
\begin{equation}
\textstyle\sum_{r=1}^{H} E_r = B = nH/R
\label{eq:budget}
\end{equation}
entries remain, where $E_r\ge1$ is the number of entries of head $r$ and $B$ is the budget of the block. For Qwen3-8B, $n=64$, $H=288$ and $R=8$ give $B=2304$, or 8 entries per head on average. Only the total is fixed: heads that are hard to compress can receive more entries than others. A share $f=0.6$ of the budget is spent on exact tokens, the rest on groups. The rate refers to the compressed blocks; with the exact window, the whole cache is about 7.4$\times$ smaller at 8K tokens.

\paragraph{Merged entries.} A merged entry stands for a \emph{group} $S$ of tokens from one block and one head. The tokens need not be neighbours. The entry has one key, one value and a scalar bias. Key and value are weighted averages:
\begin{equation}
\tilde k_S = \textstyle\sum_{t\in S}\omega^{K}_t\odot \hat k_t,\qquad
\tilde v_S = \textstyle\sum_{t\in S}\omega^{V}_t\odot v_t .
\label{eq:entry}
\end{equation}
The terms are:
\begin{itemize}
\item $v_t\in\mathbb{R}^d$ is the value of token $t$ in this head, and $d$ is the dimension of the head.
\item $\hat k_t=\operatorname{RoPE}(k_t,t)\in\mathbb{R}^d$ is its key after the rotary position embedding, that is, as a query meets it. Each token thus enters the average at its own position.
\item $\omega^K_t,\omega^V_t\in\mathbb{R}^d$ are learned weights (\S\ref{sec:merge}) and $\odot$ is the element-wise product. The weights of the tokens of a group sum to 1 in every channel.
\end{itemize}
A later query vector $\mathbf{q}$ reads the entry like an ordinary token, except that the bias $\beta_S$ is added to its logit: $\mathbf{q}^\top\tilde k_S/\sqrt d+\beta_S$. The bias is needed because $|S|$ terms of the attention softmax have become one; it makes up for the lost ones. A single token is stored unchanged, with bias 0.

\subsection{When does merging do harm?}
\label{sec:damage}
Before we decide what to merge, we ask what a merge costs. Suppose that tokens $i$ and $j$ of one head share an entry. Let $\alpha_i$ and $\alpha_j$ be the attention that a later query would pay to them. With the full cache, the query would read $\alpha_iv_i+\alpha_jv_j$. Suppose that the merged entry receives $\alpha_i+\alpha_j$, as its bias intends; the query then reads this much of a single value. Even if this value is chosen as well as possible, an expected squared error of
\begin{equation}
D_{ij}=\frac{\mathbb{E}[\alpha_i^2]\,\mathbb{E}[\alpha_j^2]-\mathbb{E}[\alpha_i\alpha_j]^2}{\mathbb{E}[(\alpha_i+\alpha_j)^2]}\;\lVert v_i-v_j\rVert^2
\label{eq:damage}
\end{equation}
remains, where the expectation is over the later queries (derivation in Appendix~\ref{app:proof}). It is zero in three cases:
\begin{itemize}
\item One of the tokens is never read. The entry could then simply carry the other one.
\item The same queries read both tokens in a fixed proportion. The entry could then carry this mixture.
\item The two values are equal, so there is nothing to mix up.
\end{itemize}
In all other cases, that is, if different queries read the two tokens and their values differ, no value avoids the damage (Figure~\ref{fig:overview}a). For a group of any size, the least damage is a sum of such terms over all its pairs (Eq.~\ref{eq:groupdamage} in Appendix~\ref{app:proof}).

This leaves three things to decide:
\begin{itemize}
\item Which tokens stay exact? A token with an entry of its own is part of no pair, so all its conflicts disappear.
\item Which of the other tokens share an entry? Damage arises only between tokens of the same group.
\item What does the entry hold? Eq.~\eqref{eq:damage} assumes the best value. Finding it takes knowledge of what will be read.
\end{itemize}
All three depend on the same unknown, namely which tokens will be read. We therefore predict the reads once and use the prediction three times.

\subsection{Predict: which tokens will be read?}
\label{sec:keep}
\paragraph{How strongly is a token read?} As in KVzap~\citep{kvzap}, we measure how strongly the query at position $q$ reads token $t$ by the size of what it takes from it,
\begin{equation}
s_{r,q,t} = \max_{m\in\mathcal{Q}(r)}\ \frac{\alpha^{m}_{q,t}\,\lVert W^m_O v_t\rVert}{\lVert h_q\rVert}.
\label{eq:read}
\end{equation}
Here $\mathcal{Q}(r)$ is the set of query heads that share KV head $r$, $\alpha^m_{q,t}$ is the attention that query head $m$ pays to $t$ at position $q$, and $W^m_O$ is its output projection, so $W^m_O v_t$ is the vector that the value of $t$ writes into the model. The numerator is what $t$ contributes at position $q$; dividing by the norm of the hidden state $h_q$ at the layer input makes it relative. We take the maximum over the query heads because a token matters if any of them needs it.

What counts is the strongest read after the token has left the window:
\begin{equation}
y_{r,t} = \max_{q > t+W}\ s_{r,q,t}.
\label{eq:target}
\end{equation}
When the block is compressed, these queries do not exist yet. We can compute $y_{r,t}$ only in training, where the whole text is known, and train a scorer to predict it.

\paragraph{What the scorer sees.} Two kinds of evidence exist at write time. One is the content of the token, its hidden state $h_t$ at the input of layer $\ell$. The other is its history: 64 further tokens have been read by then, so at least 64 later queries have already seen each token of the block. We split the distance $q-t$ into five ranges $\mathcal{B}$ ($0$, $1$--$8$, $9$--$32$, $33$--$64$ and $65$--$127$) and take the strongest read in each:
\begin{equation}
\phi_{r,t,\mathcal{B}} = \log \max_{q-t\in\mathcal{B}} s_{r,q,t}.
\label{eq:features}
\end{equation}
The ranges separate tokens that only their neighbours read from tokens that are still read from far away, which are more likely to stay useful after the window. A sixth number, $\log\max_m(\lVert W^m_O v_t\rVert/\lVert h_t\rVert)$, is the size of the value itself. All six need only queries and keys inside the exact window and therefore cost no cache memory.

\paragraph{The score.} For a head $r$ in layer $\ell$, two small networks process this evidence and their outputs are added:
\begin{equation}
z_{r,t} = f_{\ell}(h_t)_{r} + g_\ell\big([P_\ell h_t;\ \phi_{\ell,t};\ \pi_t]\big)_{r}.
\label{eq:scorer}
\end{equation}
The first sees only the content: $f_\ell$ is the released KVzap scorer~\citep{kvzap}, a two-layer network that we fine-tune. The second also sees the history: $g_\ell$ is a new two-layer network whose input joins the hidden state, projected to 256 dimensions by a linear map $P_\ell$, the features $\phi_{\ell,t}$ of all KV heads of the layer, and the place $\pi_t$ of the token in its block. Both networks output one number per KV head, and the subscript $r$ picks the one of head $r$.

\paragraph{Training the scorer.} All heads of a block compete for the same exact entries, so the loss also treats the block as a whole. We turn the targets $y$ and the scores $z$ into two distributions over the $nH$ pairs of head and token:
\begin{equation}
Y_{r,t}=\frac{y_{r,t}}{\sum_{r',t'}y_{r',t'}},\quad
Z_{r,t}=\frac{e^{z_{r,t}}}{\sum_{r',t'}e^{z_{r',t'}}}.
\label{eq:dist}
\end{equation}
$Y_{r,t}$ is the share of token $t$ in all future reads of the block, and $Z_{r,t}$ is the share that the scorer predicts. The loss has two terms:
\begin{equation}
\begin{aligned}
\mathcal{L}_{\text{score}} = &-\textstyle\sum_{r,t} Y_{r,t}\log Z_{r,t}\\
&+ \tfrac{0.1}{nH}\textstyle\sum_{r,t}\operatorname{SmoothL1}\big(z_{r,t}, \log y_{r,t}\big).
\end{aligned}
\label{eq:scoreloss}
\end{equation}
The first is the cross-entropy between the two distributions. It teaches the ranking, and mistakes on tokens with a large share cost most. It does not change if the same number is added to all scores of a block, so the second term ties each score to $\log y_{r,t}$ and thus to a fixed scale. SmoothL1 is quadratic for small errors and linear for large ones, which limits the influence of outliers. Appendix~\ref{app:scorer} gives the training text and the accuracy.

\paragraph{The predicted read.} Since the score follows $\log y_{r,t}$, the number
\begin{equation}
\rho_t = e^{z_{r,t}}
\label{eq:predread}
\end{equation}
is the read that the scorer expects for token $t$, up to a factor that all tokens of the block share. The next two sections use $z$ and $\rho_t$ and nothing else about the future.

\subsection{Keep and group}
\label{sec:cut}
\paragraph{Keep.} The $fB$ tokens with the highest scores over all heads become exact tokens. The lowest-scored token of a head is never among them, so every head has at least one group.

\paragraph{How badly do two tokens fit together?} For two of the remaining tokens $i$ and $j$ of one head we define the \emph{conflict}
\begin{equation}
w_{ij} = \rho_i\,\rho_j\,\delta^K_{ij}\,\delta^V_{ij},\qquad
\delta^X_{ij}=\frac{\lVert x_i-x_j\rVert^2}{\tfrac1n\sum_t\lVert x_t\rVert^2}.
\label{eq:conflict}
\end{equation}
Eq.~\eqref{eq:damage} needs the later queries. The conflict replaces them by what is known at write time:
\begin{itemize}
\item $\rho_i$ and $\rho_j$ are the predicted reads. They say how much is at stake: a pair is harmless if one of its tokens is hardly read.
\item $\delta^V_{ij}$ is the distance between the two values, as in Eq.~\eqref{eq:damage}. If they are far apart, an average mixes up their content.
\item $\delta^K_{ij}$ is the distance between the two keys $\hat k_i$ and $\hat k_j$ as a query meets them. It stands for the queries: tokens with distant keys tend to be read by different ones.
\end{itemize}
Both distances are divided by the mean squared norm in the head and block, so that conflicts of different heads can be compared. Because the four factors are multiplied, a conflict is large only if all of them are. Beyond 64K tokens we leave out $\rho_i\rho_j$ (\S\ref{sec:long}).

\paragraph{Which tokens share an entry?} At first every token is a group of its own. Joining two groups $S$ and $S'$ adds the conflict of all pairs with one token in each,
\begin{equation}
c(S,S') = \textstyle\sum_{i\in S}\sum_{j\in S'} w_{ij}.
\label{eq:join}
\end{equation}
In each head we join the two groups with the smallest added conflict first, then the next two, and so on, whether they are neighbours or not. The conflict of a group is the sum over all its pairs, like the least damage, so large groups grow only as long as the new tokens agree with all the old ones or are hardly read.

\begin{figure*}[t]
\centering
\includegraphics[width=\textwidth]{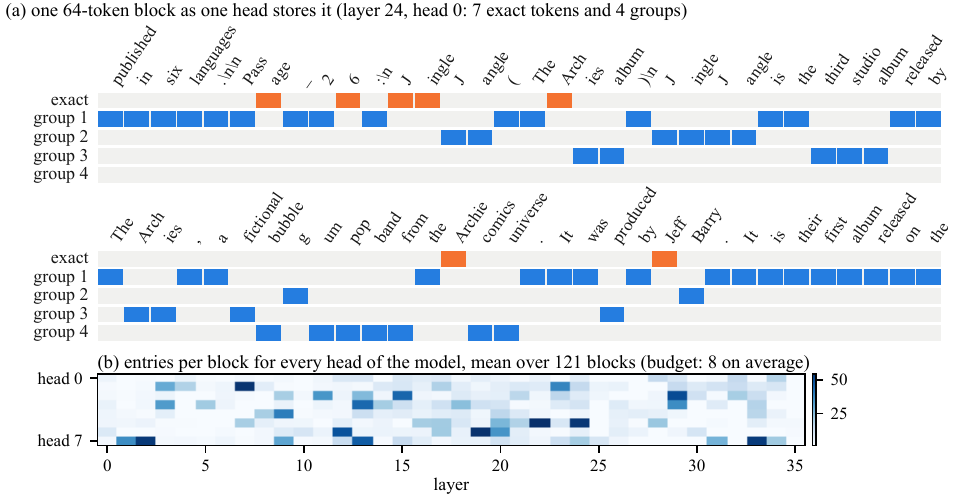}
\caption{A real layout of our method (HotpotQA document, Qwen3-8B, $8\times$). (a) One block as one head stores it. The tokens in one lane share an entry. In this example, group~1 collects function words and punctuation from the whole block, group~2 mostly pieces of names, and group~4 ``bubblegum pop band from'' and ``comics universe''. (b) Entries per block for all 288 heads. Some heads keep almost every token, many only a few entries (mean 8).}
\label{fig:groups}
\end{figure*}

\paragraph{How many groups does each head get?} All heads share one budget. We pool the joins of all heads and carry out the cheapest ones until $(1-f)B$ groups are left. To make this possible, the cost of a join is the largest conflict that any join of its head has added so far. These costs never decrease within a head, so no join is carried out before the ones it builds on. Heads with more conflict keep more groups. Figure~\ref{fig:groups} shows a real layout: one group collects function words and punctuation from the whole block, others hold pieces of a name or a phrase.

\subsection{Merge: weights that follow the predicted reads}
\label{sec:merge}
Eq.~\eqref{eq:damage} is the damage that remains if the best value is known. A real merger does not know it. Even if just one token of the group will be read, it has to guess which one. This guess matters. For eleven layouts whose mergers saw only keys, values and positions, the least possible damage says little about the KL (rank correlation 0.37 on Qwen and 0.09 on Llama), but the actual error of the merger says a lot (0.79 and 0.96), and this error is about four times the least one (Appendix~\ref{app:bound}). The scorer predicts just what such a merger lacks, so its scores enter the merge weights and the bias.

\paragraph{Weights.} For every token $t$ of the group the merger computes
\begin{equation}
\omega_t = \operatorname{softmax}_{t\in S}\big(A_r\,[k_t; v_t] + b_r[o_t] + g_r\,z_{r,t}\big) \in \mathbb{R}^{2d}.
\label{eq:readweights}
\end{equation}
\begin{itemize}
\item $[k_t;v_t]\in\mathbb{R}^{2d}$ joins the key and the value of the token, and $A_r\in\mathbb{R}^{2d\times 2d}$ is a learned matrix that turns them into scores. The key is taken before the rotary embedding, so this term sees content but no position.
\item $o_t$ is the number of tokens of the group that come after $t$, and $b_r[o_t]\in\mathbb{R}^{2d}$ is a learned vector looked up by $o_t$. It makes the weights depend on the place in the group.
\item $g_r\,z_{r,t}$ adds the score of the scorer to every channel. With $g_r=1$ and the other terms equal, the weights are the shares $\rho_t/\sum_{t'\in S}\rho_{t'}$ of the predicted reads.
\end{itemize}
The bracket has $2d$ channels. The softmax runs over the tokens of the group, separately for each channel, so different channels can favour different tokens. The first $d$ channels $\omega^K_t$ weight the keys, the last $d$ channels $\omega^V_t$ the values.

\paragraph{Bias.} The bias of the entry is
\begin{equation}
\beta_S = \log\textstyle\sum_{t\in S}e^{z_{r,t}}-\sum_{t\in S}\bar\omega_t\,z_{r,t}+\beta_r ,
\label{eq:readmerge}
\end{equation}
where $\bar\omega_t$ is the mean of $\omega^K_t$ over its channels and $\beta_r$ a learned offset per head. It has a simple reason. Suppose that a later query gives token $t$ the logit $z_{r,t}+a$, with some number $a$ that is the same for the whole group. Together the tokens then receive attention in proportion to $\sum_{t\in S}e^{z_{r,t}+a}$, whose logarithm is $\log\sum_{t\in S}e^{z_{r,t}}+a$. The averaged key gives only the mean logit, $\sum_{t\in S}\bar\omega_tz_{r,t}+a$. The bias is the difference. If all scores are equal it is $\log|S|+\beta_r$, the bias known from ToMe~\citep{tome}. Appendix~\ref{app:merger} describes a third learned factor, which can move between these two biases and stays close to the one above.

\paragraph{Training.} The merger learns to keep the model's predictions unchanged:
\begin{equation}
\mathcal{L}_{\text{merge}} = \tfrac{1}{|T|}\textstyle\sum_{t\in T} \mathrm{KL}\big(p^{t}_{\text{full}}\,\big\|\,p^{t}_{\text{comp}}\big),
\label{eq:mergeloss}
\end{equation}
where $p^t_{\text{full}}$ and $p^t_{\text{comp}}$ are the model's next-token distributions at position $t$ with the full and with the compressed cache, and $T$ are the positions from token 256 on, where every query reads compressed blocks. Only $A_r$, $b_r$, $\beta_r$ and the learned factors change; the model, the scorer and the rule that forms the groups stay fixed. Training takes 400 steps on 2048-token pieces of novels and Python code that share nothing with the evaluation data (Appendix~\ref{app:training}). Every layout in this paper, including every control, gets its own merger with this recipe and from the same starting point.

\section{Experiments}
\label{sec:exp}

\subsection{Setup}
\label{sec:setup}
\paragraph{Models and methods.} We use Qwen3-8B~\citep{qwen3} in non-thinking mode and Llama-3.1-8B-Instruct~\citep{llama3}, train no model weight and decode greedily. All methods share the same setting: 4 first tokens and a window of 128 tokens stay exact, and blocks of 64 tokens are compressed at $R=8$. \textbf{DMC-style} cuts at learned boundaries and keeps no tokens on purpose. \textbf{NCA-style} keeps the most important tokens according to KVzap's scores and merges the others in runs of 32. \textbf{KVzap} is the released scorer with its own threshold; it drops what it does not keep. ``Style'' means that we rebuild the layout on our frozen models, with the same budget and the same merger training as ours. We do not reproduce DMC and NCA themselves, which train the whole model (see Limitations). \textbf{KVzip}~\citep{kvzip} reads the whole context before it compresses.

\paragraph{Test data.} The \emph{main test} has 820 examples per model. Of these, 700 are long texts of about 8K tokens: 400 multi-hop questions from HotpotQA~\citep{hotpotqa}, 150 Chinese questions from DuReader~\citep{dureader} and 150 Chinese meeting transcripts from VCSUM~\citep{vcsum}. The other 120 test short facts. Each hides eight statements such as ``Nicole currently keeps one tiger'' in 3K tokens of unrelated text; we then ask which animal Nicole keeps and who keeps the tiger. A \emph{retrieval test} has 240 examples per model in the style of RULER~\citep{ruler}: finding one or several numbers, following variable assignments and counting words. We had used both tests for an earlier version of our method, whose entries were runs of neighbours (\S\ref{sec:cuts}), before we developed the groups. We therefore drew 760 \emph{new questions} per model after the groups were final and repeated the tests on them (\S\ref{sec:new}).

\paragraph{Measures.} \emph{KL} is the divergence of the model's next-token distribution from that with the full cache ($\times10^3$). \emph{Agree} is the word overlap of the answers with those of the full cache, \emph{Score} the task score against the reference answers, \emph{Short} the recall of short facts and \emph{RULER} the recall on the retrieval test (all in \%).

\paragraph{Pass rules.} Before any example was run, we fixed the methods, the data, the analysis script and a pass rule. Each comparison was judged once. We say that our method \emph{beats} another one if this rule was met on both models: KL is significantly lower and, against the three controls, the intervals also rule out a loss of more than 2 points in the task score and of more than 1 point in the recall of short facts (Appendix~\ref{app:history}). Intervals are 95\% bootstrap intervals over documents.

\subsection{Comparison with other methods}
\label{sec:main}
\begin{table*}[t]
\centering\small
\setlength{\tabcolsep}{4.5pt}
\fitwide{\begin{tabular}{lll rrrrr c rrrrr}
\toprule
 & & & \multicolumn{5}{c}{Qwen3-8B} & & \multicolumn{5}{c}{Llama-3.1-8B} \\
\cmidrule{4-8}\cmidrule{10-14}
Method & Exact tokens by & Other tokens & KL$\downarrow$ & Agree & Score & Short & RULER & & KL$\downarrow$ & Agree & Score & Short & RULER \\
\midrule
Full cache & all & -- & 0.0 & 100.0 & 34.6 & 99.6 & 87.2 & & 0.0 & 100.0 & 37.2 & 99.8 & 87.0 \\
KVzip (offline) & KVzip & dropped & -- & 54.5 & \textbf{34.2} & 90.6 & 74.1 & & -- & 53.5 & \textbf{36.8} & 91.6 & 78.6 \\
\midrule
KVzap & KVzap & dropped & 124.5 & 48.1 & 31.9 & 84.6 & 70.3 & & 83.4 & 47.5 & 33.7 & 77.7 & 71.4 \\
DMC-style & -- & learned cuts & 60.0 & 51.7 & 30.9 & 79.5 & 76.2 & & 44.7 & 53.1 & 35.6 & 93.2 & 78.5 \\
NCA-style & KVzap & runs of 32 & 56.7 & 49.5 & 31.4 & 89.7 & 73.1 & & 49.0 & 49.3 & 36.4 & 94.1 & 77.7 \\
NCA-style, our scorer & our scorer & runs of 32 & 40.8 & 55.2 & 32.1 & 98.6 & 83.0 & & 27.5 & 59.4 & 36.6 & 99.3 & 82.5 \\
\textbf{Ours} & our scorer & conflict groups & \textbf{27.7} & \textbf{59.4} & 32.5 & \textbf{99.3} & \textbf{86.6} & & \textbf{18.5} & \textbf{62.2} & 36.5 & \textbf{99.4} & \textbf{85.3} \\
\bottomrule
\end{tabular}}
\caption{Main test and retrieval test at 8$\times$ compression and equal cache size. KVzip compresses only after it has read the whole context and has no KL. Bold: best except full cache.}
\label{tab:main}
\end{table*}

Our method beats all three controls on both models (Table~\ref{tab:main}). KL is 51--78\% lower, short-fact recall is 5--22 points higher, and task scores are on par or higher. On the retrieval test it recalls 7--16 points more than each control, within one (Qwen) and two points (Llama) of the full cache.

KVzip has read the whole context before it decides. At the same number of entries our recall is still higher, by 8--9 points on short facts and by 12 (Qwen) and 7 points (Llama) on the retrieval test. KVzip's score on the long texts is 1.7 points higher on Qwen and level on Llama. Even with twice our entries, a CentroidKV-style merger by key similarity~\citep{centroidkv} recalls 13--36 points less on the retrieval test (Appendix~\ref{app:centroid}). H2O- and SnapKV-style methods, which keep only the most attended tokens, fall far behind (Appendix~\ref{app:evict}).

\subsection{Which decision brings the gain?}
\label{sec:which}
The scorer alone helps a lot: it lowers the KL of the NCA-style layout by 28 and 44\% (Table~\ref{tab:main}). Every layout could use it. We therefore give every layout our scorer \emph{and} our merger (the latter trained anew) and compare again (Table~\ref{tab:layouts}).

\begin{table*}[t]
\centering\small
\setlength{\tabcolsep}{4pt}
\fitwide{\begin{tabular}{lc rrrrrr c rrrrrr}
\toprule
 & & \multicolumn{6}{c}{Qwen3-8B} & & \multicolumn{6}{c}{Llama-3.1-8B} \\
\cmidrule{3-8}\cmidrule{10-15}
 & & \multicolumn{3}{c}{main and retrieval test} & \multicolumn{3}{c}{new questions} & & \multicolumn{3}{c}{main and retrieval test} & \multicolumn{3}{c}{new questions} \\
Layout & Exact & KL$_\text{main}$ & KL$_\text{retr}$ & Recall & KL$_\text{main}$ & KL$_\text{retr}$ & Recall & & KL$_\text{main}$ & KL$_\text{retr}$ & Recall & KL$_\text{main}$ & KL$_\text{retr}$ & Recall \\
\midrule
runs of 32 & 75 & 38.5 & -- & -- & 34.7 & 20.9 & 84.0 & & 21.9 & -- & -- & 24.6 & 16.0 & 83.8 \\
DMC-style cuts & 74/73 & 34.2 & 20.4 & 84.8 & 31.3 & 21.6 & \textbf{85.1} & & 20.7 & 16.6 & 83.7 & 22.8 & 15.9 & 83.8 \\
same conflict, only neighbours & 60 & 34.9 & 18.8 & 85.5 & -- & -- & -- & & 21.5 & 16.4 & 83.7 & -- & -- & -- \\
groups by key distance & 60 & 33.6 & 16.5 & 85.1 & 29.9 & 16.4 & 84.5 & & 22.4 & 14.0 & 84.3 & 23.8 & 13.3 & 84.4 \\
conflict without predicted reads & 60 & 35.3 & 17.9 & 84.6 & -- & -- & -- & & 21.8 & 13.3 & 84.1 & -- & -- & -- \\
\textbf{conflict groups (ours)} & 60 & \textbf{28.5} & \textbf{13.9} & \textbf{86.6} & \textbf{25.2} & \textbf{14.3} & 84.4 & & \textbf{18.5} & \textbf{11.0} & \textbf{85.3} & \textbf{19.4} & \textbf{10.5} & \textbf{85.2} \\
\bottomrule
\end{tabular}}
\caption{Layouts that all have our scorer and our merger, so that only the choice of which tokens share an entry differs. Exact: \% of the entries that are single tokens (Qwen/Llama). KL$_\text{main}$: 420 examples of the main test and 520 new questions. KL$_\text{retr}$ and recall: the retrieval test and its 240 new questions. Intervals: Tables~\ref{tab:groupsci} and~\ref{tab:newci}.}
\label{tab:layouts}
\end{table*}

\paragraph{Which tokens share an entry?} Conflict groups have the lowest KL on both models. It is 16.6\% (Qwen) and 10.3\% (Llama) lower than with learned DMC-style cuts, and 32 and 34\% lower on the retrieval test. These cuts keep more tokens exactly, which is no handicap (Appendix~\ref{app:controls}). Against fixed runs, KL is 25.9 and 15.5\% lower.

\paragraph{Distant tokens and the right measure.} With the same exact tokens, KL is 22 and 16\% higher if the conflict only places cuts between neighbours. With free groups, it is 18 and 21\% higher if key distance alone forms them, as in earlier work~\citep{centroidkv,semanticache}, and 23 and 17\% higher if the conflict leaves out the predicted reads. None of the three significantly beats DMC-style cuts on the main test. On development data, dropping either distance costs 10--19\% (Appendix~\ref{app:groups}).

\paragraph{What the entry holds.} The predicted reads help inside the entry, too. We trained the merger for the same groups without the scores and changed nothing else. With the scores, KL is 7.6\% (Qwen) and 24.2\% (Llama) lower; this rule was met.

\subsection{New questions}
\label{sec:new}
The gains in KL repeat on the 760 new questions per model (\S\ref{sec:setup}; Table~\ref{tab:layouts}, right). With our scorer and our merger in every layout, the KL of our groups is 15--27\% lower on the long texts and 13--35\% lower on retrieval, in all twelve comparisons (rules met). The answers on the long texts also agree 2--8 points more with those of the full cache. On 17 further LongBench tasks, mean KL is again 20--30\% lower than with these layouts and 56--80\% lower than with the three controls; the one exception is PassageCount (Appendix~\ref{app:tasks}).

\paragraph{From KL to task metrics.} Lower KL reaches recall once more is lost. At $16\times$, on 1,000 new retrieval questions per model, ours recalls 1.7--11.4 points more than each of the three layouts with our scorer and our merger, each time significantly. On 200 new texts with short facts it recalls 1.7--7.8 points more, but on Qwen it is level with DMC-style cuts (Appendix~\ref{app:rate}). At $8\times$ there is little left to gain: with our scorer, every layout already recalls within 4 points of the full cache. Over all 2,080 answers to long texts, our task score differs from that of DMC-style cuts, key-distance groups and runs by $-0.1$, $+0.7$ and $+0.5$ points, none of it significant (Appendix~\ref{app:tasks}). Over all layouts, agreement and recall follow KL closely (rank correlations $-0.92$ to $-1.00$; Appendix~\ref{app:kltask}).

\paragraph{Against the three controls and our cuts.} KL is 51--79\% lower than with the controls of Table~\ref{tab:main}, and recall is 5.5--23 points higher on short facts and 7--14 points higher on retrieval. Against our own pair-conflict cuts (\S\ref{sec:cuts}), KL is 25 and 35\% lower. Both rules were \emph{not} met, each by one margin: a loss of 2 points is not excluded for the task score against the NCA-style layout on Llama ($-0.4$ $[-2.6,+2.0]$), nor for retrieval recall against our cuts on Qwen ($-1.3$ $[-3.1,+0.5]$).

\subsection{Longer texts and other compression rates}
\label{sec:long}
\begin{table}[t]
\centering\small
\fitcol{\begin{tabular}{lrrrr}
\toprule
 & Controls & DMC cuts$^\dagger$ & Key dist.$^\dagger$ & Runs$^\dagger$ \\
\midrule
\multicolumn{5}{l}{\textbf{Qwen3-8B}} \\
8K, $8\times$ & 51--78 & 16.6 & 15.1 & 25.9 \\
16K, $8\times$ & 57--81 & 24.8 & 17.5 & 27.5 \\
32K, $8\times$ & 45--78 & 24.1 & 14.4 & 26.0 \\
8K, $4\times$ & 62--82 & 31.1 & 23.9 & 39.7 \\
8K, $16\times$ & 40--67 & 4.5 & 4.9 & 14.5 \\
\midrule
\multicolumn{5}{l}{\textbf{Llama-3.1-8B}} \\
8K, $8\times$ & 59--78 & 10.3 & 17.2 & 15.5 \\
16K, $8\times$ & 62--82 & 18.0 & 24.9 & 25.1 \\
32K, $8\times$ & 48--80 & 14.9 & 21.5 & 20.2 \\
64K, $8\times$ & 42--86 & \emph{14.5 higher} & 9.6 & 12.7 \\
128K, $8\times$ (a) & 57--65$^\ddagger$ & 13.4 & 19.7 & 43.8 \\
128K, $8\times$ (b) & 52--92 & 6.5 & 15.6 & 36.5 \\
8K, $4\times$ & 73--92 & 26.6 & 34.3 & 30.9 \\
8K, $16\times$ & 45--63 & 2.2 (n.s.) & 7.4 & 16.6 \\
\bottomrule
\end{tabular}}
\caption{How much lower (\%) our KL is. Controls: range over the three controls ($^\ddagger$without KVzap). $^\dagger$With our scorer and our merger. The texts of 64K and 128K are new (128K: two sets). n.s.: not significant. Intervals: Appendix~\ref{app:long}.}
\label{tab:long}
\end{table}
\paragraph{Longer texts.} The lead over the three controls holds at every length (Table~\ref{tab:long}). At 16K tokens our task score is 3--6 points higher. At 128K tokens our recall is 20 and 27 points higher than with the DMC- and NCA-style controls (both sets together) and 51 points higher than with KVzap (set (b)). Against the layouts with our scorer and our merger the lead holds at 16K and 32K tokens, too, at level task scores (at 32K, DMC-style cuts on Qwen: 1.8 points higher; Appendix~\ref{app:long}). At 64K tokens it is lost to DMC-style cuts (rule \emph{not} met): our groups lose on the numbered passage headers of HotpotQA. Elsewhere the two are level.

\paragraph{One change beyond 64K tokens.} At 128K tokens the groups first lost to our own cuts (\S\ref{sec:cuts}): KL was 35\% higher (rule \emph{not} met). The main cause is the factor $\rho_i\rho_j$ in Eq.~\eqref{eq:conflict}. The predictions fit distant queries less well and overstate how much the reads of two tokens differ. Near the model's length limit the compressed part is read two to three times as much, so these errors weigh more. Training the scorer on texts of up to 32K tokens did not help (Appendix~\ref{app:xlong}). Beyond 64K tokens we therefore leave the factor out; nothing is trained again. We fixed this on development texts and then drew 32 new texts of 128K tokens. On them, KL is 13.3\% $[10.6,15.8]$ lower than with our cuts and 13--44\% lower than with the three layouts that have our scorer and our merger (both rules met). On 32 further texts it is again the lowest, 6.5\% $[1.8,10.9]$ below that of DMC-style cuts. Recall differs from theirs by $+2.9$ and $-5.9$ points on the two sets, neither significant. If the length is not known in advance, the square root of the factor is a compromise: on test data it costs next to nothing in KL at 8K tokens and 3.8\% at 128K, but there its lead over DMC-style cuts is not significant (rule \emph{not} met; Appendix~\ref{app:xlong}).

\paragraph{Other rates, seeds and models.} At $16\times$ ours still recalls 95 and 97\% of the short facts, the controls 27--53\%. Even with twice as many entries ($8\times$), they recall 2--20 points fewer short facts than ours and 2--9 points less in retrieval (rules met on the new questions, but their task score is 2--5 points higher). Against the controls at $4\times$, ours at $8\times$ is level or better on Llama, but on Qwen 1--2 points behind in task score and retrieval (rule not met; Appendix~\ref{app:half}). Against DMC-style cuts with our scorer and our merger, the lead at $16\times$ is small, and on Llama not significant (rule \emph{not} met; Appendix~\ref{app:rate}). The order holds with a second seed (Appendix~\ref{app:seed}) and on Qwen3-4B, with a scorer trained from scratch (Appendix~\ref{app:third}). In all, KL is lower in 74 of 75 comparisons with layouts that have our scorer and merger (73 significant; Table~\ref{tab:overview}). The order also holds if each query head reads only its 256 or 64 best entries, picked by an oracle, as in compressed sparse attention: KL is 11--26 and 4--21\% lower (rule met; Appendix~\ref{app:topkg}).

\subsection{If an entry must be a run}
\label{sec:cuts}
If an entry must stand for neighbours, a conflict can also say where to \emph{cut}. Cutting by content is known; the criterion is ours. These \emph{pair-conflict cuts} were our method when the main test was new. They beat the three controls on both models, with 35--71\% lower KL, and equal-length runs and the rule of GraceKV~\citep{gracekv} at the same exact tokens, by 6--8\%, but learned DMC-style cuts on Qwen only (rule \emph{not} met; Appendix~\ref{app:cuts}).

\subsection{Cost}
\label{sec:cost}
At $8\times$ every merging layout stores 12.6\% of the exact cache. Our scorer adds 1.5\% to the parameters. Training takes 7--10 A100 hours per model. Our GPU kernels compress a block in 4.7~ms; the model itself needs 7--9~ms. Generation is as fast as with the full cache for one 8K text and $1.8\times$ as fast for eight of 32K; reading is slower (Appendix~\ref{app:cost}).

\section{Conclusion}
\label{sec:conclusion}
If different queries read two tokens whose contents differ, no merged entry can serve both. A compressor that works before the question is known must therefore predict what will be read, and can use this one prediction for every decision: which tokens to keep, which to merge, and how to weight them. At the same cache size, and on texts of 8K to 128K tokens, the conflict groups that follow from it are on average closer to the full cache than every other layout we tested; at 8K to 32K and at 128K tokens this holds even when the others get our scorer and our merger. Most room is left in the prediction: our scorer finds only 54--63\% of what a perfect choice would keep (Appendix~\ref{app:scorer}).

\section*{Limitations}

\paragraph{Layouts, not published systems.} DMC and NCA train the whole model. We rebuild their layouts on the same frozen models with the same merger training. The released DMC checkpoints are Llama-2 models with a context of 4K tokens, too short for our 8K-token tests, and retraining our models would take tens of billions of tokens; for NCA we found no public code or checkpoints. We do not compare with DMS~\citep{dms} and KVpop~\citep{kvpop}, which fine-tune the whole model. Of the learned scorers that drop tokens we run only KVzap, with its released weights and threshold; TRIM-KV~\citep{trimkv} offers gates for Qwen3-8B, trained on mathematics, and none for Llama-3.1-8B-Instruct. Dropping with our own scorer is tested in Appendix~\ref{app:drop}. KVzip is our port of a public implementation, tested at $8\times$ and up to 8K tokens. H2O and SnapKV are adapted to a stream and see less than in their original use. Our results compare layouts, not the published systems.

\paragraph{Reading a text is slower.} With our kernels, generation needs less memory and, on long texts, less time than with the full cache, but reading a text takes 1.9 to 5.4 times as long, because it goes through the model in steps of 64 tokens (Appendix~\ref{app:cost}). The quality results come from PyTorch reference implementations; the kernels were compared with them on 150 questions per model. The budget of a block is shared by all layers, so a block can be compressed only after every layer has processed it, which prevents layer-parallel compression.

\paragraph{Scope.} We tested two 8B models and, on part of the tests, one 4B model, mainly at $8\times$ and with texts of about 8K tokens. The tests at 64K and 128K cover only Llama, with few examples, and the set at 32K has about eleven source documents. Beyond 64K tokens the predicted reads have to stay out of the conflict. One has to know in advance how long a text may become, or accept a small loss with their square root (\S\ref{sec:long}). The groups have two weak spots. Headers with running numbers cost them the lead over DMC-style cuts with our scorer and our merger at 64K tokens (Appendix~\ref{app:xlong}), and on Llama they lose to these cuts where a text repeats whole paragraphs (Appendix~\ref{app:tasks}). We have no results beyond 128K tokens. Chinese ROUGE-L is computed over characters. Our evidence is about frozen models whose queries read all compressed entries; it says nothing about models trained for compressed sparse attention. Hybrid models, in which many layers are recurrent, were not tested either; for them GateSight~\citep{gatesight}, concurrent with our work, predicts such scores from the recurrent layers. Reading only the top entries was tested only with an oracle instead of a trained selector (Appendix~\ref{app:topkg}).

\paragraph{Development.} The scorer and the cuts were developed after earlier versions had failed their tests and after we had lifted our own rules against going on. The groups came later, when the test results of the cuts were known, and the main and the retrieval test use the same examples again. Only the new questions of Section~\ref{sec:new}, the new texts of 64K and 128K tokens, the 17 further tasks and the new recall questions at $16\times$ are a first use of data for the groups. Appendix~\ref{app:history} lists these rules and every round, including the negative ones.

\section*{Ethical Considerations}
We used OpenAI's ChatGPT and Codex and Anthropic's Claude to assist with literature search, the development of experiment code, the preparation of figures and tables, and the polishing of the text. The authors have verified the outputs and take full responsibility for them.

\bibliographystyle{plainnat}
\bibliography{refs}

\appendix

\section{Method details}
\label{app:method}
Algorithm~\ref{alg:block} lists the steps for one block and Table~\ref{tab:notation} the main symbols.

\begin{algorithm}[t]
\caption{Compressing one block (all heads at once).}
\label{alg:block}
\small
\begin{algorithmic}[1]
\Require keys $\hat k$, values $v$ and hidden states $h$ of the block for all $H$ heads; queries in the window; budget $B=nH/R$; share $f$
\State $z \gets$ scores (Eq.~\ref{eq:scorer}); $\rho \gets e^{z}$ (Eq.~\ref{eq:predread})
\State $X \gets$ the $fB$ tokens with the highest scores over all heads, never the lowest-scored token of a head
\For{each head}
  \State start with one group for every token that is not in $X$
  \While{more than one group is left}
    \State join the two groups with the smallest added conflict (Eqs.~\ref{eq:conflict},~\ref{eq:join})
    \State record this join; its cost is the largest conflict added in this head so far
  \EndWhile
\EndFor
\State carry out the joins with the lowest costs over all heads until $(1-f)B$ groups are left
\State write one exact entry for each token in $X$ and one merged entry for each group (Eqs.~\ref{eq:entry}, \ref{eq:readweights},~\ref{eq:readmerge})
\State \Return $B$ entries, readable once the block has left the window
\end{algorithmic}
\end{algorithm}

\begin{table}[t]
\centering\small
\fitcol{\begin{tabular}{ll}
\toprule
Symbol & Meaning \\
\midrule
$n$, $W$ & tokens per block (64); exact window (128) \\
$r$, $H$ & KV head of one layer; number of these over all layers \\
$t,i,j$; $q$ & token positions; position of a later query \\
$R$, $B$, $E_r$ & compression rate; budget $nH/R$; entries of head $r$ \\
$f$ & share of the budget spent on exact tokens ($0.6$) \\
$k_t,v_t\in\mathbb{R}^d$; $\hat k_t$ & key before RoPE and value of a token; key after RoPE \\
$h_t$ & hidden state of a token at the input of a layer \\
\midrule
$\alpha_i$, $D_{ij}$ & attention of a later query to $i$; damage of merging $i,j$ \\
$s_{r,q,t}$ & how strongly query $q$ reads token $t$ \\
$y_{r,t}$; $z_{r,t}$ & strongest read after the window (target); its score \\
$\rho_t=e^{z_t}$ & predicted read of token $t$ \\
$\phi$, $\pi_t$ & reads inside the window; place in the block \\
\midrule
$\delta^K_{ij},\delta^V_{ij}$, $w_{ij}$ & key distance, value distance; conflict \\
$S$, $c(S,S')$ & group; conflict that joining two groups adds \\
$o_t$ & number of group tokens after $t$ \\
$\omega_t$; $g_r$ & merge weights, one per channel; learned factor of the score \\
$\tilde k_S,\tilde v_S,\beta_S$ & key, value and attention bias of an entry \\
\bottomrule
\end{tabular}}
\caption{Main symbols. The cuts of Appendix~\ref{app:cuts} have a few of their own.}
\label{tab:notation}
\end{table}

\subsection{Forming the groups}
\label{app:forming}
This is agglomerative clustering with the conflict as its cost: in each head, we always join the two groups whose union adds the least conflict. Their costs are made comparable across heads as described in Section~\ref{sec:cut}. Only the ratios of the predicted reads matter, since a common factor changes all costs of a block alike. A group that ends with a single token stores it exactly; this raises the share of exact entries from 60.0 to 60.1\%. The rule is a heuristic without a guarantee. For cuts there is one (Appendix~\ref{app:cuts}).

\subsection{Learned factors of the merger}
\label{app:merger}
The factor $g_r$ of Eq.~\eqref{eq:readweights} has one value for the key channels and one for the value channels. A third factor $h_r$ moves between the bias of Eq.~\eqref{eq:readmerge} and that of ToMe:
\begin{equation}
\beta_S = (1-h_r)\log|S|+h_r\Big(\log\textstyle\sum_{t\in S}e^{z_{r,t}}-\sum_{t\in S}\bar\omega_t\,z_{r,t}\Big)+\beta_r .
\label{eq:biasfull}
\end{equation}
All three start at 1 and stay close to it: their medians over the heads are 1.08, 1.05 and 0.95 on Qwen and 1.15, 1.04 and 0.99 on Llama. With its learning rate, a factor can move by at most about 0.9 during training (Appendix~\ref{app:training}), so these values show that 1 is a good start, not that the scores are needed. Section~\ref{sec:which} tests that with a merger that is trained without them.

\subsection{Scorer}
\label{app:scorer}
\paragraph{Details.} The features of Eq.~\eqref{eq:features} are recomputed from the queries and keys in the exact window. The network $g_\ell$ sees those of all KV heads of its layer. The norms in Eq.~\eqref{eq:read} use the hidden state before the layer's normalisation; the $h_t$ that enters the networks has passed it. Log features and positions are rescaled by fixed constants.

\paragraph{Training text.} It comes from the same sources as that of the merger. Half of the samples are 4K tokens of continuous text. The other half give 1.9K tokens and then repeat them, cut into pieces of 240 tokens in shuffled order, so that the model has to read from far back.

\paragraph{Accuracy.} On held-out training text we take the $1/32$ of tokens with the highest scores in a block and compare the sum of their $y_{r,t}$ with that of the best possible choice. Our scorer reaches 54\% (Qwen) and 63\% (Llama) of it, the KVzap scorer 35 and 32\%.

\paragraph{Which inputs help?} We tested this on development data with the cuts of Appendix~\ref{app:cuts} in place of the groups. Compared with KVzap's scores, a scorer that sees only the fine-tuned hidden state lowers KL by 11.9\%. Adding the reads in the window lowers it by 18.7\% $[-22.5,-14.7]$; the reads alone account for $-7.8\%$ $[-13.3,-2.8]$. Trained on continuous text only, the same scorer gives $-13.7\%$. Short-fact recall rises by 5.0--5.8 points in all three cases, so we see no sign that it depends on the repeated training text.

\subsection{Least damage of a pair and of a group}
\label{app:proof}
\paragraph{A pair (Eq.~\ref{eq:damage}).} Let the entry of tokens $i$ and $j$ hold the value $u$ and receive the attention $s=\alpha_i+\alpha_j$. The read differs from the exact one by $e=\alpha_iv_i+\alpha_jv_j-su$. The expected squared norm $\mathbb{E}\lVert e\rVert^2$ is smallest for $u=\pi v_i+(1-\pi)v_j$ with $\pi=\mathbb{E}[\alpha_is]/\mathbb{E}[s^2]$. Then $e=(\alpha_i-\pi s)(v_i-v_j)$, and
\begin{equation*}
\begin{aligned}
\mathbb{E}\big[(\alpha_i-\pi s)^2\big]&=\mathbb{E}[\alpha_i^2]-\frac{\mathbb{E}[\alpha_is]^2}{\mathbb{E}[s^2]}\\
&=\frac{\mathbb{E}[\alpha_i^2]\,\mathbb{E}[\alpha_j^2]-\mathbb{E}[\alpha_i\alpha_j]^2}{\mathbb{E}[s^2]},
\end{aligned}
\end{equation*}
which gives Eq.~\eqref{eq:damage}. By the Cauchy--Schwarz inequality the numerator is zero only if $\alpha_i$ and $\alpha_j$ are proportional over the queries, which includes the case that one of them is always zero. Setting $\pi=1$ or $\pi=0$ instead gives an error of $\mathbb{E}[\alpha_j^2]$ or $\mathbb{E}[\alpha_i^2]$ times $\lVert v_i-v_j\rVert^2$; the best $\pi$ is at least as good as both, hence $D_{ij}\le\min(\mathbb{E}[\alpha_i^2],\mathbb{E}[\alpha_j^2])\lVert v_i-v_j\rVert^2$. 

\paragraph{A group of any size.} Let the entry of a group $S$ hold the value $u$ and receive the attention $s=\sum_{t\in S}\alpha_t$. We write $\kappa_t=\mathbb{E}[\alpha_ts]$ for the reads of token $t$, weighted by how strongly the same queries read the whole group, and $\kappa_S=\sum_{t\in S}\kappa_t=\mathbb{E}[s^2]$.
\begin{proposition}
\label{prop:group}
With the best value $u$, the expected squared error of the entry is
\begin{equation}
D(S)=\sum_{\substack{i,j\in S\\ i<j}}\Big(\frac{\kappa_i\kappa_j}{\kappa_S}-\mathbb{E}[\alpha_i\alpha_j]\Big)\lVert v_i-v_j\rVert^2 .
\label{eq:groupdamage}
\end{equation}
\end{proposition}
\emph{Proof.} The error is $e=x-su$ with $x=\sum_t\alpha_tv_t$. $\mathbb{E}\lVert e\rVert^2$ is smallest for $u=\mathbb{E}[sx]/\mathbb{E}[s^2]=\sum_t\kappa_tv_t/\kappa_S$ and is then $\mathbb{E}\lVert x\rVert^2-\kappa_S\lVert u\rVert^2$. For any numbers $a_t$ with sum $A$,
\begin{multline*}
\Big\lVert\sum_ta_tv_t\Big\rVert^2=A\sum_ta_t\lVert v_t\rVert^2\\[-2pt]
-\sum_{i<j}a_ia_j\lVert v_i-v_j\rVert^2 .
\end{multline*}
With $a_t=\alpha_t$ this gives $\mathbb{E}\lVert x\rVert^2=\sum_t\kappa_t\lVert v_t\rVert^2-\sum_{i<j}\mathbb{E}[\alpha_i\alpha_j]\lVert v_i-v_j\rVert^2$. With $a_t=\kappa_t$ it gives $\kappa_S\lVert u\rVert^2=\sum_t\kappa_t\lVert v_t\rVert^2-\sum_{i<j}(\kappa_i\kappa_j/\kappa_S)\lVert v_i-v_j\rVert^2$. The difference is Eq.~\eqref{eq:groupdamage}. For two tokens it is Eq.~\eqref{eq:damage}. \hfill$\square$

\paragraph{From the damage to the conflict.} The damage of a group is a sum over its pairs, like the conflict that Eq.~\eqref{eq:join} adds up. In each term, the reads of the two tokens are multiplied, what the same queries read of both is subtracted, and the rest is weighted by the distance of the values. Eq.~\eqref{eq:conflict} replaces the parts that need the later queries. The predicted reads $\rho_i$ and $\rho_j$ stand for $\kappa_i$ and $\kappa_j$. The distance of the keys stands for the subtraction: close keys are read by the same queries, and then little is left. The denominator $\kappa_S$ is dropped. It depends on the whole group, and without it the conflict of a pair does not change when its group grows, so that a join only adds up pairs. These steps motivate the conflict; they do not prove that it is the best choice.

\paragraph{What the derivation assumes.} The entry draws exactly the attention of its tokens, which the bias $\beta_S$ achieves only approximately, and the value $u$ is chosen with knowledge of the later queries. A real merger does not have this knowledge. Appendix~\ref{app:bound} measures the difference.

\subsection{Least possible and actual damage}
\label{app:bound}
Does the least damage predict which layout has the lower KL? We checked this on 32 development texts per model for 11 layouts with runs whose KL is known from the test data, before we developed the groups. For every run we took the attention that later queries pay to its tokens with the full cache and computed two errors after the output projection, relative to the hidden state of the reader as in Eq.~\eqref{eq:read}: the least possible one, with the best value for the whole run, and the one that the trained merger of the layout makes.

The least possible error orders the layouts only weakly like their KL: the rank correlation is 0.37 on Qwen and 0.09 on Llama. The actual error orders them well, with 0.79 and 0.96. For our cuts (Appendix~\ref{app:cuts}) the least possible error is about a quarter of the actual one (26 and 22\% in the median). The rest comes from what the merger cannot know, namely which of its tokens will be read, and from attention that a merged key does not reproduce; we did not separate the two. Eqs.~\eqref{eq:damage} and~\eqref{eq:groupdamage} therefore explain when damage cannot be avoided, but they are no measure of how good a layout is. This finding is why the merger of Section~\ref{sec:merge} is told what the scorer predicts. The check was exploratory and had no pass rule.

\section{Experimental setup}
\label{app:setup}

\subsection{Controls}
\label{app:controls}
\paragraph{DMC-style.} A linear boundary predictor on keys and values (Appendix~\ref{app:boundary}) gives each token a logit. The logits are thresholded so that the number of runs meets the budget, and each run is merged with its own retrained merger. This transfers DMC's decision rule to a frozen model and does not reproduce its training.

\paragraph{NCA-style.} Each head has fixed runs of 32 tokens. The tokens with the highest scores are kept exactly under the same shared budget, and the rest of each run is merged. The scores come from KVzap or, in the variant with our scorer (Table~\ref{tab:main}), from ours. The runs take a quarter of the budget, so 75\% of the entries are exact. NCA itself trains the whole model with fixed budgets per head.

\paragraph{KVzap.} We use the released scorer and its threshold rule, calibrated on development prompts to keep $1/R$ of the tokens. Dropped tokens leave no trace in the cache.

\paragraph{KVzip.} KVzip reads the whole context with the full cache, scores every token by reconstructing the context, and keeps the $1/8$ highest-scoring pairs of token and KV head. We ported a public implementation (kvpress). It compresses at the end of the context; the instruction, the question and the last 128 tokens of the context stay exact.

\paragraph{H2O- and SnapKV-style.} Within each block we keep the tokens that receive most attention from the queries in the exact window (all of them for H2O; the last 32, max-pooled over 7 positions, for SnapKV) and drop the others, with the budget shared over heads like ours. Both original methods score tokens with the queries of the question, which a stream does not contain yet.

\paragraph{Layouts with our scorer and our merger (Table~\ref{tab:layouts}).} \emph{Runs of 32} are the runs of the NCA-style layout. \emph{DMC-style cuts} spend half of the budget on runs with learned boundaries and the other half on exact tokens; many of their runs consist of one token, so 73--74\% of their entries are exact. \emph{Same conflict, only neighbours} has the same exact tokens as our groups. The remaining tokens of a head, in their order, are cut into runs by the conflict of Eq.~\eqref{eq:conflict} with the greedy rule of Appendix~\ref{app:cuts}. \emph{Groups by key distance} have the same exact tokens, the same number of entries, the same bottom-up rule and the same shared budget as ours. Only the cost of a join differs: it is the sum of the key distances $\delta^K_{ij}$ alone, without predicted reads and values, as in methods that cluster tokens with similar keys. We call this layout by what it does, since those methods differ in other respects. All four rank tokens by our scorer, and each has its own read-weighted merger.

\paragraph{The share of exact tokens.} DMC-style cuts with our scorer keep 73--74\% of their entries exact, our groups 60\%. The larger share is no handicap for them. With the same boundary scores, but only as many exact tokens as our own cuts (61 and 59\%), their KL is 3.1\% $[0.7,5.5]$ (Qwen) and 9.2\% $[6.8,11.7]$ (Llama) higher; both sides have the merger of our cuts here, and there was no rule. Our own cuts do not lose with more exact tokens either (see Appendix~\ref{app:cutsmore}). Only our groups do: with a share of 70 or 80\%, their KL is 11--28\% higher on development data (Table~\ref{tab:ablation}).

\paragraph{Cuts at the same exact tokens (Appendix~\ref{app:cuts}).} For each block and head we take the layout of our cuts, keep its exact tokens, and divide the other tokens into the same number of runs in another way. \emph{Equal-length} runs have equal length. \emph{GraceKV-style} cuts follow the objective of GraceKV: a boundary score from the curvature of the hidden states at relative depths 0.33, 0.5 and 0.67 over windows of 4, 8 and 16 tokens (mean minus 0.25 standard deviations) plus 0.15 times the surprisal, both standardised by median and median absolute deviation over the text seen so far; a penalty for dispersion within a run (0.25) and for its length (0.10); solved exactly by dynamic programming. Unlike GraceKV we compute it per block from the past only, and our layout gives the number of runs. \emph{DMC-style} cuts are placed at the highest boundary scores, with at least two tokens per run.

\subsection{Data and metrics}
\label{app:data}
\paragraph{Main test.} The 820 examples per model are 400 validation questions of HotpotQA that do not occur in LongBench~\citep{longbench}, each with its 10 paragraphs and unrelated HotpotQA paragraphs up to about 4{,}900 words; 150 examples each of DuReader and VCSUM from LongBench; and 120 examples with short facts. The comparisons of Table~\ref{tab:layouts}, other compression rates, the second training seed and most tests of the cuts use a fixed subset of 420 of these examples (150 HotpotQA, 75 DuReader, 75 VCSUM and all 120 short-fact examples), chosen by index before any of its results existed. The task score gives the three long-text tasks equal weight. Values on the subset differ slightly from Table~\ref{tab:main}.

\paragraph{Retrieval test.} We generated 60 examples each of multi-key needles, multi-value needles, variable tracking and most common words, with 5--8K tokens. They follow RULER~\citep{ruler} but are not its official data. The prompts end with an answer prefix, as in RULER. We added it after a trial run and before any result existed, because the full model otherwise explained its answer until the token limit.

\paragraph{New questions.} The questions of Section~\ref{sec:new} were drawn after the groups were final, and none of them had been used before. They are 300 validation questions of HotpotQA whose supporting paragraphs had not occurred before, filled up to about 4{,}900 words with paragraphs that had not been used either; the 50 examples each of DuReader and VCSUM in LongBench that the main test had left over; 120 examples with new short facts; and 60 new examples of each task of the retrieval test. The questions, the methods, the script and the rules were fixed before any method ran on them.

\paragraph{Longer texts.} At 16K and 32K tokens we use NarrativeQA~\citep{narrativeqa}, QMSum~\citep{qmsum}, GovReport~\citep{govreport}, MuSiQue~\citep{musique} and HotpotQA from LongBench, shortened in the middle to the target length (216--218 examples per model at 16K and 83 at 32K). For 64K and 128K see Appendix~\ref{app:xlong}.

\paragraph{Metrics.} KL is measured at one position per block. The task score is F1 for HotpotQA and ROUGE-L~\citep{rouge} over characters for the Chinese tasks (the official metric splits words with jieba). An answer to a short-fact question counts only if it matches the right one exactly. Intervals are 95\% cluster bootstrap intervals over documents with 10{,}000 resamples.

\paragraph{Licences.} Qwen3, the KVzap scorer, kvpress and PG-19 are released under Apache~2.0, Llama-3.1 under the Llama~3.1 Community License, HotpotQA under CC BY-SA~4.0, and LongBench, from which we take DuReader, VCSUM and the other long texts, under the MIT licence. The Python files in the training text come from open-source packages with their own licences. We use all of them for research only.

\subsection{Training and decoding}
\label{app:training}
\paragraph{Optimisation.} All parts are trained with AdamW without weight decay, with a cosine schedule after a linear warm-up and with gradients clipped at norm 1. The boundary predictor and the merger from which all layouts start take 500 steps with a learning rate of $5\cdot10^{-4}$ and 50 warm-up steps; the final merger of each layout takes 400 steps with the same rate and 30 warm-up steps. The factors $g_r$ and $h_r$ start at 1 and have a learning rate of $5\cdot10^{-3}$. A step uses two sequences of 2048 tokens. The scorer takes 1500 steps with one sequence of about 4K tokens each. Its learning rate is $10^{-4}$ for the part that starts from KVzap and $10^{-3}$ for the new part, with 50 warm-up steps.

\paragraph{Training text.} The boundary predictor and the starting merger are trained on novels from PG-19~\citep{pg19}. For the scorer and the final mergers, about 60\% of the sequences come from these novels and 40\% from the source files of installed Python packages.

\paragraph{Decoding.} All answers are generated greedily with the chat template of the model; Qwen3 runs in non-thinking mode. An answer has at most 32 tokens for HotpotQA, 128 for DuReader, 512 for VCSUM, 8 for a short fact, and 32 to 96 in the retrieval test.

\subsection{Cache size}
\label{app:audit}
Every run logged the number of entries. All merging layouts write exactly $nH/R$ entries in every block, and the H2O- and SnapKV-style methods keep exactly as many tokens. KVzap's threshold keeps 13.3--13.5\% of the tokens in the main test, slightly more than the 12.5\% of the others. All entries have the size of one token, plus one scalar bias for merged entries.

\section{More on the comparison with other methods}
\label{app:main}
Table~\ref{tab:groupsci} gives the intervals behind Sections~\ref{sec:main} and~\ref{sec:which}. The rule for the three controls asked for a significantly lower KL and for intervals that exclude a loss of more than 2 points in task score and more than 1 point in short-fact recall. The rules for the layouts with our scorer and our merger asked for a significantly lower KL. All were met on both models. For our earlier version (Appendix~\ref{app:cuts}) the rule against the controls was stricter: KL had to be at least 10\% lower and the recall of short facts significantly higher. Our method meets this rule, too.

\begin{table}[t]
\centering\small
\fitwide{\begin{tabular}{lrrrrrr}
\toprule
 & \multicolumn{4}{c}{Main test} & \multicolumn{2}{c}{Retrieval test} \\
\cmidrule(lr){2-5}\cmidrule(lr){6-7}
Ours against & KL (\%) & Score & Agree & Short & KL (\%) & Recall \\
\midrule
\multicolumn{7}{l}{\textbf{Qwen3-8B}} \\
DMC-style & $-53.8$ $[-55.9,-51.6]$ & $+1.6$ $[+0.4,+2.8]$ & $+7.7$* & $+19.8$* & $-66.9$ $[-68.5,-65.2]$ & $+10.4$ $[+7.8,+13.1]$ \\
NCA-style & $-51.2$ $[-53.4,-48.8]$ & $+1.1$ $[-0.2,+2.4]$ & $+10.0$* & $+9.6$* & $-55.3$ $[-57.0,-53.4]$ & $+13.5$ $[+11.3,+15.9]$ \\
KVzap & $-77.7$ $[-78.8,-76.6]$ & $+0.6$ $[-0.7,+2.0]$ & $+11.3$* & $+14.7$* & $-82.1$ $[-82.8,-81.2]$ & $+16.3$ $[+13.9,+18.8]$ \\
NCA-style, our scorer & $-32.1$ $[-34.9,-29.5]$ & $+0.4$ $[-0.5,+1.3]$ & $+4.2$* & $+0.7$* & $-39.7$ $[-41.5,-37.6]$ & $+3.7$ $[+1.7,+5.6]$ \\
pair-conflict cuts (App.~\ref{app:cuts}) & $-24.5$ $[-26.8,-22.2]$ & $-0.1$ $[-1.0,+0.7]$ & $+1.7$* & $+0.6$* & $-40.2$ $[-42.3,-38.1]$ & $+1.5$ $[-0.4,+3.4]$ \\
\cmidrule{1-7}
runs of 32 & $-25.9$ $[-31.0,-21.5]$ & $-0.2$ $[-1.7,+1.4]$ & $+4.9$* & $+0.0$\phantom{*} & -- & -- \\
DMC-style cuts & $-16.6$ $[-20.1,-12.9]$ & $-0.9$ $[-2.3,+0.5]$ & $+2.4$* & $+0.5$* & $-31.9$ $[-34.1,-29.5]$ & $+1.8$ $[-0.1,+3.7]$ \\
same conflict, only neighbours & $-17.5$ $[-19.2,-15.6]$ & $-0.3$ $[-1.0,+0.4]$ & $+1.3$* & $-0.1$\phantom{*} & $-25.9$ $[-27.9,-23.9]$ & $+1.1$ $[-0.5,+2.7]$ \\
groups by key distance & $-15.1$ $[-17.8,-12.4]$ & $-0.1$ $[-1.5,+1.3]$ & $+3.1$* & $+0.3$\phantom{*} & $-15.7$ $[-17.9,-13.3]$ & $+1.5$ $[-0.2,+3.2]$ \\
\midrule
\multicolumn{7}{l}{\textbf{Llama-3.1-8B}} \\
DMC-style & $-58.7$ $[-60.3,-57.1]$ & $+0.9$ $[-0.4,+2.2]$ & $+9.2$* & $+6.2$* & $-78.9$ $[-79.9,-77.6]$ & $+6.8$ $[+4.6,+9.0]$ \\
NCA-style & $-62.4$ $[-63.6,-61.1]$ & $+0.0$ $[-1.5,+1.6]$ & $+12.9$* & $+5.3$* & $-77.8$ $[-78.9,-76.5]$ & $+7.6$ $[+5.4,+9.9]$ \\
KVzap & $-77.9$ $[-78.6,-77.1]$ & $+2.7$ $[+1.1,+4.3]$ & $+14.7$* & $+21.7$* & $-86.7$ $[-87.4,-85.9]$ & $+13.9$ $[+11.0,+17.1]$ \\
NCA-style, our scorer & $-32.8$ $[-34.5,-30.9]$ & $-0.2$ $[-1.1,+0.8]$ & $+2.8$* & $+0.1$\phantom{*} & $-43.7$ $[-46.4,-40.6]$ & $+2.8$ $[+1.5,+4.2]$ \\
pair-conflict cuts (App.~\ref{app:cuts}) & $-36.1$ $[-37.8,-34.2]$ & $-0.1$ $[-1.1,+0.9]$ & $+3.2$* & $+0.0$\phantom{*} & $-46.6$ $[-49.1,-43.5]$ & $+4.1$ $[+2.6,+5.6]$ \\
\cmidrule{1-7}
runs of 32 & $-15.5$ $[-19.1,-11.4]$ & $-0.5$ $[-1.7,+0.7]$ & $+1.9$\phantom{*} & $+0.0$\phantom{*} & -- & -- \\
DMC-style cuts & $-10.3$ $[-13.8,-6.3]$ & $-0.7$ $[-1.9,+0.5]$ & $+0.3$\phantom{*} & $-0.1$\phantom{*} & $-34.1$ $[-36.8,-30.9]$ & $+1.6$ $[+0.3,+2.9]$ \\
same conflict, only neighbours & $-13.8$ $[-15.5,-12.1]$ & $+0.2$ $[-0.7,+1.0]$ & $+0.8$\phantom{*} & $+0.0$\phantom{*} & $-33.3$ $[-36.4,-29.7]$ & $+1.6$ $[+0.2,+3.1]$ \\
groups by key distance & $-17.2$ $[-19.8,-14.7]$ & $+0.6$ $[-0.6,+1.9]$ & $+3.0$* & $+0.1$\phantom{*} & $-21.6$ $[-24.4,-17.9]$ & $+1.0$ $[-0.0,+2.1]$ \\
\bottomrule
\end{tabular}}
\caption{Our method against every other layout: change of KL with 95\% intervals, and differences in points (* interval excludes zero). The four layouts below the line in each block have our scorer and our merger, too; they were compared on 420 examples of the main test (the third on all 820), the others on all 820. The retrieval test has 240 examples.}
\label{tab:groupsci}
\end{table}

\subsection{Which answers change?}
\label{app:answers}
\begin{table}[t]
\centering\small
\fitcol{\begin{tabular}{llrrrrr}
\toprule
 & & Same & Reworded & Both wrong & Lost & Gained \\
\midrule
\multirow{5}{*}{Qwen} & Ours & 81.8 & 2.5 & 6.8 & 6.0 & 3.0 \\
 & DMC-style & 67.0 & 5.0 & 11.8 & 11.8 & 4.5 \\
 & NCA-style & 64.8 & 5.8 & 11.5 & 12.5 & 5.5 \\
 & KVzap & 64.8 & 6.0 & 11.2 & 11.8 & 6.2 \\
 & KVzip (offline) & 75.5 & 2.8 & 8.2 & 7.8 & 5.8 \\
\midrule
\multirow{5}{*}{Llama} & Ours & 82.2 & 2.8 & 8.5 & 3.2 & 3.2 \\
 & DMC-style & 72.5 & 4.0 & 11.8 & 6.8 & 5.0 \\
 & NCA-style & 72.8 & 3.5 & 9.8 & 8.5 & 5.5 \\
 & KVzap & 61.2 & 6.5 & 12.5 & 14.5 & 5.2 \\
 & KVzip (offline) & 70.2 & 5.0 & 9.0 & 8.0 & 7.8 \\
\bottomrule
\end{tabular}}
\caption{Answers to the 400 HotpotQA questions per model, compared with those of the full cache (\%). An answer counts as right if its F1 is at least 0.5. Same: equal after lower-casing and removing articles and punctuation. Reworded: both right. Lost: right with the full cache, wrong after compression. Gained: the reverse.}
\label{tab:answers}
\end{table}
\emph{Agree} in Table~\ref{tab:main} averages a word overlap over three tasks, two of which have long free answers in Chinese. A value near 60\% therefore does not mean that 40\% of the answers are wrong. Table~\ref{tab:answers} looks at the short answers of HotpotQA. The net loss of our method (lost minus gained) is $3.0$ points $[0.2,6.0]$ on Qwen and $0.0$ $[-2.5,+2.5]$ on Llama. For the three controls it is 5.5 to 7.2 points on Qwen, significant for each, and 1.8 to 9.2 points on Llama, significant for KVzap.

We read the 37 answers that our method lost on the two models. In 28 it names another entity or value (``Netflix'' for ``Univision''). In 2 it flips a comparison. In 4 the answer is incomplete or matches only in part. In the remaining 3 it is the right answer in other words (``singing'' for ``singer''), which the F1 threshold rejects. This analysis was not planned in advance.

\subsection{Retrieval test}
\label{app:ruler}
\begin{table}[t]
\centering\small
\fitcol{\begin{tabular}{lrrrrrr}
\toprule
Method & KL & Words & M-key & M-value & Track & Mean \\
\midrule
\multicolumn{7}{l}{\textbf{Qwen3-8B}} \\
Full cache & 0.0 & 89.7 & 100.0 & 95.4 & 63.7 & 87.2 \\
KVzip (offline) & -- & 65.0 & 100.0 & 82.5 & 49.0 & 74.1 \\
KVzap & 77.6 & 71.7 & 96.7 & 72.9 & 40.0 & 70.3 \\
DMC-style & 42.0 & 81.0 & 96.7 & 80.8 & 46.3 & 76.2 \\
NCA-style & 31.1 & 77.2 & 96.7 & 75.0 & 43.7 & 73.1 \\
NCA-style, our scorer & 23.0 & 86.5 & 100.0 & 92.1 & 53.3 & 83.0 \\
\textbf{Ours} & \textbf{13.9} & \textbf{87.3} & 100.0 & \textbf{94.6} & \textbf{64.7} & \textbf{86.6} \\
\midrule
\multicolumn{7}{l}{\textbf{Llama-3.1-8B}} \\
Full cache & 0.0 & 98.2 & 100.0 & 98.8 & 51.0 & 87.0 \\
KVzip (offline) & -- & 81.8 & 98.3 & 90.0 & 44.3 & 78.6 \\
KVzap & 82.5 & 81.7 & 86.7 & 78.8 & 38.3 & 71.4 \\
DMC-style & 51.9 & 90.5 & 96.7 & 87.9 & 39.0 & 78.5 \\
NCA-style & 49.4 & 84.8 & 98.3 & 88.8 & 39.0 & 77.7 \\
NCA-style, our scorer & 19.5 & 88.5 & 100.0 & 95.0 & 46.3 & 82.5 \\
\textbf{Ours} & \textbf{11.0} & \textbf{96.3} & 100.0 & \textbf{95.8} & \textbf{49.0} & \textbf{85.3} \\
\bottomrule
\end{tabular}}
\caption{Retrieval test in the style of RULER (240 examples per model): KL$\times10^3$ and recall (\%) for counting the most common words, multi-key needles, multi-value needles and variable tracking.}
\label{tab:ruler}
\end{table}
Table~\ref{tab:ruler} splits the recall of Table~\ref{tab:main} into the four tasks. Our recall is the highest of all compressed caches in every task.

\subsection{KVzip}
\label{app:kvzip}
\begin{table}[t]
\centering\small
\fitcol{\begin{tabular}{llrrr}
\toprule
 & & Ours & KVzip & Difference \\
\midrule
\multirow{4}{*}{Qwen} & Short & 99.3 & 90.6 & $+8.7$ $[+7.2,+10.2]$ \\
 & RULER & 86.6 & 74.1 & $+12.5$ $[+10.4,+14.6]$ \\
 & Agree & 59.4 & 54.5 & $+4.9$ $[+3.2,+6.6]$ \\
 & Score & 32.5 & 34.2 & $-1.7$ $[-3.0,-0.4]$ \\
\midrule
\multirow{4}{*}{Llama} & Short & 99.4 & 91.6 & $+7.8$ $[+6.5,+9.1]$ \\
 & RULER & 85.3 & 78.6 & $+6.7$ $[+4.7,+8.8]$ \\
 & Agree & 62.2 & 53.5 & $+8.7$ $[+7.0,+10.5]$ \\
 & Score & 36.5 & 36.8 & $-0.3$ $[-1.7,+1.1]$ \\
\bottomrule
\end{tabular}}
\caption{Our streaming method and KVzip at the same number of entries, with 95\% intervals.}
\label{tab:kvzip}
\end{table}
We fixed this comparison without a pass rule and report it whatever its sign (Table~\ref{tab:kvzip}). KVzip knows the whole context when it decides, but at $8\times$ it drops the other tokens, whereas ours are merged. We tested neither other compression rates nor longer texts.

\subsection{CentroidKV}
\label{app:centroid}
CentroidKV~\citep{centroidkv} is the published method closest to our groups that needs no training. After the whole prompt has been read, it merges tokens of one head whose keys are similar. In each round every chunk of 256 tokens is split alternately into two sets, each token of the first set is linked to the most similar one of the second, and the most similar pairs are merged. We ported it from the paper. Where the paper leaves a choice open, we use the keys as they are stored (after the rotary embedding), put an averaged entry in the place of its token from the second set, keep the merge ratio of the last printed round for all later rounds and let the last round end exactly at the budget. We learned only after our runs that the authors had released code. It makes the same choices, except that after each round it lists the unmerged tokens of the first set before the second set. It also departs from the paper in two points: the attention lacks the term $\log n$ for an entry that stands for $n$ tokens, and merging stops after ten rounds, before $1/8$ is reached. In both we follow the paper. Like KVzip, it compresses the context once, before the question arrives, so it has no KL. We ran it with the number of entries of the other methods ($1/8$) and with twice as many ($1/4$), the strongest compression tested in its paper. We had set no pass rule. With equal numbers of entries, our recall is 49--94 points higher on short facts and 46--74 points higher on the retrieval test; with twice as many entries for CentroidKV it is still 4.5--59.2 and 13--36 points higher (Table~\ref{tab:centroid}). As a check of the port: on HotpotQA with Llama-3.1-8B at $1/4$, the paper reports a drop from 59.8 to 52.1\% (its Table~10); on our HotpotQA questions the port drops from 65.0 to 55.3\%.
\begin{table*}[t]
\centering\small
\fitwide{\begin{tabular}{lrrrr}
\toprule
 & \multicolumn{3}{c}{Main test} & \multicolumn{1}{c}{Retrieval test} \\
\cmidrule(lr){2-4}\cmidrule(lr){5-5}
Ours against & Score & Agree & Short & Recall \\
\midrule
\multicolumn{5}{l}{\textbf{Qwen3-8B}} \\
KVzip & $-1.7$ $[-3.0,-0.4]$ & $+4.9$* & $+8.7$* & $+12.5$ $[+10.4,+14.6]$ \\
CentroidKV-style, $1/8$ kept & $+12.1$ $[+10.3,+13.8]$ & $+27.6$* & $+93.8$* & $+73.9$ $[+71.3,+76.5]$ \\
CentroidKV-style, $1/4$ kept & $+5.6$ $[+4.2,+7.0]$ & $+13.9$* & $+59.2$* & $+35.7$ $[+31.8,+39.6]$ \\
\midrule
\multicolumn{5}{l}{\textbf{Llama-3.1-8B}} \\
KVzip & $-0.3$ $[-1.7,+1.1]$ & $+8.7$* & $+7.8$* & $+6.7$ $[+4.7,+8.8]$ \\
CentroidKV-style, $1/8$ kept & $+12.0$ $[+10.3,+13.8]$ & $+25.6$* & $+49.0$* & $+46.3$ $[+42.2,+50.2]$ \\
CentroidKV-style, $1/4$ kept & $+4.9$ $[+3.3,+6.4]$ & $+13.0$* & $+4.5$* & $+12.6$ $[+9.6,+15.9]$ \\
\bottomrule
\end{tabular}}
\caption{Our method against two offline methods that read the whole context before they compress; differences in points, notation as in Table~\ref{tab:groupsci}. CentroidKV is our port.}
\label{tab:centroid}
\end{table*}

\subsection{Keeping only the most attended tokens}
\label{app:evict}
Against the H2O- and SnapKV-style methods our KL is 82--86\% lower and the task score about 15 points higher; short-fact recall is 99\% against 4--9\% (420 examples per model). The setting favours us, because both methods were designed to score tokens once the question is known. The comparison changes the scores as well as what happens to the other tokens, so it does not show how much of the gap is due to merging.

\subsection{Merging or dropping the rest}
\label{app:drop}
Does it pay to merge the tokens that are not kept? We spend the whole budget on the tokens with the highest scores of our scorer and drop the others. On the 420 examples, our groups lower KL by 67.8\% $[65.5,69.8]$ (Qwen) and 71.9\% $[70.5,73.3]$ (Llama) against this variant, and raise short-fact recall by 3.1 $[2.0,4.4]$ and 2.0 points $[1.2,2.9]$. The task score is level on Qwen ($+0.5$ $[-1.4,+2.4]$) and 2.7 points higher on Llama $[0.7,4.7]$. On the retrieval test, KL is 77 and 79\% lower and recall 4.4 $[2.1,6.8]$ and 2.2 points $[0.6,4.0]$ higher. We had set no rule for this comparison; the one that we had set for our cuts was not met (see Appendix~\ref{app:cutsdrop}).

\section{More on the groups}
\label{app:groups}

\paragraph{What the groups look like.} We stored the layouts of 16 test documents per model. A group holds 18.6 tokens on average on both models, spread over 38 (Qwen) and 37 (Llama) positions of the block. In 79 and 78\% of the groups, merged tokens of other groups lie between the members, so no cuts could have formed them. The exact tokens are 7.5\% of the text. The heads receive very different numbers of entries (Figure~\ref{fig:groups}b). These numbers describe the layout; they are not a tested claim.

\paragraph{How the rule was chosen.} We compared groups and cuts by the same conflict, both with 60\% exact tokens and the read-weighted merger, with the earlier version of our method (Appendix~\ref{app:cuts}) on 200 development examples per model. A variant had to lower KL by at least 8\% on both models without a clear loss in task score or recall. Both passed. KL fell by 33.7 and 36.7\% with groups and by 18.2 and 24.7\% with cuts (Qwen and Llama), and we continued with the groups, whose KL was lower by more than the 5\% that we had set for this choice. Their task score was significantly lower than that of the cuts there, by 1.3 and 2.6 points. On the test data we do not see this difference (Table~\ref{tab:groupsci}). On all 820 examples of the main test, the KL of the groups is 17.5\% $[15.6,19.2]$ (Qwen) and 13.8\% $[12.1,15.5]$ (Llama) lower than that of the cuts; the rule asked for lower KL on both models and was met.

\subsection{New questions}
\label{app:new}
\begin{table}[t]
\centering\small
\fitwide{\begin{tabular}{lrrrrrr}
\toprule
 & \multicolumn{4}{c}{New questions, long texts and short facts} & \multicolumn{2}{c}{New questions, retrieval} \\
\cmidrule(lr){2-5}\cmidrule(lr){6-7}
Ours against & KL (\%) & Score & Agree & Short & KL (\%) & Recall \\
\midrule
\multicolumn{7}{l}{\textbf{Qwen3-8B}} \\
DMC-style & $-51.3$ $[-54.5,-47.6]$ & $+1.6$ $[+0.2,+3.0]$ & $+7.0$* & $+19.1$* & $-67.1$ $[-68.9,-65.3]$ & $+9.4$ $[+6.8,+12.1]$ \\
NCA-style & $-52.0$ $[-54.2,-49.5]$ & $+0.5$ $[-1.0,+2.0]$ & $+7.2$* & $+8.7$* & $-55.5$ $[-57.8,-53.1]$ & $+11.1$ $[+9.0,+13.2]$ \\
KVzap & $-78.6$ $[-79.8,-77.4]$ & $+0.2$ $[-1.6,+2.0]$ & $+10.9$* & $+12.2$* & $-81.8$ $[-82.6,-80.8]$ & $+13.9$ $[+11.3,+16.5]$ \\
pair-conflict cuts (App.~\ref{app:cuts}) & $-25.1$ $[-28.9,-20.7]$ & $+0.3$ $[-0.8,+1.4]$ & $+1.8$* & $+0.5$\phantom{*} & $-38.0$ $[-40.3,-35.3]$ & $-1.3$ $[-3.1,+0.5]$ \\
\cmidrule{1-7}
runs of 32 & $-27.2$ $[-30.1,-24.5]$ & $+1.4$ $[+0.2,+2.6]$ & $+4.2$* & $+0.2$\phantom{*} & $-31.6$ $[-33.7,-29.4]$ & $+0.4$ $[-1.2,+2.0]$ \\
DMC-style cuts & $-19.4$ $[-23.3,-15.0]$ & $+0.8$ $[-0.2,+1.8]$ & $+2.6$* & $+0.4$\phantom{*} & $-33.6$ $[-35.5,-31.6]$ & $-0.8$ $[-2.2,+0.8]$ \\
groups by key distance & $-15.7$ $[-20.1,-11.6]$ & $+0.6$ $[-0.3,+1.4]$ & $+1.9$* & $-0.2$\phantom{*} & $-12.8$ $[-15.8,-9.7]$ & $-0.1$ $[-1.7,+1.5]$ \\
\midrule
\multicolumn{7}{l}{\textbf{Llama-3.1-8B}} \\
DMC-style & $-60.2$ $[-62.8,-57.5]$ & $+2.5$ $[+0.2,+4.8]$ & $+11.2$* & $+5.5$* & $-79.1$ $[-80.0,-78.3]$ & $+6.9$ $[+5.0,+8.8]$ \\
NCA-style & $-65.0$ $[-67.1,-62.9]$ & $-0.4$ $[-2.6,+2.0]$ & $+14.9$* & $+6.7$* & $-78.0$ $[-78.9,-77.0]$ & $+6.8$ $[+4.6,+9.2]$ \\
KVzap & $-77.9$ $[-78.9,-76.7]$ & $+1.8$ $[-0.6,+4.3]$ & $+16.2$* & $+23.0$* & $-87.3$ $[-87.8,-86.8]$ & $+12.5$ $[+9.9,+15.3]$ \\
pair-conflict cuts (App.~\ref{app:cuts}) & $-34.6$ $[-37.3,-31.7]$ & $+0.6$ $[-1.1,+2.3]$ & $+5.8$* & $-0.2$\phantom{*} & $-46.2$ $[-47.7,-44.7]$ & $+3.9$ $[+2.5,+5.5]$ \\
\cmidrule{1-7}
runs of 32 & $-21.1$ $[-24.2,-17.9]$ & $+0.8$ $[-0.9,+2.5]$ & $+6.3$* & $+0.2$\phantom{*} & $-34.8$ $[-36.4,-33.0]$ & $+1.4$ $[+0.0,+2.8]$ \\
DMC-style cuts & $-14.8$ $[-19.5,-9.8]$ & $+0.5$ $[-1.0,+2.2]$ & $+4.2$* & $-0.3$\phantom{*} & $-34.3$ $[-35.8,-32.9]$ & $+1.4$ $[+0.0,+3.0]$ \\
groups by key distance & $-18.7$ $[-22.6,-15.0]$ & $+0.5$ $[-1.3,+2.4]$ & $+7.6$* & $+0.3$\phantom{*} & $-21.2$ $[-23.0,-19.3]$ & $+0.8$ $[-0.6,+2.1]$ \\
\bottomrule
\end{tabular}}
\caption{The same comparisons on questions that no earlier round had used (520 and 240 examples per model). Layout as in Table~\ref{tab:groupsci}.}
\label{tab:newci}
\end{table}
Table~\ref{tab:newci} gives all intervals. The rules were those of the first test. For the three layouts that share our scorer and our merger they asked for lower KL, on the 520 questions and on the 240 retrieval questions, and were met. For our pair-conflict cuts the rule also had to exclude a loss of more than 2 points in task score, short facts and recall. This fails for the recall on Qwen, which is 84.4\% against 85.7\% (full cache: 87.6\%). The groups are behind in variable tracking (56.3 against 62.3\%) and in counting words (86.2 against 87.8\%), and ahead in finding several values (95.0 against 92.5\%). On Llama recall is 85.2\% against 81.3\% (full cache: 85.5\%). On both sets of retrieval questions together, the difference is $+0.1$ $[-1.2,+1.5]$ points on Qwen and $+4.0$ $[+3.0,+5.1]$ on Llama. For the three controls the rule asked for lower KL and had to exclude a loss of more than 2 points in the task score and of more than 1 point in short facts. On Qwen all of this holds. On Llama one condition fails: against the NCA-style layout, the interval of the task score reaches down to $-2.6$. The 820 examples of the main test had excluded such a loss ($+0.0$ $[-1.5,+1.6]$), and so do both sets together ($-0.2$ $[-1.5,+1.1]$). Short-fact recall is 8.7--19.1 points higher than with the controls on Qwen and 5.5--23.0 points on Llama, and recall on the new retrieval questions 9.4--13.9 and 6.8--12.5 points.

\subsection{KL and the task metrics}
\label{app:kltask}
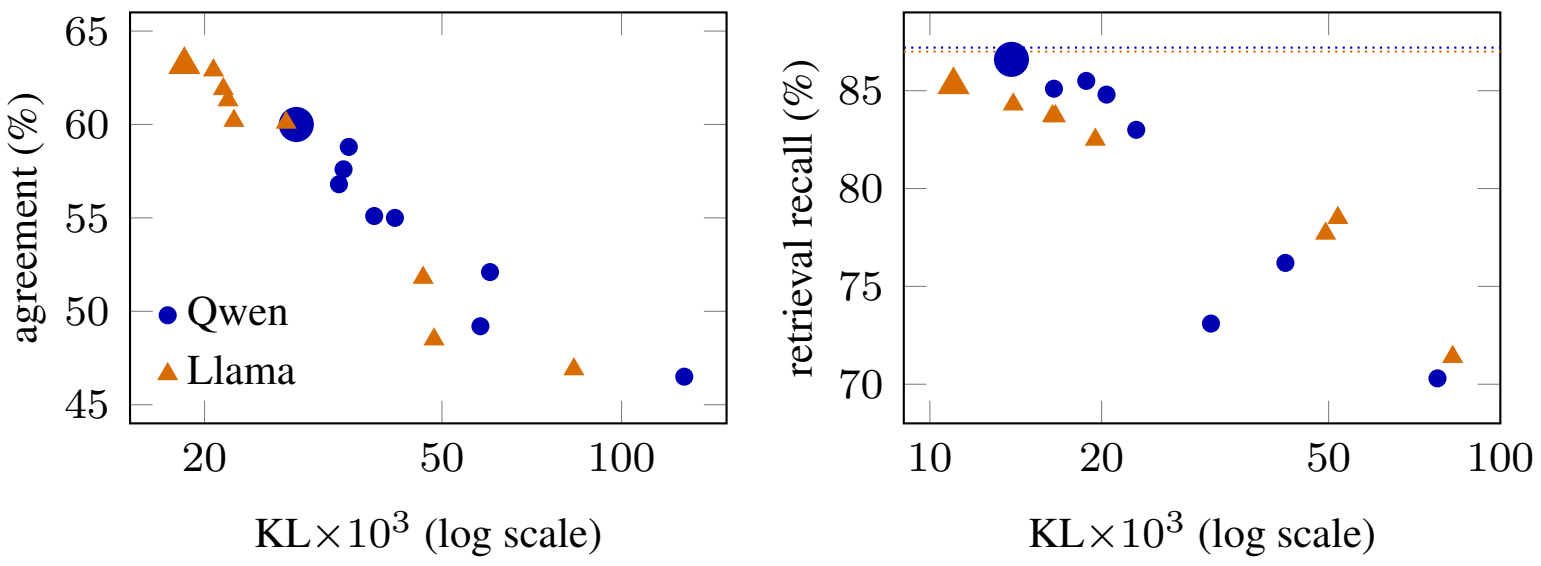
\begin{figure}[t]
\centering
\tikzset{qwP/.style={only marks, blue!70!black, mark=*, mark size=1.5pt}, llP/.style={only marks, orange!85!black, mark=triangle*, mark size=1.9pt}}
\begin{tikzpicture}
\begin{axis}[width=0.54\cw, height=4.3cm, xmode=log, log ticks with fixed point, xtick={10,20,50,100}, xmin=15, xmax=150, ymin=44, ymax=66, ytick={45,50,55,60,65}, xlabel={KL$\times10^3$ (log scale)}, ylabel={agreement (\%)}, tick label style={font=\scriptsize}, label style={font=\scriptsize}, ylabel style={yshift=-4pt}, legend style={font=\scriptsize, at={(0.02,0.02)}, anchor=south west, draw=none, fill=none}, legend cell align=left]
\addplot[qwP] coordinates {(34.9,58.8) (34.2,57.6) (38.5,55.1) (33.6,56.8) (41.7,55.0) (60.2,52.1) (58.0,49.2) (127.4,46.5)};
\addlegendentry{Qwen}
\addplot[only marks, blue!70!black, mark=*, mark size=3.1pt, forget plot] coordinates {(28.5,60.0)};
\addplot[llP] coordinates {(21.5,61.9) (20.7,62.9) (21.9,61.3) (22.4,60.2) (27.4,60.1) (46.5,51.8) (48.5,48.5) (83.2,46.9)};
\addlegendentry{Llama}
\addplot[only marks, orange!85!black, mark=triangle*, mark size=3.1pt, forget plot] coordinates {(18.5,63.2)};
\end{axis}
\begin{axis}[xshift=0.5*\cw, width=0.54\cw, height=4.3cm, xmode=log, log ticks with fixed point, xtick={10,20,50,100}, xmin=9, xmax=100, ymin=68, ymax=89, ytick={70,75,80,85}, xlabel={KL$\times10^3$ (log scale)}, ylabel={retrieval recall (\%)}, tick label style={font=\scriptsize}, label style={font=\scriptsize}, ylabel style={yshift=-4pt}, legend style={font=\scriptsize, at={(0.02,0.02)}, anchor=south west, draw=none, fill=none}, legend cell align=left]
\addplot[qwP] coordinates {(18.8,85.5) (20.4,84.8) (16.5,85.1) (23.0,83.0) (42.0,76.2) (31.1,73.1) (77.6,70.3)};
\addplot[only marks, blue!70!black, mark=*, mark size=3.1pt, forget plot] coordinates {(13.9,86.6)};
\addplot[blue!70!black, densely dotted, forget plot] coordinates {(9,87.2) (100,87.2)};
\addplot[llP] coordinates {(16.4,83.7) (16.6,83.7) (14.0,84.3) (19.5,82.5) (51.9,78.5) (49.4,77.7) (82.5,71.4)};
\addplot[only marks, orange!85!black, mark=triangle*, mark size=3.1pt, forget plot] coordinates {(11.0,85.3)};
\addplot[orange!85!black, densely dotted, forget plot] coordinates {(9,87.0) (100,87.0)};
\end{axis}
\end{tikzpicture}
\caption{KL and the task metrics at $8\times$: nine layouts (left: 420 examples of the main test; right: retrieval test, eight layouts). Large marks: our method. Layouts with lower KL agree more with the full cache and recall more. Near the full cache (dotted lines), a further drop in KL can add only little recall.}
\label{fig:task}
\end{figure}

Figure~\ref{fig:task} sets KL against the agreement with the full cache and against the recall of the retrieval test. The points are the layouts of Tables~\ref{tab:main} and~\ref{tab:layouts}. Within a model, both measures follow KL closely: the rank correlation of KL with agreement is $-0.92$ (Qwen) and $-1.00$ (Llama) over nine layouts, that with recall $-0.95$ and $-0.97$ over eight. For recall, however, the relation flattens near the full cache. The layouts with our scorer differ by up to a factor of 1.8 in KL on the retrieval test but by less than 4 points in recall, and the recall of our method is only 0.6 (Qwen) and 1.7 points (Llama) below that of the full cache. We looked at this relation after the tests; it is a description, not a tested claim.

\subsection{17 further tasks}
\label{app:tasks}
\begin{table}[t]
\centering\small
\setlength{\tabcolsep}{4pt}
\fitwide{\begin{tabular}{l rrrrrrr c rrrrrrr}
\toprule
 & \multicolumn{7}{c}{Qwen3-8B} & & \multicolumn{7}{c}{Llama-3.1-8B} \\
\cmidrule{2-8}\cmidrule{10-16}
Task & Ours & DMC cuts$^\dagger$ & Key dist.$^\dagger$ & Runs$^\dagger$ & DMC & NCA & KVzap & & Ours & DMC cuts$^\dagger$ & Key dist.$^\dagger$ & Runs$^\dagger$ & DMC & NCA & KVzap \\
\midrule
2WikiMQA & \textbf{24.3} & 30.0 & 27.4 & 31.5 & 64.3 & 56.7 & 125.9 & & \textbf{13.1} & 15.8 & 16.7 & 16.6 & 40.9 & 37.8 & 73.9 \\
MuSiQue & \textbf{19.9} & 27.8 & 24.2 & 28.5 & 61.4 & 51.9 & 120.5 & & \textbf{12.0} & 15.0 & 15.4 & 16.1 & 36.1 & 39.5 & 76.7 \\
MultiFieldQA (en) & \textbf{43.8} & 53.8 & 54.2 & 59.2 & 96.6 & 84.0 & 147.0 & & \textbf{25.1} & 26.4 & 34.6 & 34.3 & 66.1 & 54.9 & 94.3 \\
MultiFieldQA (zh) & \textbf{31.1} & 36.1 & 35.6 & 35.6 & 83.2 & 73.3 & 135.5 & & \textbf{21.3} & 23.1 & 23.7 & 21.8 & 64.8 & 57.9 & 79.1 \\
Qasper & \textbf{28.3} & 42.5 & 37.5 & 40.1 & 88.5 & 90.1 & 178.4 & & \textbf{24.3} & 29.2 & 29.4 & 30.4 & 72.1 & 61.4 & 117.4 \\
TriviaQA & \textbf{21.2} & 30.1 & 24.5 & 28.1 & 52.9 & 49.1 & 111.0 & & \textbf{11.2} & 16.5 & 14.9 & 15.6 & 37.7 & 40.1 & 76.0 \\
GovReport & \textbf{27.8} & 40.5 & 36.6 & 38.4 & 74.2 & 66.9 & 135.0 & & \textbf{14.9} & 21.2 & 20.5 & 21.3 & 51.9 & 45.3 & 86.7 \\
QMSum & \textbf{30.4} & 44.6 & 38.5 & 47.2 & 85.0 & 78.5 & 183.5 & & \textbf{20.9} & 25.8 & 27.4 & 28.6 & 55.9 & 52.9 & 104.3 \\
MultiNews & \textbf{31.5} & 41.0 & 42.8 & 41.2 & 78.4 & 74.9 & 111.1 & & \textbf{15.3} & 22.2 & 20.2 & 22.2 & 46.4 & 46.2 & 86.9 \\
SAMSum & \textbf{28.4} & 36.1 & 33.1 & 42.0 & 57.7 & 71.9 & 112.4 & & \textbf{11.5} & 17.7 & 16.7 & 19.3 & 42.9 & 35.9 & 74.5 \\
TREC & \textbf{16.8} & 25.2 & 19.0 & 26.5 & 49.1 & 49.3 & 63.5 & & \textbf{12.5} & 22.5 & 16.6 & 24.5 & 32.8 & 35.6 & 59.0 \\
LSHT (zh) & \textbf{28.3} & 36.0 & 33.2 & 37.3 & 52.5 & 57.9 & 125.4 & & \textbf{14.4} & 16.9 & 18.2 & 19.4 & 39.3 & 35.8 & 63.8 \\
PassageCount & 25.2 & 29.2 & 36.6 & 27.1 & 78.6 & \textbf{24.9} & 65.2 & & 25.5 & \textbf{19.9} & 66.0 & 38.7 & 47.6 & 27.3 & 52.4 \\
PassageRetrieval (en) & \textbf{19.4} & 23.5 & 22.5 & 27.4 & 38.9 & 37.8 & 107.3 & & \textbf{10.5} & 13.6 & 14.2 & 14.0 & 26.2 & 31.9 & 77.9 \\
PassageRetrieval (zh) & \textbf{24.1} & 30.0 & 38.5 & 37.1 & 48.2 & 48.0 & 120.6 & & \textbf{12.9} & 16.6 & 15.8 & 17.2 & 30.9 & 36.6 & 69.6 \\
LCC (code) & \textbf{13.8} & 20.7 & 17.4 & 17.1 & 52.1 & 37.6 & 73.8 & & \textbf{11.4} & 16.7 & 15.9 & 17.6 & 45.0 & 30.6 & 55.2 \\
RepoBench-P (code) & \textbf{44.3} & 48.4 & 54.1 & 52.4 & 92.9 & 81.5 & 116.4 & & \textbf{11.7} & 15.8 & 15.9 & 16.5 & 46.7 & 31.8 & 61.2 \\
\midrule
mean KL & \textbf{27.0} & 35.0 & 33.9 & 36.3 & 67.9 & 60.9 & 119.6 & & \textbf{15.8} & 19.7 & 22.5 & 22.0 & 46.1 & 41.3 & 77.0 \\
mean agreement & \textbf{74.0} & 71.6 & 71.8 & 71.3 & 65.7 & 61.4 & 57.7 & & 71.4 & \textbf{71.6} & 67.1 & 68.9 & 60.5 & 59.9 & 55.0 \\
mean task score & 49.1 & 48.6 & 49.1 & \textbf{49.6} & 46.0 & 41.0 & 43.5 & & 48.6 & 48.5 & 46.5 & 48.9 & \textbf{50.0} & 44.1 & 43.2 \\
\bottomrule
\end{tabular}}
\caption{KL$\times10^3$ on 17 further tasks of LongBench, 20 examples each, at $8\times$; below, the means over the tasks, also of the agreement with the full cache and of the task score (\%), which is 49.9 (Qwen) and 49.5 (Llama) with the full cache. $^\dagger$With our scorer and our merger.}
\label{tab:tasks}
\end{table}
The long texts of our tests come from three tasks of LongBench~\citep{longbench}. To see whether the results depend on these tasks, we ran the other tasks at the very end, 20 examples each, cut to 8K tokens. NarrativeQA is missing, because all its stories were in our development data. The rule asked for lower mean KL than with each of the six other layouts on both models and was met. KL is 20--30\% lower than with the three layouts that have our scorer and our merger, and lower on 16--17 of the 17 tasks; against the three controls it is 56--80\% lower, on 16--17 of the tasks (Table~\ref{tab:tasks}).

\paragraph{The exception is PassageCount.} On Llama, DMC-style cuts with our scorer and our merger have the lower KL there (19.9 against our 25.5, in $10^{-3}$); on Qwen, the NCA-style layout is level with ours. The texts of this task repeat whole paragraphs, and the question is how many different ones there are. After the verdict we ran its 20 texts once more, without a rule, and kept the KL at every position. On Llama, the loss arises in the repeated paragraphs, which hold 42\% of the positions: they add 17.1 to our mean KL and 10.5 to that of the cuts (difference 6.6 $[0.8,13.1]$). At all other positions our KL is not higher ($-0.9$ $[-2.6,+0.8]$). The numbers of the paragraphs take up only 1\% of the positions and play no role. On Qwen, the two are level in the repeated paragraphs ($-0.3$ $[-5.4,+4.6]$). A likely reason: the model copies a repeated paragraph from its first occurrence, so every token of that paragraph is read once, each by another query, and the scorer cannot foresee this.

\paragraph{Task scores.} With 340 examples per model, differences in the task score cannot be settled: on Llama the DMC-style control scores 50.0, more than the full cache itself (49.5; Qwen 49.9), although its KL is almost three times ours. Over all long texts of about 8K tokens with these layouts, 2{,}080 answers of both models together, our task score differs by $-0.1$ $[-0.8,+0.7]$ points from DMC-style cuts, by $+0.7$ $[-0.0,+1.5]$ from groups by key distance and by $+0.5$ $[-0.4,+1.2]$ from runs of 32.

\subsection{Without the predicted reads}
\label{app:oldmerger}
\paragraph{In the conflict.} We left the factor $\rho_i\rho_j$ out of Eq.~\eqref{eq:conflict}, as we do in very long texts (\S\ref{sec:long}). The exact tokens and the merger stay the same, and nothing is trained again. We ran the groups with the factor once more in the same program, so their KL differs slightly from Table~\ref{tab:layouts}. On the 420 examples it is 28.6 (Qwen) and 18.7 (Llama), against 35.3 and 21.8 without the factor. That is 18.9\% $[16.3,21.6]$ and 14.4\% $[11.6,17.1]$ lower; the rule asked for lower KL on both models and was met. On the retrieval test the factor lowers KL by 22.1\% $[19.6,24.5]$ and 18.2\% $[15.5,20.5]$. Without it, our groups are no better on the main test than groups formed by the distance of the keys alone: KL is 5.0\% higher $[2.0,8.4]$ on Qwen and 2.7\% lower $[0.0,5.5]$ on Llama. At this length, it is thus the predicted reads that set our groups apart. Even without them, KL is 39--72\% (Qwen) and 53--74\% (Llama) lower than with the three controls, and short-fact recall 4.9--21.4 points higher.

\paragraph{In the merger.} The read-weighted merger differs from that of our earlier version (Eq.~\ref{eq:pool}) in two ways: it sees the scores, and it averages the keys after the rotary embedding. We trained the merger for the same groups with each change on its own, always with the same recipe (Table~\ref{tab:merger}); without the scores, $g_r=0$ and $\beta_S=\log|S|+\beta_r$ in Eq.~\eqref{eq:readmerge}. The rule asked for lower KL with the scores than without them, everything else being equal, on both models, and was met: KL is 7.6\% $[5.2,9.9]$ (Qwen) and 24.2\% $[21.7,26.6]$ (Llama) lower on the 420 examples, and 13.3\% $[11.6,15.0]$ and 18.7\% $[15.8,21.3]$ on the retrieval test. The task metrics hardly change: the score differs by $-0.2$ $[-1.4,+0.9]$ and $0.0$ points $[-1.4,+1.3]$, and only the agreement on Qwen is significantly higher, by 2.6 points $[0.9,4.2]$. Averaging the keys after rather than before the rotary embedding brings nothing by itself: without the scores, KL is 2.7\% $[0.0,6.2]$ and 1.9\% $[-0.8,4.3]$ higher. With the scores, it is 3.3\% $[0.2,6.9]$ and 1.0\% $[-1.3,3.4]$ higher, and level on the retrieval test ($+0.7$ and $-1.1\%$, neither significant). The gain thus comes from the scores alone. They lower KL just as much when the keys are averaged before the embedding, by 8.1\% $[4.8,11.0]$ and 23.6\% $[21.0,26.2]$. An earlier test compared both changes together with the old merger; its rule was met as well, with 5.3\% $[1.4,8.5]$ and 23.3\% $[21.0,25.6]$ lower KL. With the old merger on both sides, the KL of the groups is 17.6\% lower than that of our cuts, on Qwen $[15.1,20.0]$ and on Llama $[14.3,20.6]$.

\begin{table}[t]
\centering\small
\setlength{\tabcolsep}{4pt}
\fitcol{\begin{tabular}{llrrrrrrrr}
\toprule
 & & \multicolumn{4}{c}{Qwen3-8B} & \multicolumn{4}{c}{Llama-3.1-8B} \\
\cmidrule(lr){3-6}\cmidrule(lr){7-10}
Keys averaged & Scores & KL$_\text{main}$ & Score & KL$_\text{retr}$ & Recall & KL$_\text{main}$ & Score & KL$_\text{retr}$ & Recall \\
\midrule
before RoPE & no & 30.1 & 34.6 & -- & -- & 24.2 & 39.2 & -- & -- \\
after RoPE & no & 30.9 & 34.8 & 16.0 & 86.1 & 24.6 & 39.1 & 13.3 & 85.3 \\
before RoPE & yes & 27.7 & 34.4 & 13.8 & 85.8 & 18.5 & 39.3 & 11.0 & 85.5 \\
after RoPE & yes (ours) & 28.6 & 34.6 & 13.9 & 86.2 & 18.7 & 39.0 & 10.8 & 85.2 \\
\bottomrule
\end{tabular}}
\caption{The merger with and without each of the two changes, for the same groups and the same exact tokens: keys averaged before or after the rotary embedding (RoPE), merge weights and bias with or without the scores. KL$_\text{main}$ and score: 420 examples of the main test. KL$_\text{retr}$ and recall: retrieval test. The first row comes from an earlier run with our older program and the others from the faster one (Appendix~\ref{app:history}), so our own numbers differ slightly from Table~\ref{tab:layouts}.}
\label{tab:merger}
\end{table}

\paragraph{Each part of the conflict.} Table~\ref{tab:ablation} leaves out one part of Eq.~\eqref{eq:conflict} at a time, on development data. Every part is needed on both models. Without the distance of the keys KL is 13.0\% (Qwen) and 19.2\% (Llama) higher, without that of the values 10.6 and 9.6\%, and without the predicted reads 26.7 and 28.9\%. The predicted reads alone do not suffice either: KL is then 77.9 and 70.3\% higher. The second part of the table varies the share of exact tokens. We had taken over the 60\% from our earlier version and never tuned them for the groups: on these data, a share of 40 or 50\% would lower KL by another 4--8\%, whereas 70 or 80\% raise it by 11--28\%.
\begin{table}[t]
\centering\small
\renewcommand{\arraystretch}{1.2}
\fitcol{\begin{tabular}{lrrrr}
\toprule
 & \multicolumn{2}{c}{Qwen3-8B} & \multicolumn{2}{c}{Llama-3.1-8B} \\
\cmidrule(lr){2-3}\cmidrule(lr){4-5}
Pair cost & KL & change (\%) & KL & change (\%) \\
\midrule
$\rho_i\rho_j\,\delta^K_{ij}\delta^V_{ij}$ (ours) & 26.5 &  & 16.0 &  \\
$\rho_i\rho_j\,\delta^V_{ij}$ & 30.0 & $+13.0$ $[+9.3,+16.8]$ & 19.1 & $+19.2$ $[+13.7,+25.4]$ \\
$\rho_i\rho_j\,\delta^K_{ij}$ & 29.3 & $+10.6$ $[+7.0,+14.0]$ & 17.5 & $+9.6$ $[+5.1,+14.4]$ \\
$\rho_i\rho_j$ & 47.2 & $+77.9$ $[+70.4,+85.9]$ & 27.2 & $+70.3$ $[+62.5,+78.0]$ \\
$\delta^K_{ij}\delta^V_{ij}$ & 33.6 & $+26.7$ $[+20.6,+33.7]$ & 20.6 & $+28.9$ $[+23.2,+34.5]$ \\
\midrule
40\% exact tokens & 24.3 & $-8.3$ $[-12.7,-4.0]$ & 15.0 & $-6.1$ $[-10.8,-0.6]$ \\
50\% & 24.4 & $-8.2$ $[-12.6,-4.2]$ & 15.3 & $-4.0$ $[-7.3,-0.5]$ \\
70\% & 29.6 & $+11.7$ $[+7.5,+16.5]$ & 17.7 & $+10.8$ $[+5.3,+17.1]$ \\
80\% & 33.9 & $+27.7$ $[+22.5,+32.9]$ & 19.1 & $+19.4$ $[+12.9,+26.6]$ \\
\bottomrule
\end{tabular}}
\caption{Parts of the conflict, and share of exact tokens, on 200 development examples of 8K tokens per model at $8\times$: KL$\times10^3$ and its change against our setting. The merger is the one trained for our setting.}
\label{tab:ablation}
\end{table}

\subsection{Second training seed}
\label{app:seed}
We trained the scorer and the merger once more with another seed. The groups then have a KL of 27.9 (Qwen) and 17.9 (Llama) on the 420 examples, against 28.5 and 18.5 with the first seed ($-2.1\%$ $[-6.1,+1.3]$ and $-3.5\%$ $[-6.8,-0.3]$). Against the DMC-style, NCA-style and KVzap controls KL is 54, 52 and 78\% lower on Qwen and 62, 63 and 79\% on Llama, and no task score is lower. The rule compared the groups with the earlier version of our method, whose scorer was also trained with the second seed. KL is 22.7\% $[19.6,25.6]$ and 39.4\% $[36.9,41.9]$ lower, short facts do not suffer, and the task score differs by $+0.2$ $[-1.3,+1.6]$ and $-1.0$ points $[-2.2,+0.3]$. The rule excluded a loss of more than 2 points and was therefore \emph{not} met, by 0.2 points on Llama. On all 820 examples and with the first seed, the difference on Llama is $-0.1$ $[-1.1,+0.9]$.

We also trained the two closest alternatives again with the second seed: DMC-style cuts and groups by key distance, both with our scorer and our merger. The rule asked for a lower KL of our groups against both on both models and was met. On the 420 examples, KL is 18.1\% $[15.0,21.2]$ and 19.0\% $[15.7,22.3]$ lower on Qwen and 11.5\% $[8.2,14.6]$ and 16.5\% $[13.4,19.8]$ lower on Llama, much as with the first seed (Table~\ref{tab:groupsci}). On the retrieval test KL is 20--34\% lower. Recall is 2.7 $[0.9,4.5]$ and 1.9 points $[0.3,3.5]$ higher on Qwen and level on Llama. One measure favors DMC-style cuts: on the retrieval test of Llama, their answers agree more with those of the full cache, by 3.1 points $[1.1,5.2]$ (2.6 $[0.4,4.8]$ with the first seed).

\subsection{A third model, with a scorer trained from scratch}
\label{app:third}
The scorers of our two 8B models start from the released KVzap scorers. To see whether the method needs this start, we trained a scorer for Qwen3-4B from random weights, with the same texts, target and number of steps as the others, and then one merger for each layout. On held-out natural text this scorer finds 58\% of what a perfect choice would keep, against 54 and 63\% for the two 8B models. We ran the 420 examples of the main test and the retrieval test at $8\times$. The rule asked for lower KL than with the three layouts that use the same scorer and their own merger, and than the DMC-style control, and was met: KL is 13--21\% and 49\% lower (Table~\ref{tab:third}). On the retrieval test it is 14--34\% and 62\% lower, and our recall is 82.0\%, against 69.6--80.5\% for the others. NCA-style and KVzap are missing because no released scorer exists for this model.
\begin{table*}[t]
\centering\small
\fitwide{\begin{tabular}{lrrrrrr}
\toprule
 & \multicolumn{4}{c}{420 examples of the main test} & \multicolumn{2}{c}{Retrieval test} \\
\cmidrule(lr){2-5}\cmidrule(lr){6-7}
Ours against & KL (\%) & Score & Agree & Short & KL (\%) & Recall \\
\midrule
\multicolumn{7}{l}{\textbf{Qwen3-4B}} \\
DMC-style cuts & $-12.8$ $[-17.0,-8.4]$ & $-1.1$ $[-2.9,+0.5]$ & $-1.0$\phantom{*} & $+0.3$\phantom{*} & $-32.4$ $[-34.7,-30.0]$ & $+2.2$ $[+0.4,+4.2]$ \\
groups by key distance & $-14.0$ $[-17.1,-11.2]$ & $+1.4$ $[-0.0,+2.8]$ & $+1.8$\phantom{*} & $+0.3$\phantom{*} & $-14.4$ $[-16.7,-12.3]$ & $+1.9$ $[+0.1,+3.7]$ \\
runs of 32 & $-21.0$ $[-24.2,-17.8]$ & $-0.8$ $[-2.4,+0.7]$ & $+0.5$\phantom{*} & $-0.1$\phantom{*} & $-34.3$ $[-37.6,-31.1]$ & $+1.5$ $[-0.3,+3.5]$ \\
DMC-style & $-49.1$ $[-52.5,-45.3]$ & $+1.3$ $[-0.3,+3.1]$ & $+5.9$* & $+19.2$* & $-62.1$ $[-64.1,-60.0]$ & $+12.4$ $[+9.8,+15.1]$ \\
\bottomrule
\end{tabular}}
\caption{Our method on Qwen3-4B at $8\times$. The first three layouts have the same scorer and their own read-weighted merger. Notation as in Table~\ref{tab:groupsci}.}
\label{tab:third}
\end{table*}

\subsection{Reading only the best entries}
\label{app:topkg}
In compressed sparse attention a second stage lets each query read only some of the entries. We simulate an ideal second stage: each query head reads the 64 or 256 entries with the highest true attention scores, while the text is read and while the answer is generated, together with the first four tokens and the window. Every layout has our scorer and our merger, and nothing is trained for this. The rule asked for lower KL of our groups on the 420 examples than with DMC-style cuts, groups by key distance and runs of 32, for both numbers of entries and on both models, and was met: KL is 11--26\% lower when 256 entries are read and 4--21\% lower with 64 (Table~\ref{tab:topkg}). On the retrieval test it is 16--35 and 6--28\% lower, and recall is 0.4--2.0 points higher in all 12 comparisons, significantly in 5 of them. Against the DMC-style and NCA-style controls KL is 45--59 and 27--57\% lower on the 270 examples on which our cuts had missed this rule; the groups meet it. Reading fewer entries has its price: compared with reading all of them, the KL of our groups is level on Qwen and 8\% higher on Llama with 256 entries; with 64 it is 8 and 68\% higher. A trained selector would make mistakes that an oracle does not make.
\begin{table}[t]
\centering\small
\fitcol{\begin{tabular}{lrrr@{\hspace{9pt}}rrr@{\hspace{11pt}}rrr@{\hspace{9pt}}rrr}
\toprule
 & \multicolumn{6}{c}{Qwen3-8B} & \multicolumn{6}{c}{Llama-3.1-8B} \\
 & \multicolumn{3}{c}{KL} & \multicolumn{3}{c}{Recall (\%)} & \multicolumn{3}{c}{KL} & \multicolumn{3}{c}{Recall (\%)} \\
 & all & $k{=}256$ & $k{=}64$ & all & $k{=}256$ & $k{=}64$ & all & $k{=}256$ & $k{=}64$ & all & $k{=}256$ & $k{=}64$ \\
\midrule
\textbf{Ours} & 28.6 & 28.5 & 31.0 & 86.2 & 85.3 & 83.1 & 18.7 & 20.2 & 31.3 & 85.2 & 86.0 & 83.6 \\
DMC-style cuts & 34.2 & 34.4 & 37.5 & 84.8 & 84.7 & 82.5 & 20.7 & 22.6 & 32.4 & 83.7 & 85.0 & 81.7 \\
groups by key distance & 33.6 & 33.4 & 35.8 & 85.1 & 84.4 & 82.8 & 22.4 & 23.5 & 33.7 & 84.3 & 84.3 & 82.3 \\
runs of 32 & 38.5 & 38.3 & 39.4 & -- & 83.6 & 82.7 & 21.9 & 23.8 & 34.5 & -- & 84.6 & 81.9 \\
\bottomrule
\end{tabular}}
\caption{KL$\times10^3$ on the 420 examples and recall on the retrieval test when each query head reads all entries or only its best $k$. Every layout has our scorer and our merger. Our own numbers come from the faster program and differ slightly from Table~\ref{tab:layouts}.}
\label{tab:topkg}
\end{table}

\section{Longer texts and other compression rates}
\label{app:long}
Table~\ref{tab:overview} collects all comparisons of our groups with the three layouts that have our scorer and our merger, too. KL is lower in 74 of the 75, in 73 of them significantly; at 64K tokens it is higher than with DMC-style cuts (Appendix~\ref{app:xlong}).
\begin{table*}[!tp]
\centering\small
\maxwide{\begin{tabular}{lrrr}
\toprule
Test & DMC-style cuts & groups by key distance & runs of 32 \\
\midrule
\multicolumn{4}{l}{\textbf{Qwen3-8B}} \\
8K, main test & $-16.6$ $[-20.1,-12.9]$ & $-15.1$ $[-17.8,-12.4]$ & $-25.9$ $[-31.0,-21.5]$ \\
8K, retrieval test & $-31.9$ $[-34.1,-29.5]$ & $-15.7$ $[-17.9,-13.3]$ & -- \\
8K, new questions & $-19.4$ $[-23.3,-15.0]$ & $-15.7$ $[-20.1,-11.6]$ & $-27.2$ $[-30.1,-24.5]$ \\
8K, new retrieval questions & $-33.6$ $[-35.5,-31.6]$ & $-12.8$ $[-15.8,-9.7]$ & $-31.6$ $[-33.7,-29.4]$ \\
8K, second training seed & $-18.1$ $[-21.2,-15.0]$ & $-19.0$ $[-22.3,-15.7]$ & -- \\
8K, second seed, retrieval test & $-33.4$ $[-35.2,-31.5]$ & $-23.0$ $[-25.5,-20.6]$ & -- \\
8K, 17 further tasks & $-23.0$ $[-27.2,-17.8]$ & $-20.4$ $[-25.3,-15.7]$ & $-25.7$ $[-29.3,-21.4]$ \\
16K & $-24.8$ $[-27.2,-22.2]$ & $-17.5$ $[-19.1,-15.7]$ & $-27.5$ $[-29.6,-25.2]$ \\
32K & $-24.1$ $[-28.5,-20.9]$ & $-14.4$ $[-16.6,-12.2]$ & $-26.0$ $[-29.9,-22.3]$ \\
8K, $4\times$ & $-31.1$ $[-35.4,-25.8]$ & $-23.9$ $[-33.5,-15.1]$ & $-39.7$ $[-47.6,-33.2]$ \\
8K, $16\times$ & $-4.5$ $[-9.4,-0.7]$ & $-4.9$ $[-6.4,-3.4]$ & $-14.5$ $[-16.6,-12.4]$ \\
8K, $16\times$, retrieval test & $-7.7$ $[-9.6,-5.8]$ & $-8.3$ $[-9.4,-7.2]$ & $-21.8$ $[-23.1,-20.5]$ \\
\midrule
\multicolumn{4}{l}{\textbf{Llama-3.1-8B}} \\
8K, main test & $-10.3$ $[-13.8,-6.3]$ & $-17.2$ $[-19.8,-14.7]$ & $-15.5$ $[-19.1,-11.4]$ \\
8K, retrieval test & $-34.1$ $[-36.8,-30.9]$ & $-21.6$ $[-24.4,-17.9]$ & -- \\
8K, new questions & $-14.8$ $[-19.5,-9.8]$ & $-18.7$ $[-22.6,-15.0]$ & $-21.1$ $[-24.2,-17.9]$ \\
8K, new retrieval questions & $-34.3$ $[-35.8,-32.9]$ & $-21.2$ $[-23.0,-19.3]$ & $-34.8$ $[-36.4,-33.0]$ \\
8K, second training seed & $-11.5$ $[-14.6,-8.2]$ & $-16.5$ $[-19.8,-13.4]$ & -- \\
8K, second seed, retrieval test & $-34.2$ $[-36.9,-31.0]$ & $-20.5$ $[-23.3,-16.8]$ & -- \\
8K, 17 further tasks & $-19.8$ $[-23.2,-15.8]$ & $-29.7$ $[-33.1,-26.1]$ & $-28.2$ $[-31.7,-24.6]$ \\
16K & $-18.0$ $[-21.6,-13.5]$ & $-24.9$ $[-27.1,-22.8]$ & $-25.1$ $[-27.0,-23.2]$ \\
32K & $-14.9$ $[-30.5,-4.4]$ & $-21.5$ $[-23.3,-19.1]$ & $-20.2$ $[-21.8,-19.1]$ \\
64K, 48 new texts & $+14.5$ $[+8.8,+20.9]$ & $-9.6$ $[-13.5,-5.5]$ & $-12.7$ $[-16.8,-7.9]$ \\
128K, 32 new texts & $-13.4$ $[-16.0,-10.8]$ & $-19.7$ $[-21.6,-17.8]$ & $-43.8$ $[-45.2,-42.5]$ \\
128K, 32 further new texts & $-6.5$ $[-10.9,-1.8]$ & $-15.6$ $[-17.1,-14.0]$ & $-36.5$ $[-39.0,-34.0]$ \\
8K, $4\times$ & $-26.6$ $[-30.5,-22.1]$ & $-34.3$ $[-37.3,-31.3]$ & $-30.9$ $[-34.7,-26.7]$ \\
8K, $16\times$ & $-2.2$ $[-4.9,+0.5]$ & $-7.4$ $[-9.3,-5.5]$ & $-16.6$ $[-19.2,-14.1]$ \\
8K, $16\times$, retrieval test & $-17.8$ $[-19.7,-16.0]$ & $-10.4$ $[-11.8,-9.0]$ & $-26.2$ $[-28.2,-24.3]$ \\
\bottomrule
\end{tabular}}
\caption{Conflict groups against the three layouts that have our scorer and our merger, at every length and rate and with both training seeds: change of KL (\%) with 95\% intervals. At $8\times$ if no rate is given. At 128K tokens our method leaves out $\rho_i\rho_j$.}
\label{tab:overview}
\end{table*}

\subsection{16K and 32K tokens}
\begin{table}[t]
\centering\small
\fitcol{\begin{tabular}{lllrr}
\toprule
 &  & Against & KL (\%) & Score \\
\midrule
\multirow{6}{*}{16K} & \multirow{3}{*}{Qwen} & DMC-style & $-58.4$ $[-60.1,-56.5]$ & $+3.8$ $[+0.2,+7.5]$ \\
 &  & NCA-style & $-56.5$ $[-58.1,-54.7]$ & $+5.0$ $[+1.7,+8.7]$ \\
 &  & KVzap & $-81.4$ $[-82.2,-80.6]$ & $+6.0$ $[+2.7,+9.8]$ \\
\cmidrule(lr){2-5}
 & \multirow{3}{*}{Llama} & DMC-style & $-62.1$ $[-64.6,-59.0]$ & $+3.1$ $[+0.7,+5.7]$ \\
 &  & NCA-style & $-61.8$ $[-64.8,-57.4]$ & $+5.2$ $[+2.2,+8.5]$ \\
 &  & KVzap & $-82.2$ $[-83.9,-80.1]$ & $+5.9$ $[+2.5,+9.6]$ \\
\midrule
\multirow{6}{*}{32K} & \multirow{3}{*}{Qwen} & DMC-style & $-50.0$ $[-52.2,-47.2]$ & $+0.1$ $[-2.1,+1.9]$ \\
 &  & NCA-style & $-45.1$ $[-49.7,-39.0]$ & $+1.3$ $[-0.7,+3.3]$ \\
 &  & KVzap & $-78.0$ $[-80.0,-75.6]$ & $+5.8$ $[+3.2,+8.1]$ \\
\cmidrule(lr){2-5}
 & \multirow{3}{*}{Llama} & DMC-style & $-52.5$ $[-58.7,-48.3]$ & $+2.6$ $[-0.8,+6.1]$ \\
 &  & NCA-style & $-48.0$ $[-56.3,-42.5]$ & $+2.9$ $[-0.5,+6.1]$ \\
 &  & KVzap & $-79.5$ $[-83.9,-75.7]$ & $+3.4$ $[-2.6,+9.1]$ \\
\bottomrule
\end{tabular}}
\caption{Our method against the three controls at 16K and 32K tokens: change of KL and difference in task score (points), with 95\% intervals.}
\label{tab:longscore}
\end{table}
Table~\ref{tab:longscore} gives the intervals at 16K and 32K tokens. At 16K tokens KL is 57--82\% lower than with each control, and the task score is 3--6 points higher, significantly in all six comparisons. We had set no rule for this length. Compared with the earlier version of our method, KL is 28.6\% $[26.2,30.9]$ (Qwen) and 38.7\% $[35.6,42.0]$ (Llama) lower, and the task score differs by $-1.4$ $[-3.8,+0.8]$ and $+2.9$ $[+0.9,+5.3]$ points. At 32K tokens our rule compared the groups with the earlier version of our method. KL is 24.6\% $[21.8,27.5]$ (Qwen) and 27.6\% $[24.7,31.5]$ (Llama) lower, with task scores $+0.3$ $[-1.5,+1.8]$ and $+0.5$ $[-1.2,+2.2]$ points apart; the rule was met. Against fixed runs and DMC-style cuts that also have our scorer, but the simpler merger of the cuts, KL is 27 and 26\% (Qwen) and 32 and 27\% (Llama) lower. With our merger in every layout as well, the rule asked for a lower KL of our groups against each alternative on both models and was met (Table~\ref{tab:overview}). The task score shows no such gain. On Qwen it is 1.8 points lower than with DMC-style cuts $[0.4,3.3]$, and the other five differences are not significant. The set at 32K has about eleven source documents, and the intervals are over these. The same comparison at 16K tokens, on the texts of the first test, was run later, with one rule for each layout; all three were met (Table~\ref{tab:overview}). The task score differs by $-1.4$ to $+2.4$ points; 2 of the six differences are significant, in our favour.

\subsection{64K and 128K tokens}
\label{app:xlong}
\begin{table}[t]
\centering\small
\fitcol{\begin{tabular}{lrrrrrrrr}
\toprule
 & \multicolumn{2}{c}{64K} & \multicolumn{6}{c}{128K} \\
\cmidrule(lr){2-3}\cmidrule(lr){4-9}
Method & Recall & KL & Recall & KL & Hotpot & M-key & M-value & Track \\
\midrule
Full cache & 71.7 & 0.0 & 67.9 & 0.0 & 61.7 & 100.0 & 75.0 & 35.0 \\
KVzap & 40.8 & 109.7 & 0.8 & 283.8 & 0.0 & 0.0 & 3.1 & 0.0 \\
DMC-style & 67.9 & 21.5 & 45.4 & 40.3 & 16.7 & 100.0 & 37.5 & 27.5 \\
NCA-style & 65.7 & 34.8 & 47.2 & 51.1 & 25.0 & 100.0 & 31.2 & 32.5 \\
NCA-style, our scorer & 67.3 & 17.4 & 48.4 & 36.0 & 13.1 & 87.5 & 53.1 & 40.0 \\
DMC-style cuts, our scorer & -- & -- & 61.0 & 21.4 & 58.3 & 100.0 & 53.1 & 32.5 \\
pair-conflict cuts & 66.7 & 14.4 & 69.1 & 20.9 & 67.1 & 100.0 & 71.9 & 37.5 \\
\textbf{Ours} with $\rho_i\rho_j$ & 70.4 & 12.6 & 59.4 & 28.3 & 43.3 & 100.0 & 59.4 & 35.0 \\
\textbf{Ours} without $\rho_i\rho_j$ & 67.6 & 13.1 & 66.3 & 18.3 & 66.5 & 100.0 & 68.8 & 30.0 \\
\bottomrule
\end{tabular}}
\caption{Llama-3.1-8B at 64K (48 examples) and 128K tokens (32 examples). Recall averages three tasks of the retrieval test and the F1 of HotpotQA (\%). The last four columns split the recall at 128K (8 examples each). Our method uses the factor $\rho_i\rho_j$ of Eq.~\eqref{eq:conflict} up to 64K tokens and leaves it out beyond.}
\label{tab:xlong}
\end{table}
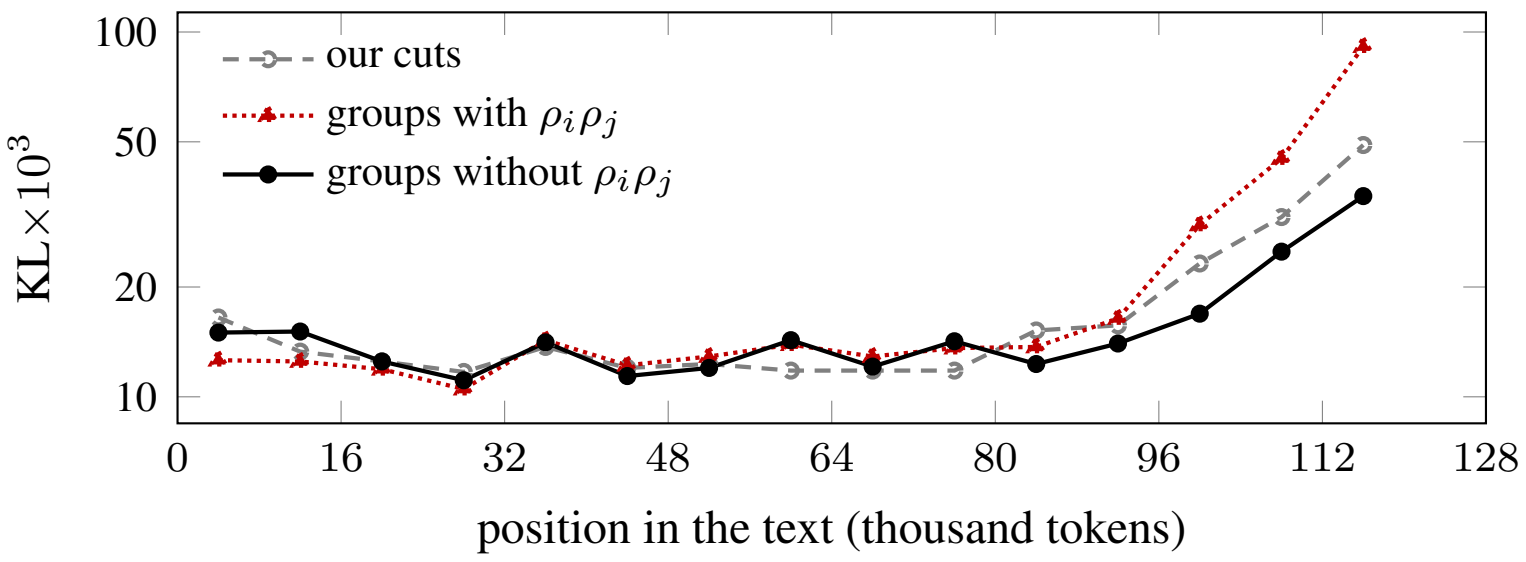
\begin{figure}[t]
\centering
\tikzset{rkP/.style={black, thick, mark=*, mark size=1.3pt}, rgP/.style={red!75!black, thick, densely dotted, mark=triangle*, mark size=1.6pt}, cutsP/.style={gray, thick, densely dashed, mark=o, mark size=1.3pt}}
\begin{tikzpicture}
\begin{axis}[width=\cw, height=4.3cm, ymode=log, xmin=0, xmax=128, xtick={0,16,32,48,64,80,96,112,128}, ytick={5,10,20,50,100}, yticklabels={5,10,20,50,100}, xlabel={position in the text (thousand tokens)}, ylabel={KL$\times10^3$}, tick label style={font=\scriptsize}, label style={font=\footnotesize}, legend style={font=\scriptsize, at={(0.02,0.98)}, anchor=north west, draw=none, fill=none}, legend cell align=left]
\addplot[cutsP] coordinates {(4,16.5) (12,13.3) (20,12.5) (28,11.7) (36,13.7) (44,12.0) (52,12.3) (60,11.8) (68,11.8) (76,11.8) (84,15.2) (92,15.7) (100,23.2) (108,31.1) (116,49.0)}; \addlegendentry{our cuts}
\addplot[rgP] coordinates {(4,12.6) (12,12.5) (20,11.9) (28,10.5) (36,14.3) (44,12.2) (52,12.9) (60,13.9) (68,12.9) (76,13.6) (84,13.7) (92,16.4) (100,29.6) (108,45.0) (116,91.2)}; \addlegendentry{groups with $\rho_i\rho_j$}
\addplot[rkP] coordinates {(4,15.0) (12,15.1) (20,12.5) (28,11.1) (36,14.1) (44,11.4) (52,12.0) (60,14.3) (68,12.1) (76,14.2) (84,12.3) (92,14.0) (100,16.9) (108,25.0) (116,35.5)}; \addlegendentry{groups without $\rho_i\rho_j$}
\end{axis}
\end{tikzpicture}
\caption{KL along the text (Llama-3.1-8B, 32 new texts of about 128K tokens). The conflict that weights pairs with the predicted reads, Eq.~\eqref{eq:conflict}, gives the lowest KL at first and by far the highest at the end. Without these weights the groups end below our cuts.}
\label{fig:long}
\end{figure}

The examples are multi-key needles, multi-value needles and variable tracking with longer filler text, and HotpotQA questions of the main test whose passages are shuffled among those of other questions. Scorer and mergers are those of the main test. Qwen3-8B is left out: it is built for about 40K tokens, and longer texts would need a rescaled position encoding such as YaRN~\citep{yarn}, with which neither scorer nor mergers were trained. Table~\ref{tab:xlong} gives recall and KL. At 64K tokens our rule compared the groups with the earlier version of our method and was met: KL is 12.0\% $[5.6,17.5]$ lower, and recall 3.8 points higher $[-0.1,8.8]$. The same rule at 128K tokens was \emph{not} met. There the KL of the groups is 35.4\% $[31.3,39.2]$ higher, in every one of the 32 examples, and their recall is 9.7 points lower $[1.5,19.3]$. On Llama, the lead of the groups over the cuts shrinks steadily with the length, from 39\% at 16K tokens to 28\% at 32K and 12\% at 64K. Against the DMC-style, NCA-style and KVzap controls the groups still lead at 128K: KL is 29.7\% $[27.1,32.3]$, 44.5\% $[42.9,46.2]$ and 90.0\% $[89.7,90.4]$ lower, and recall is 14.0 $[4.0,23.8]$, 12.2 $[3.5,21.1]$ and 58.6 points $[49.2,68.1]$ higher. 

\paragraph{Why the groups first lost at 128K tokens.} We looked for the cause on development texts of the same length. A text is read as a stream, so the KL at position $p$ is that of a text of length $p$. The loss of our cuts is flat up to about 80K tokens, and that of the groups is lower. In the last 16K tokens KL$\times10^3$ rises to 71--76 with our cuts and to 116--138 with the groups (three texts). It is not the freedom to skip tokens: runs that are cut by the same conflict do even worse, with a KL of 34.6 on the 32 texts of the first test, against 28.3 with the groups and 20.9 with our cuts. The read-weighted merger, which relies on the same prediction, has a small share in it. With the simpler merger of our cuts, KL is 24.9, but this is still 19\% higher than with our cuts $[16.7,21.5]$. A shift of the bias does not help. The main cause is the factor $\rho_i\rho_j$: without it, KL is 18.3 on these 32 texts, and on the development texts the groups end at 43--48. The predicted reads fit distant queries less well. For the tokens at positions 4K to 8K, their rank correlation with the real reads within a head is 0.53 for the next 4K queries, 0.46 for queries 60K tokens later and 0.41 for queries 110K tokens later (five texts). In shorter texts the factor helps: at 9K tokens KL is 11--22\% higher without it.

\paragraph{The test of the change.} After the change was fixed, we drew 32 new texts of about 128K tokens, 8 per task, with new HotpotQA questions. Without the factor, KL is 13.3\% $[10.6,15.8]$ lower than with our cuts and 35.8\% $[34.0,37.6]$ lower than with the factor, and recall differs from that of our cuts by $+1.7$ $[-8.0,+11.6]$ points. All 24 retrieval texts have lower KL than with our cuts, by 24--27\% per task. The eight HotpotQA texts all have higher KL, by 26\% on average. Such a text consists of the passages of many questions, with a header like ``Passage 541:'' before each passage. After the number, the full model is sure that a colon follows; with the groups it is not (mean KL 1.4, against 0.3 with our cuts). The headers make up 4\% of the positions and half of the loss. At all other positions KL is 27\% lower than with our cuts, and lower in each of the eight texts. The answers do not suffer: F1 is 60.7\% with both layouts. Table~\ref{tab:xlong} shows both variants on the texts of the first tests at 64K and 128K tokens, which we use here for the second time. At 64K tokens the factor makes no significant difference: KL is 3.6\% higher without it $[-0.5,+8.0]$, and still 8.9\% lower than with our cuts $[3.1,14.1]$. The exact limit is therefore not critical. With 8 to 12 examples per task we treat the recall as descriptive.

\paragraph{48 new texts of 64K tokens.} The first set at 64K tokens was small, had been used while the method was built, and lacked the layouts with our scorer and our merger. We therefore drew 48 more texts, 12 per task, for the method as it is used at this length, with the factor $\rho_i\rho_j$ (Table~\ref{tab:newlong}). The rule asked for lower KL than with each of the seven other layouts and was met for six of them. KL is 9.6\% $[5.5,13.5]$ lower than with groups by key distance, 12.7\% $[7.9,16.8]$ lower than with runs of 32, 7.6\% $[2.9,12.1]$ lower than with our cuts and 42--86\% lower than with the three controls. Against DMC-style cuts with our scorer and our merger the rule was \emph{not} met: KL is 14.5\% $[8.8,20.9]$ higher. We then looked at where this loss arises. The passage headers described above make up 4\% of the positions in the twelve HotpotQA texts and carry half of our loss there; on them, KL$\times10^3$ is 291 with our groups and 85 with DMC-style cuts. At all other positions of the 48 texts the two layouts are level ($-1.3\%$ $[-3.5,+1.2]$): KL with our groups is 15\% lower in the first 16K tokens and 3\% higher after them. Recall differs by $-1.1$ $[-5.4,+2.5]$, $+1.6$ $[-4.1,+6.1]$ and $+1.9$ $[-1.1,+4.8]$ points from DMC-style cuts, key-distance groups and runs, and by $+0.7$ $[-6.2,+6.7]$, $+6.6$ $[-0.0,+13.4]$ and $+15.4$ $[+5.3,+25.5]$ points from the controls.

\paragraph{All layouts with our scorer and our merger at 128K tokens.} On the 32 texts of the second test we also gave our scorer and our merger to the other layouts. The rule asked for lower KL of our groups against each of them and was met. KL$\times10^3$ is 17.5 with our groups, which is 13.4\% $[10.8,16.0]$ lower than with DMC-style cuts, 19.7\% $[17.8,21.6]$ lower than with groups by key distance and 43.8\% $[42.5,45.2]$ lower than with runs of 32. Recall differs by $+2.9$ $[-7.8,+13.4]$, $-3.8$ $[-11.7,+2.5]$ and $+5.6$ $[-6.3,+17.7]$ points. The conflict contains no predicted reads at this length, so the gain over key distance comes from the distance of the values alone. On the eight HotpotQA texts DMC-style cuts have the lower KL (19.0 against 25.1), as our own cuts do, because of the headers.

\paragraph{32 further texts of 128K tokens.} For the test of the square root (see below) we drew 32 more new texts (Table~\ref{tab:newlong}). We had set no rule for our method on them, but the result repeats: KL is the lowest of all layouts, 6.5\% $[1.8,10.9]$ lower than with DMC-style cuts, 15.6\% $[14.0,17.1]$ lower than with groups by key distance, 36.5\% $[34.0,39.0]$ lower than with runs of 32 and 8.9\% $[5.5,12.4]$ lower than with our cuts. The HotpotQA texts are again the exception (33.6 against 23.4 and 26.0 with the two kinds of cuts), and again because of the headers, which hold 45\% of the loss at 4.5\% of the positions. At all other positions of these texts, KL is 14\% lower than with our cuts and 9\% lower than with DMC-style cuts.
\begin{table}[t]
\centering\small
\fitcol{\begin{tabular}{lrrrrrr}
\toprule
 & \multicolumn{2}{c}{64K} & \multicolumn{4}{c}{128K} \\
\cmidrule(lr){2-3}\cmidrule(lr){4-7}
Method & Recall & KL & Recall & KL & KL, retr. & KL, Hotpot \\
\midrule
Full cache & 60.2 & 0.0 & 61.9 & 0.0 & 0.0 & 0.0 \\
KVzap & 44.0 & 104.6 & 1.3 & 266.2 & 265.5 & 268.3 \\
DMC-style & 58.8 & 25.2 & 37.3 & 45.9 & 44.9 & 49.0 \\
NCA-style & 52.9 & 36.7 & 30.5 & 54.0 & 53.0 & 56.9 \\
\midrule
runs of 32$^\dagger$ & 57.6 & 16.6 & 49.1 & 34.8 & 35.1 & 34.2 \\
groups by key distance$^\dagger$ & 57.8 & 16.1 & 49.5 & 26.2 & 23.1 & 35.5 \\
DMC-style cuts$^\dagger$ & 60.6 & \textbf{12.7} & 58.3 & 23.6 & 23.8 & 23.4 \\
pair-conflict cuts & 59.8 & 15.7 & 53.4 & 24.3 & 23.7 & 26.0 \\
\midrule
\textbf{Ours}, 64K ($\gamma=1$) & 59.4 & 14.5 & -- & -- & -- & -- \\
groups, $\gamma=1/2$ & 59.6 & 13.8 & 52.0 & 23.0 & 19.5 & 33.4 \\
\textbf{Ours}, 128K ($\gamma=0$) & -- & -- & 52.4 & \textbf{22.1} & 18.3 & 33.6 \\
\bottomrule
\end{tabular}}
\caption{Llama-3.1-8B on 48 new texts of 64K and 32 new texts of 128K tokens. Recall averages three retrieval tasks and the F1 of HotpotQA (\%); KL$\times10^3$. $\gamma$ is the exponent of the predicted reads in the conflict (Table~\ref{tab:exponent}). $^\dagger$With our scorer and our merger.}
\label{tab:newlong}
\end{table}

\paragraph{The three controls at 128K tokens.} On set (a) of Table~\ref{tab:long}, the 32 texts of the second test, the rule asked for lower KL of our groups than with each control. We ran the DMC-style and the NCA-style control, and it was met for both: KL is 56.5\% $[55.0,58.0]$ and 65.3\% $[64.3,66.4]$ lower, on every single text. The last two texts were computed after we had seen interim numbers of the other 30. KVzap, which needs the slower reference program, was not run on this set. On set (b), the 32 further texts, there was no rule; KL is 51.9, 59.1 and 91.7\% lower than with the DMC-style control, the NCA-style control and KVzap, again on every text. For recall there was no rule either. Over both sets it is 20.0 points $[9.6,30.5]$ higher than with the DMC-style and 26.8 points $[15.9,37.4]$ higher than with the NCA-style control; on set (b) alone, the difference to the DMC-style control ($+15.1$ $[-0.8,+31.2]$) is not significant. On set (b), KVzap recalls 51.2 points $[38.9,63.5]$ less than ours.

\paragraph{Why KL rises near the end with every layout.} After about 96K tokens the KL of every layout rises (Figure~\ref{fig:long}). We measured the attention of Llama in every fourth layer on four development texts, one per task. Over most of a text the model gives 62--66\% of its attention to the first four tokens and 12--17\% to tokens beyond the window. In the last quarter the first share falls to 48--52\% and the second rises to 33--39\%. So the model reads the compressed part two to three times as much as before, and the same errors in it weigh that much more. The relative error of the attention output grows with every layout that we measured: from 0.02--0.04 to 0.13--0.20 for our groups without $\rho_i\rho_j$, from 0.03--0.05 to 0.18--0.28 for our cuts and from 0.02--0.04 to 0.21--0.33 for our groups with $\rho_i\rho_j$. The rise thus belongs to the model close to its limit of 131K tokens; a layout can only dampen it.

\paragraph{A scorer trained on longer texts} does not remove the need for the change. We trained our scorer for 400 more steps on texts of 4K to 32K tokens, with reads by all later queries as the target. On 32 development texts of 128K tokens, groups that use the new predictions in the conflict have a KL 85\% higher $[77,92]$ than groups without them. We therefore kept the scorer. At 8K tokens the new one is slightly better on development data (KL $-4.1\%$ $[-8.0,-0.3]$).

\paragraph{The scorer overstates differences.} On the five development texts we also fitted the logarithm of the real read to the score, for the tokens that share entries. The slope is 0.72, 0.76, 0.78, 0.68 and 0.64 for five stretches of 4K queries, from directly after the tokens to 110K tokens later (mean over the heads). It would be 1 if the predicted reads were right up to a common factor. So where the scorer expects ten times the read, later queries read only four to six times as much, and the distant ones differ least. The product $\rho_i\rho_j$ therefore overstates how much more harm one pair does than another.

\paragraph{One weight for every length.} A text is read as a stream, so one run also gives the KL at every shorter length. On the 32 development texts we varied the exponent $\gamma$ in $(\rho_i\rho_j)^\gamma\delta^K_{ij}\delta^V_{ij}$ (Table~\ref{tab:exponent}). The full weight is the best of the fixed ones at 8K tokens and by far the worst at 128K; without any weight it is nearly the other way round. With $\gamma=1/2$, KL is at most 3\% above the better of these two at every length, and below both from 16K to 64K tokens. An exponent that falls with the position $p$ of the block does not solve the problem: with $\min(1,8192/p)$, KL at 128K tokens is 15\% above the better one, and with its square root 22\% (29 of the texts). The harm comes from the first blocks: they are grouped with almost the full weight, and queries 100K tokens later read them again. On 200 development examples of 8K tokens, $\gamma=1/2$ costs 5.4\% (Qwen) and 8.9\% (Llama) in KL.
\begin{table}[t]
\centering\small
\fitcol{\begin{tabular}{lrrrrr}
\toprule
Exponent $\gamma$ & 8K & 16K & 32K & 64K & 128K \\
\midrule
$1$ & \textbf{10.6} & 10.3 & 11.2 & 11.7 & 27.1 \\
$1/2$ & 10.9 & 10.2 & \textbf{10.9} & \textbf{10.9} & 18.9 \\
$1/4$ & 11.6 & 11.0 & 11.6 & 11.5 & \textbf{18.1} \\
$0$ & 12.9 & 12.1 & 12.9 & 12.6 & 18.5 \\
$\min(1,8192/p)$ & \textbf{10.6} & \textbf{10.1} & 11.0 & 11.1 & 21.3 \\
\bottomrule
\end{tabular}}
\caption{KL$\times10^3$ by text length for different weights of the predicted reads in the conflict, $(\rho_i\rho_j)^\gamma\delta^K_{ij}\delta^V_{ij}$: 32 development texts of about 128K tokens, Llama-3.1-8B. Each column averages over the positions before that length; the last one covers the whole text. $p$ is the position of the block in the text.}
\label{tab:exponent}
\end{table}
\paragraph{The square root on test data.} On the development texts $\gamma=1/2$ looked like one setting for every length. We therefore tested it, with a rule in two parts. At 8K tokens its KL had to be lower than with groups by key distance. It is, by 15.3\% $[12.4,18.7]$ (Qwen) and 15.6\% $[12.5,18.5]$ (Llama), and it differs from that with the full weight by only $-0.5\%$ $[-3.9,+2.5]$ and $+1.3\%$ $[-1.9,+4.7]$. This part was met, and it was met again on the new questions of Section~\ref{sec:new}. At 128K tokens we used the 32 further new texts (Table~\ref{tab:newlong}). There KL had to be lower than with each of seven other layouts, and at most 5\% higher than without any weight. It is lower than with six of them. Against DMC-style cuts with our scorer and our merger, however, it is $-2.9\%$ $[-5.9,+0.3]$, and against no weight $+3.8\%$ $[+0.8,+6.9]$. This part was \emph{not} met, and we did not take the square root into the method. At 64K tokens, the same seven comparisons on the 48 new texts had a rule of their own. KL is 4.8\% $[1.3,8.2]$ lower than with the full factor, but 9.0\% $[4.4,13.9]$ higher than with DMC-style cuts that have our scorer and our merger, so this rule was \emph{not} met either; the headers are the reason once more. Where the length is unknown, the square root is still the better compromise: it loses 4\% at 128K tokens, while leaving the weight out from the start loses 17--23\% at 8K. Against the full weight it changes KL by no more than 2.3\% on the retrieval test, with the second training seed and at $16\times$, too. At $16\times$, however, the recall of short facts is lower, by 1.2 $[0.3,2.1]$ and 2.1 points $[1.4,2.9]$, and on Qwen the task score by 1.7 points $[0.8,2.8]$.

\paragraph{KVzap} breaks down at 128K, where its answers are fragments or loops. It is not short of budget, since it keeps 12--15\% of the tokens at every length. In a stream, every later token and every hidden state that its scorer reads is computed from the already pruned cache, and dropped tokens take their attention with them, whereas merged entries keep it through the bias. We did not separate these causes.

\paragraph{Precision.} To fit 128K tokens into memory, the evaluator stores the uncompressed reference in bf16, the precision of the model, and packs the entries without padding. In a check on Llama this left the full model and KVzap bitwise identical and changed the mean KL of the layouts by less than 1\%. Single examples move more: with DMC-style cuts and our scorer, the KL of six 8K examples changed by $-11$ to $+11\%$ and their mean by 2\%. The intervals contain this noise, because they resample whole examples. We computed three of the 128K examples again in fresh processes with the methods in another order; every value and answer was identical.

\subsection{4$\times$ and 16$\times$}
\label{app:rate}
\begin{table}[t]
\centering\small
\fitcol{\begin{tabular}{llrrrrrr}
\toprule
 & & \multicolumn{3}{c}{Qwen3-8B} & \multicolumn{3}{c}{Llama-3.1-8B} \\
\cmidrule(lr){3-5}\cmidrule(lr){6-8}
 & & KL & Score & Short & KL & Score & Short \\
\midrule
\multirow{5}{*}{$4\times$} & KVzap & 54.9 & 35.3 & 99.1 & 61.4 & 38.8 & 96.6 \\
 & DMC-style & 28.6 & 34.8 & 96.3 & 19.2 & 38.8 & 99.0 \\
 & NCA-style & 25.6 & 35.3 & 99.2 & 21.2 & 38.3 & 99.3 \\
 & pair-conflict cuts & 16.5 & 36.6 & 99.5 & 10.4 & 39.8 & 99.7 \\
 & \textbf{Ours} & 9.8 & 36.4 & 99.6 & 5.1 & 39.1 & 99.7 \\
\midrule
\multirow{5}{*}{$8\times$} & KVzap & 127.4 & 33.0 & 84.6 & 83.2 & 34.6 & 77.7 \\
 & DMC-style & 60.2 & 31.8 & 79.5 & 46.5 & 37.7 & 93.2 \\
 & NCA-style & 58.0 & 32.6 & 89.7 & 48.5 & 36.7 & 94.1 \\
 & pair-conflict cuts & 36.5 & 34.5 & 98.8 & 29.3 & 39.8 & 99.4 \\
 & \textbf{Ours} & 28.5 & 34.4 & 99.3 & 18.5 & 38.9 & 99.4 \\
\midrule
\multirow{5}{*}{$16\times$} & KVzap & 193.8 & 25.1 & 28.4 & 132.1 & 28.1 & 37.7 \\
 & DMC-style & 106.2 & 28.8 & 28.5 & 89.0 & 31.7 & 52.7 \\
 & NCA-style & 121.0 & 26.8 & 37.3 & 95.6 & 31.3 & 26.7 \\
 & pair-conflict cuts & 73.4 & 30.4 & 91.8 & 63.1 & 34.6 & 95.7 \\
 & \textbf{Ours} & 63.9 & 30.9 & 94.6 & 49.2 & 34.4 & 96.8 \\
\bottomrule
\end{tabular}}
\caption{Three compression rates on the same 420 examples per model. Every merger was trained at its rate.}
\label{tab:rate}
\end{table}
Table~\ref{tab:rate} gives all measures at the three rates. At $16\times$ our method still recalls 95\% (Qwen) and 97\% (Llama) of the short facts, the controls only 27--53\%, and its task scores are 2--6 points higher than theirs. The rule compared the groups with the earlier version of our method at the same rate. KL is 12.9\% $[9.8,16.7]$ and 22.0\% $[19.6,24.3]$ lower and short-fact recall 2.8 and 1.1 points higher, but the task score on Llama ($-0.2$ $[-2.1,+1.7]$) misses the margin of $-2$ points by 0.1, so the rule was \emph{not} met. At $4\times$, tested on Qwen, the rule was met: KL is 40.4\% $[35.6,44.5]$ lower than with the earlier version, at level task scores and recall. On Llama our merger and those of the controls were trained at $4\times$ later. The rule asked for lower KL than each of the three controls and than our cuts, without a loss of more than 2 points in the task score or of more than 1 point on short facts (2 against our cuts), and was met: KL is 73.4\% $[71.6,75.1]$, 76.0\% $[73.4,78.5]$, 91.7\% $[91.1,92.2]$ and 51.0\% $[48.5,53.3]$ lower. With our scorer and our merger in every layout, KL at $4\times$ is 24--40\% lower on both models, and this rule was met, too (Table~\ref{tab:rate4}).
\begin{table*}[t]
\centering\small
\fitwide{\begin{tabular}{lrrrrrr}
\toprule
 & \multicolumn{4}{c}{420 examples of the main test} & \multicolumn{2}{c}{Retrieval test} \\
\cmidrule(lr){2-5}\cmidrule(lr){6-7}
Ours against & KL (\%) & Score & Agree & Short & KL (\%) & Recall \\
\midrule
\multicolumn{7}{l}{\textbf{Qwen3-8B}} \\
DMC-style cuts & $-31.1$ $[-35.4,-25.8]$ & $-0.5$ $[-1.3,+0.4]$ & $+2.1$* & $+0.1$\phantom{*} & -- & -- \\
groups by key distance & $-23.9$ $[-33.5,-15.1]$ & $+0.5$ $[-0.7,+1.8]$ & $+2.2$* & $+0.1$\phantom{*} & -- & -- \\
runs of 32 & $-39.7$ $[-47.6,-33.2]$ & $+0.8$ $[-0.5,+2.1]$ & $+1.7$\phantom{*} & $+0.1$\phantom{*} & -- & -- \\
\midrule
\multicolumn{7}{l}{\textbf{Llama-3.1-8B}} \\
DMC-style cuts & $-26.6$ $[-30.5,-22.1]$ & $-0.4$ $[-1.2,+0.3]$ & $+1.2$\phantom{*} & $+0.1$\phantom{*} & -- & -- \\
groups by key distance & $-34.3$ $[-37.3,-31.3]$ & $-0.9$ $[-2.0,+0.0]$ & $+1.9$\phantom{*} & $+0.1$\phantom{*} & -- & -- \\
runs of 32 & $-30.9$ $[-34.7,-26.7]$ & $-0.2$ $[-1.2,+0.8]$ & $+2.3$\phantom{*} & $+0.1$\phantom{*} & -- & -- \\
\bottomrule
\end{tabular}}
\caption{Our method at $4\times$ against the layouts with our scorer and our merger, on 420 examples; notation as in Table~\ref{tab:groupsci}. The retrieval test was not run at this rate.}
\label{tab:rate4}
\end{table*}

\paragraph{$16\times$ with our scorer and our merger in every layout.} We trained the merger of each layout anew at this rate. The rule asked for lower KL on the 420 examples of both models, with one verdict each for DMC-style cuts, groups by key distance and runs of 32. It was met against groups by key distance and runs of 32, where KL is 5--17\% lower (Table~\ref{tab:rate16}). Against DMC-style cuts it was \emph{not} met: KL is 4.5\% $[0.7,9.4]$ lower on Qwen but only 2.2\% $[-0.5,4.9]$ on Llama, where the interval includes zero. On the retrieval test, KL is 8--26\% lower than with the three layouts. All twelve differences in recall, on short facts and on retrieval, are in our favour, and ten of them are significant; of the six differences in the task score one is significant, in our favour. The table also shows cuts by the same conflict, where only neighbours may share an entry; we had set no rule for them.
\begin{table*}[t]
\centering\small
\fitwide{\begin{tabular}{lrrrrrr}
\toprule
 & \multicolumn{4}{c}{420 examples of the main test} & \multicolumn{2}{c}{Retrieval test} \\
\cmidrule(lr){2-5}\cmidrule(lr){6-7}
Ours against & KL (\%) & Score & Agree & Short & KL (\%) & Recall \\
\midrule
\multicolumn{7}{l}{\textbf{Qwen3-8B}} \\
DMC-style cuts & $-4.5$ $[-9.4,-0.7]$ & $+0.7$ $[-0.9,+2.3]$ & $+1.0$\phantom{*} & $+0.2$\phantom{*} & $-7.7$ $[-9.6,-5.8]$ & $+0.8$ $[-1.4,+2.9]$ \\
groups by key distance & $-4.9$ $[-6.4,-3.4]$ & $+0.9$ $[-0.4,+2.3]$ & $+2.2$* & $+1.8$* & $-8.3$ $[-9.4,-7.2]$ & $+2.9$ $[+0.5,+5.3]$ \\
runs of 32 & $-14.5$ $[-16.6,-12.4]$ & $+1.4$ $[+0.0,+2.8]$ & $+3.3$* & $+4.2$* & $-21.8$ $[-23.1,-20.5]$ & $+6.7$ $[+3.8,+9.7]$ \\
same conflict, only neighbours & $-5.0$ $[-6.5,-3.5]$ & $+0.6$ $[-0.5,+1.8]$ & $+1.3$\phantom{*} & $+0.5$\phantom{*} & $-10.0$ $[-10.9,-9.0]$ & $+0.4$ $[-1.4,+2.1]$ \\
\midrule
\multicolumn{7}{l}{\textbf{Llama-3.1-8B}} \\
DMC-style cuts & $-2.2$ $[-4.9,+0.5]$ & $-0.5$ $[-2.4,+1.5]$ & $+0.6$\phantom{*} & $+2.4$* & $-17.8$ $[-19.7,-16.0]$ & $+9.1$ $[+6.7,+11.6]$ \\
groups by key distance & $-7.4$ $[-9.3,-5.5]$ & $-1.1$ $[-3.0,+0.7]$ & $+2.4$* & $+4.4$* & $-10.4$ $[-11.8,-9.0]$ & $+6.3$ $[+4.2,+8.5]$ \\
runs of 32 & $-16.6$ $[-19.2,-14.1]$ & $-0.3$ $[-2.1,+1.6]$ & $+3.0$* & $+8.9$* & $-26.2$ $[-28.2,-24.3]$ & $+13.7$ $[+11.0,+16.5]$ \\
same conflict, only neighbours & $-2.9$ $[-4.7,-1.0]$ & $+0.5$ $[-1.1,+2.0]$ & $-0.5$\phantom{*} & $+0.5$\phantom{*} & $-12.5$ $[-13.8,-11.1]$ & $+4.2$ $[+2.3,+6.1]$ \\
\bottomrule
\end{tabular}}
\caption{Our method at $16\times$ against the layouts with our scorer and our merger; notation as in Table~\ref{tab:groupsci}.}
\label{tab:rate16}
\end{table*}
\paragraph{Recall at $16\times$ on new questions.} Our tests at $8\times$ are too small to show differences in recall of one or two points. We therefore drew new questions for $16\times$, where more is lost: for each model 1,000 questions of the four retrieval tasks, and 200 texts with eight short facts each. Every text comes in two versions, which state the facts with the name first or with the animal first. The filler text is that of the new questions in \S\ref{sec:new}; the needles and the facts are new. Each layout has our scorer and our merger trained at this rate. For each layout and each of the two measures, the rule asked for higher recall with our groups on both models. Five of the six rules were met (Table~\ref{tab:recall16}). The one that was \emph{not} met concerns short facts against DMC-style cuts, which are level with ours on Qwen ($-0.3$ $[-0.9,+0.3]$) and behind on Llama. KL on the retrieval questions is 7--27\% lower than with the three layouts.
\begin{table*}[t]
\centering\small
\begin{tabular}{lrrrr}
\toprule
Layout & Retrieval test & Ours minus it & Short & Ours minus it \\
\midrule
\multicolumn{5}{l}{\textbf{Qwen3-8B}} \\
Full cache & 87.1 &  & 99.5 &  \\
\textbf{Ours} & 78.2 &  & 94.7 &  \\
DMC-style cuts & 76.6 & $+1.7$ $[+0.6,+2.7]$ & 95.0 & $-0.3$ $[-0.9,+0.3]$ \\
groups by key distance & 76.1 & $+2.2$ $[+1.2,+3.1]$ & 93.0 & $+1.8$ $[+1.2,+2.3]$ \\
runs of 32 & 71.9 & $+6.3$ $[+5.2,+7.5]$ & 89.8 & $+4.9$ $[+4.2,+5.6]$ \\
\midrule
\multicolumn{5}{l}{\textbf{Llama-3.1-8B}} \\
Full cache & 86.5 &  & 99.7 &  \\
\textbf{Ours} & 81.4 &  & 95.5 &  \\
DMC-style cuts & 74.2 & $+7.2$ $[+6.2,+8.2]$ & 93.8 & $+1.7$ $[+1.1,+2.3]$ \\
groups by key distance & 75.3 & $+6.1$ $[+5.2,+7.0]$ & 92.2 & $+3.3$ $[+2.7,+3.9]$ \\
runs of 32 & 70.0 & $+11.4$ $[+10.3,+12.5]$ & 87.7 & $+7.8$ $[+7.1,+8.6]$ \\
\bottomrule
\end{tabular}
\caption{Recall (\%) at $16\times$ on 1,000 new retrieval questions and 200 new texts with short facts, every layout with our scorer and our merger; differences in points with 95\% intervals.}
\label{tab:recall16}
\end{table*}

\subsection{Half of the entries}
\label{app:half}
What is a lower KL worth in memory? Table~\ref{tab:half} compares our method with controls that keep twice as many entries. At $8\times$ its KL is level with or lower than that of the controls at $4\times$, except against the NCA-style layout on Qwen, where it is 11.3\% $[1.8,20.0]$ higher. No task score differs significantly, and no recall of short facts is lower. At $16\times$ it recalls 2.7--19.1 points more short facts than the controls at $8\times$, each time significantly, and 2.1--9.3 points more on the retrieval test, significantly in five of six cases. Its KL is then 41--50\% lower than that of KVzap and 2--10\% higher than that of the other two. Its task score is 0.1--3.3 points lower, significantly only against the DMC-style control on Llama.

We saw this in results that we already had. We therefore fixed rules and repeated both comparisons on the 760 new questions per model (their second use). With our method at $16\times$, the rules asked for higher recall of short facts than each control, and for a loss of at most 2 points on retrieval. Both were met on both models: ours recalls 2.3--19.7 points more short facts and 2.6--9.2 points more in retrieval, each time significantly. The other two measures had no rule. KL is 45--51\% lower than that of KVzap and differs from that of the other two by $-13$ to $+11$\%. The task score is 2.1--5.0 points lower, significantly in all six comparisons. 

With our method at $8\times$ and the controls at $4\times$, less is at stake: at this rate the controls themselves recall 96--99\% of the short facts. The rules allowed a loss of at most 1 point on short facts and of 2 points on retrieval. The rule for short facts was met on both models, with differences of $+0.1$ to $+3.0$ points. The rule for retrieval was met on Llama ($+0.5$ to $+1.8$ points) but \emph{not} on Qwen, where ours recalls 1.0--2.3 points less. On Llama, KL is 12--70\% lower than that of the three controls, and no task score differs significantly. On Qwen, KL is 50\% lower than that of KVzap, level with that of the DMC-style control and 12.1\% $[6.1,18.5]$ higher than that of the NCA-style layout; the task score is 1.3--2.1 points lower, each time significantly.

In short, half of the entries are enough at $16\times$ for recalling facts, but not for the task score. At $8\times$ they are enough for both on Llama, and on Qwen only for short facts.

This holds for the three controls only. Against the layouts that have our scorer and our merger, half of the entries are not enough: KL is then about twice as high.
\begin{table}[t]
\centering\small
\setlength{\tabcolsep}{3pt}
\fitcol{\begin{tabular}{lrrrrrrrr}
\toprule
 & \multicolumn{4}{c}{Qwen3-8B} & \multicolumn{4}{c}{Llama-3.1-8B} \\
\cmidrule(lr){2-5}\cmidrule(lr){6-9}
Ours against & KL (\%) & Score & Short & Recall & KL (\%) & Score & Short & Recall \\
\midrule
\multicolumn{9}{l}{\emph{Ours at $8\times$, controls at $4\times$: main test}} \\
DMC-style & $-0.3$\phantom{*} & $-0.4$\phantom{*} & $+3.0$* & -- & $-3.3$\phantom{*} & $+0.1$\phantom{*} & $+0.4$\phantom{*} & -- \\
NCA-style & $+11.3$* & $-1.0$\phantom{*} & $+0.1$\phantom{*} & -- & $-12.7$* & $+0.6$\phantom{*} & $+0.1$\phantom{*} & -- \\
KVzap & $-48.0$* & $-0.9$\phantom{*} & $+0.3$\phantom{*} & -- & $-69.8$* & $+0.1$\phantom{*} & $+2.8$* & -- \\
\midrule
\multicolumn{9}{l}{\emph{Ours at $8\times$, controls at $4\times$: new questions}} \\
DMC-style & $-2.0$\phantom{*} & $-1.7$* & $+2.9$* & $-1.0$\phantom{*} & $-11.8$* & $+1.0$\phantom{*} & $+0.4$\phantom{*} & $+1.2$\phantom{*} \\
NCA-style & $+12.1$* & $-1.3$* & $+0.4$\phantom{*} & $-2.1$* & $-22.8$* & $-1.2$\phantom{*} & $+0.1$\phantom{*} & $+0.5$\phantom{*} \\
KVzap & $-50.2$* & $-2.1$* & $+0.2$\phantom{*} & $-2.3$* & $-70.4$* & $-0.3$\phantom{*} & $+3.0$* & $+1.8$* \\
\midrule
\multicolumn{9}{l}{\emph{Ours at $16\times$, controls at $8\times$: main and retrieval test}} \\
DMC-style & $+6.1$* & $-0.9$\phantom{*} & $+15.1$* & $+2.2$\phantom{*} & $+5.9$* & $-3.3$* & $+3.6$* & $+2.1$* \\
NCA-style & $+10.1$* & $-1.8$\phantom{*} & $+4.8$* & $+5.3$* & $+1.5$\phantom{*} & $-2.2$\phantom{*} & $+2.7$* & $+2.9$* \\
KVzap & $-49.8$* & $-2.2$\phantom{*} & $+10.0$* & $+8.1$* & $-40.8$* & $-0.1$\phantom{*} & $+19.1$* & $+9.3$* \\
\midrule
\multicolumn{9}{l}{\emph{Ours at $16\times$, controls at $8\times$: new questions}} \\
DMC-style & $+11.3$* & $-2.2$* & $+14.0$* & $+4.8$* & $-0.4$\phantom{*} & $-2.1$* & $+2.3$* & $+2.7$* \\
NCA-style & $+9.7$* & $-3.3$* & $+3.5$* & $+6.4$* & $-12.6$* & $-5.0$* & $+3.5$* & $+2.6$* \\
KVzap & $-51.2$* & $-3.7$* & $+7.1$* & $+9.2$* & $-44.6$* & $-2.7$* & $+19.7$* & $+8.3$* \\
\bottomrule
\end{tabular}}
\caption{Our method against the three controls when they keep twice as many entries. KL: change in \%; the other columns: difference in points. Recall: retrieval test. A star marks 95\% intervals that exclude zero.}
\label{tab:half}
\end{table}

\section{If the groups must be runs: pair-conflict cuts}
\label{app:cuts}
Before we developed the groups, our method merged only neighbours. It used a conflict to decide where one run ends and the next begins. These \emph{pair-conflict cuts} remain useful where an entry has to stand for a stretch of text, and they come with a guarantee. Letting the content place the cuts is not our idea: DMC~\citep{dmc} learns them while reading, and others take them from the whole prompt (\S\ref{sec:related}). Ours are the criterion, that is, the conflict of the pairs that a cut keeps apart, and the rule that places the cuts of all heads under one budget. The boundary probability in the conflict is learned as in DMC, and the guarantee rests on a classical bound. This section defines the cuts and gives the main results; Appendix~\ref{app:cutsmore} has all others. ``Our cuts'' always means this earlier method.

\subsection{Definition}
\label{app:cutdef}
The exact tokens are chosen by our scorer as in the main text, with $f=\tfrac12$. The other entries are runs. For two tokens $i<j$ of one head the conflict is
\begin{equation}
w_{ij} = p_i\,p_j\,\delta^K_{ij}\,\delta^V_{ij},
\label{eq:cutconflict}
\end{equation}
with $\delta^K$ and $\delta^V$ as in Eq.~\eqref{eq:conflict}. In place of the predicted reads it has $p_i$, the probability that a new run starts at token $i$. Tokens in different runs are not merged, so a set of cuts $C$ avoids the conflict of all pairs that it separates. We want to avoid as much as possible:
\begin{equation}
\Phi(C) = \sum_{i<j\,:\ i,j \text{ separated by } C} w_{ij}.
\label{eq:objective}
\end{equation}
Within a head, cuts are placed one by one. If position $t$ lies in a run that spans the tokens $l,\dots,u-1$, a cut before $t$ gains the conflict between its two sides,
\begin{equation}
\Delta(t) = \textstyle\sum_{i=l}^{t-1}\sum_{j=t}^{u-1} w_{ij},
\label{eq:gain}
\end{equation}
and each step cuts where the gain is largest. The gains of a head never increase from step to step. We pool the gains of all heads and keep the $(1-f)B-H$ largest ones, so heads with more conflict receive more runs.

\begin{proposition}
\label{prop:greedy}
$\Phi$ is monotone and submodular in the set of cuts. Keeping the $K$ largest pooled gains is the greedy algorithm over all heads, and therefore $\Phi(C_{\text{greedy}})\ge(1-1/e)\,\max_{|C|=K}\Phi(C)$.
\end{proposition}
\emph{Proof.} Fix a block. For head $r$ and a cut before position $t$, let $A_{r,t}=\{(r,i,j): i<t\le j\}$ be the pairs that the cut separates. For a set $C$ of cuts, $\Phi(C)$ is the total weight of $\bigcup_{(r,t)\in C}A_{r,t}$. With nonnegative weights this is a weighted coverage function, which is monotone and submodular. The heads have no pairs in common, so $\Phi=\sum_r\Phi_r$, where $\Phi_r$ depends only on the cuts of head $r$.

The greedy algorithm over all heads adds, at each step, the cut with the largest gain. Since heads do not interact, the best cut of head $r$ is always the next one of its own greedy sequence, and its gain does not change when other heads receive cuts. By submodularity the gains of each head never increase. The greedy algorithm over all heads therefore takes the largest remaining element of $H$ nonincreasing sequences at every step, which are the $K$ largest gains overall. This is what our rule does. The factor $1-1/e$ is the classical bound for greedy maximisation of a monotone submodular function under a cardinality constraint~\citep{nemhauser}. The condition that every head keeps at least one entry holds by itself, since a head without cuts has one run. The guarantee concerns the conflict that is avoided, not the final KL. \hfill$\square$

The cuts are placed on the whole block, before the exact tokens are taken out of the runs; the lowest-scored token of a run always stays, so no run is emptied. About 60\% of the entries are single tokens, because some runs consist of one token. These are 7--8\% of the text; the other tokens are merged in runs of 18 on average.

\paragraph{Merger.} The merger of these runs does not see the scores. Its weights and its bias are
\begin{equation}
\begin{aligned}
\omega_t &= \operatorname{softmax}_{t\in S}\big(A_r\,[k_t; v_t] + b_r[o_t]\big),\\
\beta_S &= \log|S|+\beta_r .
\end{aligned}
\label{eq:pool}
\end{equation}
The keys are averaged before the rotary embedding, and the merged key is rotated at the position of the last token of its run. On development texts this moves a token by 13--15 positions in the median and by 63 at most. The DMC-style and NCA-style layouts of Table~\ref{tab:main} have the same merger.

\subsection{Boundary predictor}
\label{app:boundary}
The factor $p$ in Eq.~\eqref{eq:cutconflict} comes from a linear layer in the style of DMC. It gives each token a \emph{merge logit}
\begin{equation}
a_{r,i} = u_r^\top[k_i;v_i] + e_r,
\label{eq:logit}
\end{equation}
which is large if token $i$ should join the run before it. The probability that a new run starts at $i$ is
\begin{equation}
\begin{aligned}
p_{r,i} &= \sigma(-a_{r,i} - c),\\
\textstyle\sum_r \max\big(1, \sum_i p_{r,i}\big) &= B.
\end{aligned}
\label{eq:prob}
\end{equation}
The predictor does not know the budget. The shift $c$, shared by all heads and found by bisection, calibrates it so that the expected number of runs equals $B$. We train the predictor for 500 steps with DMC's Gumbel-sigmoid relaxation and compression loss. The temperature is 1 instead of 0.1, because with a frozen model the original value gives vanishing gradients.

\subsection{Main results}
\label{app:cutmain}
\begin{table}[t]
\centering\small
\fitcol{\begin{tabular}{llrrr}
\toprule
 & Against & KL (\%) & Score & Short \\
\midrule
\multirow{3}{*}{Qwen} & DMC-style & $-38.8$ $[-41.1,-36.3]$ & $+1.7$ $[+0.6,+2.9]$ & $+19.3$ $[+17.2,+21.2]$ \\
 & NCA-style & $-35.3$ $[-38.1,-32.8]$ & $+1.2$ $[-0.1,+2.5]$ & $+9.0$ $[+7.6,+10.5]$ \\
 & KVzap & $-70.5$ $[-71.7,-69.2]$ & $+0.8$ $[-0.6,+2.1]$ & $+14.2$ $[+12.4,+15.9]$ \\
\midrule
\multirow{3}{*}{Llama} & DMC-style & $-35.4$ $[-37.5,-33.3]$ & $+1.0$ $[-0.3,+2.3]$ & $+6.2$ $[+4.7,+7.8]$ \\
 & NCA-style & $-41.1$ $[-42.7,-39.5]$ & $+0.1$ $[-1.4,+1.6]$ & $+5.3$ $[+4.0,+6.6]$ \\
 & KVzap & $-65.4$ $[-66.3,-64.4]$ & $+2.8$ $[+1.2,+4.4]$ & $+21.7$ $[+19.4,+24.0]$ \\
\bottomrule
\end{tabular}}
\caption{Our cuts against the three controls of Table~\ref{tab:main}: change of KL, and differences in task score and short-fact recall in points, with 95\% intervals.}
\label{tab:mainci}
\end{table}
\begin{table}[t]
\centering\small
\fitcol{\begin{tabular}{lrr}
\toprule
Our cuts against & Qwen & Llama \\
\midrule
equal-length runs & $-6.0$ $[-8.0,-3.9]$ & $-7.1$ $[-9.1,-5.0]$ \\
GraceKV-style cuts & $-8.2$ $[-10.3,-6.1]$ & $-6.5$ $[-8.6,-4.2]$ \\
DMC-style cuts & $-6.2$ $[-8.0,-4.5]$ & $+0.5$ $[-1.2,+2.3]$ \\
\quad second training seed & $-4.5$ $[-6.1,-2.8]$ & $-0.9$ $[-2.8,+1.0]$ \\
\bottomrule
\end{tabular}}
\caption{The cuts alone: change of KL (\%) with 95\% intervals when the exact tokens (chosen by our scorer) and the number of runs in every head stay the same and only the cuts move.}
\label{tab:cutsfull}
\end{table}
\paragraph{Against the controls.} The main test and its pass rule were made for this version of our method. The rule asked for at least 10\% lower KL and higher short-fact recall, both significant, and at most 2 points of loss in the task score, on both models. It was met against all three controls (Table~\ref{tab:mainci}): KL is 35--71\% lower and short-fact recall 5--22 points higher. The KL of our cuts is also lower at 16K to 128K tokens and at $4\times$ and $16\times$, by 27--93\%.

\paragraph{The cuts alone.} With the same exact tokens, our cuts lower KL by 6--8\% against equal-length runs and against the rule of GraceKV on both models (Table~\ref{tab:cutsfull}); the rule was met. GraceKV-style cuts follow the content as well, by the curvature of hidden states and by surprisal, yet they do no better than equal-length runs. What helps is to compare the keys and values that a merge would mix. DMC-style cuts are harder to beat; they come from the same boundary predictor that supplies $p$ in our conflict. Our cuts win on Qwen with both training seeds and are level on Llama. The rule asked for a win on both models and was \emph{not} met.

\paragraph{Fixed runs with our scorer.} At 8K tokens, runs of 32 come close to our cuts if they have our scorer, too: the KL of our cuts is 10.1\% lower on Qwen $[7.1,14.0]$ but 5.1\% higher on Llama $[3.0,7.4]$, so the rule, which asked for lower KL on both, was \emph{not} met. In longer texts the fixed runs fall behind. The KL of our cuts is 17.6\% lower than theirs at 64K tokens $[13.7,21.0]$ and 41.9\% lower at 128K $[40.3,43.6]$, both on Llama.

\section{Cost}
\label{app:cost}
\begin{table}[t]
\centering\small
\fitcol{\begin{tabular}{lr}
\toprule
\multicolumn{2}{l}{\emph{Cache memory per block of 64 tokens (36 layers, bf16)}} \\
exact cache & 9.44 MB \\
any $8\times$ merging layout (entries and biases) & 1.19 MB \\
\midrule
\multicolumn{2}{l}{\emph{Parameters}} \\
scorer (of which KVzap) & 119M (76M) \\
merger (every merging layout) & 23.6M \\
\midrule
\multicolumn{2}{l}{\emph{Time per block in ms, PyTorch reference / fused kernel}} \\
scorer & 47.9 / 3.1 \\
conflict groups and choice of exact tokens & 24.6 / 1.1 \\
read-weighted merger & 1.7 / 0.48 \\
whole compression step with groups & 74.2 / 4.7 \\
pair-conflict cuts and choice of exact tokens & 18.3 / 0.83 \\
whole compression step with cuts & 92.8 / 4.4 \\
DMC-style cuts (for comparison) & 6.7 / -- \\
the model itself, full cache (4K / 8K context) & 6.8 / 8.6 \\
\midrule
\multicolumn{2}{l}{\emph{Streaming run of the reference, s per 1K tokens (median)}} \\
full cache / KVzap & 1.6 / 1.7 \\
DMC-style / NCA-style / pair-conflict cuts & 4.7 / 4.7 / 8.5 \\
\bottomrule
\end{tabular}}
\caption{Cost for Qwen3-8B on one A100-80GB. The times of the streaming run come from the HotpotQA examples of Table~\ref{tab:main} on shared GPUs and use the reference, not the kernels. The reference of the merger was made faster between the measurements for cuts (26.6~ms) and for groups; the reference time of the whole step with groups is the sum of its parts.}
\label{tab:cost}
\end{table}
At $8\times$ every merging layout stores 12.6\% of the exact cache, and a new token attends to $4+128+T/8$ entries instead of $T$ tokens. Table~\ref{tab:cost} lists memory, parameters and time. Groups and cuts need the same memory and the same parameters, and with fused kernels also about the same time.

\paragraph{Training.} No weight of the language model is trained. For one model, the boundary predictor, the merger from which all layouts start, the scorer and the final merger see about 2, 2, 6 and 1.6 million tokens. The groups do not need the boundary predictor. With the reference code on one A100, partly shared with other jobs, this took 10 hours for Qwen3-8B and 7 hours for Llama-3.1-8B. The scorer starts from the released KVzap scorer, whose own training is not included.

\paragraph{All experiments.} Everything in this paper, including the development rounds and the rounds that failed, took about 1{,}600 hours on A100-80GB cards (estimated from our logs; between 1{,}400 and 1{,}800).

\paragraph{Kernels.} The kernels are written in Triton and process all heads of a block together, without synchronising with the host. One kernel per head builds the conflict weights and their two-dimensional prefix sum in double precision, from which the gain of any cut follows in constant time; a second one runs the greedy cuts. The shift $c$ is found by a section search with 64 candidates at a time. After two global top-$k$ selections, the merger passes once over the tokens of a head. Entries go to one packed array with an offset per head, so uneven heads need no padding. For the scorer, one kernel per head recomputes the attention in the window and reduces it to the features, and the networks of all layers run as batched products. For the groups, one kernel per head computes the conflict of all pairs of tokens. A second one joins the two groups with the smallest conflict, again and again until one is left, and a top-$k$ over the joins of all heads picks those that are carried out. The tokens are then listed group by group, and the merger passes over them once, with the scores in its logits and its bias.

\begin{table*}[t]
\centering\small
\fitwide{\begin{tabular}{lrrrrrrrr}
\toprule
 & \multicolumn{4}{c}{Qwen3-8B} & \multicolumn{4}{c}{Llama-3.1-8B} \\
\cmidrule(lr){2-5}\cmidrule(lr){6-9}
 & \multicolumn{2}{c}{ms per step} & \multicolumn{2}{c}{cache, GiB} & \multicolumn{2}{c}{ms per step} & \multicolumn{2}{c}{cache, GiB} \\
length $\times$ texts & full & ours & full & ours & full & ours & full & ours \\
\midrule
8K $\times$ 1 & 15.3 & 15.5 & 1.2 & 0.3 & 13.7 & 14.0 & 1.0 & 0.2 \\
8K $\times$ 8 & 20.9 & \textbf{17.5} & 9.3 & 2.1 & 19.1 & \textbf{16.4} & 8.2 & 1.8 \\
8K $\times$ 32 & 38.0 & \textbf{23.9} & 37.1 & 8.2 & 34.8 & \textbf{22.4} & 33.0 & 7.3 \\
\midrule
32K $\times$ 1 & 17.5 & \textbf{16.0} & 4.5 & 0.7 & 15.9 & \textbf{14.4} & 4.0 & 0.6 \\
32K $\times$ 8 & 36.8 & \textbf{19.9} & 36.3 & 5.5 & 33.3 & \textbf{18.4} & 32.2 & 4.9 \\
32K $\times$ 32 & $\times$ & \textbf{32.7} & 145.1 & 21.9 & $\times$ & \textbf{30.3} & 129.0 & 19.4 \\
\midrule
64K $\times$ 1 & -- & -- & -- & -- & 18.5 & \textbf{14.8} & 8.0 & 1.1 \\
64K $\times$ 8 & -- & -- & -- & -- & $\times$ & \textbf{21.1} & 64.2 & 8.9 \\
64K $\times$ 32 & -- & -- & -- & -- & $\times$ & \textbf{41.6} & 257.0 & 35.6 \\
\midrule
128K $\times$ 1 & -- & -- & -- & -- & 23.2 & \textbf{15.6} & 16.0 & 2.1 \\
128K $\times$ 8 & -- & -- & -- & -- & $\times$ & \textbf{26.6} & 128.2 & 17.0 \\
128K $\times$ 32 & -- & -- & -- & -- & $\times$ & $\times$ & 513.0 & $\times$ \\
\bottomrule
\end{tabular}}
\caption{Generation with the full and with our compressed cache ($8\times$, groups) on one A100-80GB: time for one new token in each of the texts read side by side, and size of the cache. Median of three runs of 64 steps; ours includes the compression of one block per text and, in the memory, the recent tokens and what the scorer keeps. For the full cache we give the faster of two kernels, PyTorch's FlashAttention and our own. $\times$: does not fit into 80~GB next to the model (for the full cache with the memory it would need); --: beyond the context length of Qwen3.}
\label{tab:speed}
\end{table*}
\paragraph{Generation with the compressed cache.} Heads hold very different numbers of entries. Filling every head up to the longest one of its layer would take 2.6 to 3.5 times the memory of the entries. Our kernel for attention therefore keeps the entries of a head in pages of 32, so that every head grows on its own, and cuts the work of a layer into pieces of similar size; a second kernel adds the pieces of a head up. Table~\ref{tab:speed} compares it with the full cache. Both run in the same program. With our kernels a step is recorded as one CUDA graph; PyTorch's FlashAttention, which does not allow this for a growing cache, was slower everywhere. For one text of 8K tokens the times are equal, because reading the weights of the model dominates. The gain grows with the length and the number of texts: $1.8\times$ for eight texts of 32K tokens and 1.5$\times$ for one of 128K.

\paragraph{Reading a text is slower.} The full cache lets the model read a text in one piece. Ours has to read it in steps of 64 tokens, each followed by the compression of a block (20 and 6.3~ms for Qwen3-8B at 8K; here the compression includes writing the entries into the pages). This takes 1.9 to 5.4 times as long: 3.5 against 0.7~s for 8K tokens and 61 against 32~s for 128K on Llama. At 128K, one text has to be followed by about 3{,}800 generated tokens before this is won back. The kernels save memory and time in generation, not in reading.

\paragraph{Agreement with the reference.} For the groups, the kernels return exactly the groups and exact tokens of the reference in every head of 5 real blocks per model; merged entries agree to a relative error below $10^{-6}$. Inside the streaming evaluation on 32 test examples per model, 67 of 1{,}614{,}208 heads had other groups, no exact token differed, and the mean KL changed by $-0.3\%$ (Qwen) and $+4.4\%$ (Llama). On Llama, a single position of one example causes most of this change ($+0.6\%$ without the example); random relative errors of $10^{-6}$ in the entries of the reference did the same to it in three of four trials. The kernel for attention agrees with the formula written out in fp32 to a relative error of 0.0038, the rounding of its bf16 output. We also ran 150 HotpotQA questions of the main test per model through all kernels, with the entries stored in bf16. The mean KL changes by $-2.6\%$ $[-6.0,+0.9]$ (Qwen) and $+1.0\%$ $[-2.2,+4.2]$ (Llama) against the reference, the F1 score by $+1.9$ $[-1.2,+5.2]$ and $-1.0$ $[-4.3,+2.2]$ points, and 138 and 135 of the 150 answers are word for word the same. This compares two programs on known questions and is no new evidence for the method. For the cuts, on 8 real blocks per model (5 for the scorer) the kernels return exactly the cuts and exact tokens of the reference, and merged entries agree to a relative error below $10^{-6}$. Inside the streaming evaluation of the cuts on 32 test examples, 5 of 824{,}352 heads had other cuts and 6 of 3{,}295{,}232 exact tokens differed, all through rounding at near ties, and the mean KL changed by $+0.24\%$ (Qwen) and $+0.10\%$ (Llama). Running the scorer's networks in TF32 as well would take 2.6 instead of 4.4~ms. It missed the bound of $+3\%$ in KL that we had set beforehand ($+0.3\%$ $[-2.6,+3.3]$ on Qwen), so we do not use it.

\section{Protocol, all pass rules and negative results}
\label{app:history}

\paragraph{Protocol.} Every round was written down before any of its results existed: the methods, the data, the pass rule and the hashes of the scripts. Development rounds used development data only. A \emph{confirmation} was judged exactly once by the script written beforehand and reported as it came out. Tables~\ref{tab:history2} and~\ref{tab:history3} list the rounds on the groups. The rounds before them (R23 to R54), which developed and tested our scorer and the pair-conflict cuts of Appendix~\ref{app:cuts}, are listed in Tables~\ref{tab:history} and~\ref{tab:historyb} at the end of Appendix~\ref{app:cutsmore}.

\begin{table*}[!tp]
\centering\small
\fitwide{\begin{tabular}{p{1.3cm}p{1.9cm}p{8.6cm}p{6.0cm}}
\toprule
Round & Type & Question & Result \\
\midrule
R55, R56 & development & Cuts by the conflict of R53 with more exact tokens; offline comparison of ways to form groups and to merge them & R55 stopped before any result; R56: groups and their merger go on to R57 \\
R57 & development & Groups, and cuts by the same conflict, with predicted reads in conflict and merger (Appendix~\ref{app:groups}) & both go; groups first \\
R58 & confirmation & Groups against our cuts (8K and 32K tokens), the three controls (Table~\ref{tab:main}), and DMC-style cuts with our scorer and merger (Table~\ref{tab:layouts}) & all four comparisons: \textbf{met} \\
 & & All 820 examples: groups against cuts by the same conflict; against DMC-style cuts with our scorer and the merger of our cuts & KL $-17.5$ and $-13.8\%$: \textbf{met}; $-26.6$ and $-30.6\%$: \textbf{met} \\
R59 & confirmation & Groups against groups by key distance (Table~\ref{tab:layouts}) & KL $-15.1$ and $-17.2\%$: \textbf{met} \\
 & & Groups against our cuts: second training seed; $16\times$ & KL lower on both models; margin on the task score missed on Llama by 0.2 and 0.1 points: both \textbf{not met} \\
R60 & confirmation & Groups against runs of 32 with our scorer and merger (Table~\ref{tab:layouts}) & KL $-25.9$ and $-15.5\%$: \textbf{met} \\
 & & Groups against our cuts at 64K tokens (Llama) & KL $-12.0\%$: \textbf{met} \\
 & & Groups against our cuts at $4\times$ (Qwen) & KL $-40.4\%$: \textbf{met} \\
 & & Groups against our cuts at 128K tokens (Llama) & KL $+35.4\%$: \textbf{not met} \\
 & & Groups with the read-weighted merger against the same groups with the simpler merger & KL $-5.3$ and $-23.3\%$: \textbf{met} \\
R63 & confirmation & New questions (Table~\ref{tab:newci}): groups against DMC-style cuts, groups by key distance and runs of 32, all with our scorer and merger & all rules \textbf{met} \\
 & & The same questions: groups against our pair-conflict cuts & KL $-25.1$ and $-34.6\%$, but a loss of 2 points in recall not excluded on Qwen: \textbf{not met} \\
 & & The same questions: groups against the DMC-style, NCA-style and KVzap controls & KL $-51$ to $-79\%$, but a loss of 2 points in the task score not excluded on Llama (NCA-style): \textbf{not met} \\
R64, R66 & exploratory & Why the groups lose at 128K tokens (Appendix~\ref{app:xlong}) & mainly the factor $\rho_i\rho_j$ in the conflict \\
R65 & confirmation & Second training seed on both sides: groups against DMC-style cuts and groups by key distance, all with our scorer and the read-weighted merger (Appendix~\ref{app:seed}) & KL $-11.5$ to $-19.0\%$: \textbf{met} \\
R67 & confirmation & Groups without this factor against our cuts, 32 new texts of 128K tokens (Llama) & KL $-13.3\%$: \textbf{met} \\
R68 & confirmation & Groups with and without the predicted reads in the conflict, 8K tokens (Appendix~\ref{app:oldmerger}) & KL $-18.9$ and $-14.4\%$ with them: \textbf{met} \\
R70 & confirmation & Every layout with our scorer and the read-weighted merger at 32K tokens: groups against DMC-style cuts, groups by key distance and runs of 32 (Appendix~\ref{app:long}) & KL $-14.4$ to $-26.0\%$: \textbf{met}; task score 1.8 points lower than with DMC-style cuts on Qwen \\
\bottomrule
\end{tabular}}
\caption{Rounds on the groups. ``Met'' and ``not met'' refer to the pass rule that was fixed before the round.}
\label{tab:history2}
\end{table*}

\begin{table*}[!tp]
\centering\small
\fitwide{\begin{tabular}{p{1.3cm}p{1.9cm}p{8.6cm}p{6.0cm}}
\toprule
Round & Type & Question & Result \\
\midrule
R71 & confirmation & The merger with and without the scores, all else equal; without a rule: the keys averaged before or after the rotary embedding (Table~\ref{tab:merger}) & KL $-7.6$ and $-24.2\%$: \textbf{met} \\
 &  & Every layout with our scorer and merger at 128K tokens (Llama): groups without the predicted reads against DMC-style cuts, groups by key distance and runs of 32 (Appendix~\ref{app:xlong}) & KL $-13.4$, $-19.7$ and $-43.8\%$: \textbf{met} \\
 &  & The same three layouts at $16\times$, every merger trained at this rate (Table~\ref{tab:rate16}) & KL $-16.6$ to $-2.2\%$: \textbf{met}, except against DMC-style cuts: \textbf{not met} \\
R72 & development & Our scorer trained on texts of up to 32K tokens (Appendix~\ref{app:xlong}) & KL at 128K tokens $+85\%$: not adopted \\
 &  & Our groups without the predicted reads against the DMC-style and the NCA-style control on the 32 texts of R67 (second use); the last two texts were computed after interim numbers of the others were known; KVzap was not run & KL $-65.3$ to $-56.5\%$: \textbf{met} \\
R73 & confirmation & A third model, Qwen3-4B, with a scorer trained from random weights: groups against the three layouts and the DMC-style control (Appendix~\ref{app:third}) & KL $-49.1$ to $-12.8\%$: \textbf{met} \\
R74 & reference & CentroidKV-style merging after the whole prompt has been read, our port (Appendix~\ref{app:centroid}) & no rule \\
R75 & development & Parts of the conflict and share of exact tokens, 200 development examples per model (Table~\ref{tab:ablation}) & no rule \\
R76 & confirmation & Every query head reads only its 64 or 256 best entries: groups against the three layouts, and against the DMC-style and NCA-style controls (Appendix~\ref{app:topkg}) & KL $-25.5$ to $-3.6\%$: \textbf{met}; controls \textbf{met} \\
R77 & development & A weight of the predicted reads that falls with the position in the text (Appendix~\ref{app:xlong}) & KL at 128K tokens $+15$ and $+22\%$: not adopted \\
R78 & confirmation & 48 new texts of 64K tokens, Llama: groups against the three layouts, our cuts and the three controls (Table~\ref{tab:newlong}) & KL $-86.1$ to $-7.6\%$: 6 of 7 \textbf{met}; against DMC-style cuts $+14.5\%$: \textbf{not met} \\
 &  & 16K tokens, texts of R58, both models: groups against the three layouts with our scorer and merger & KL $-27.5$ to $-17.5\%$: \textbf{met} \\
R79 & confirmation & The square root of $\rho_i\rho_j$ in the conflict: against groups by key distance at 8K tokens & KL $-15.3$ and $-15.6\%$: \textbf{met} \\
 &  & The same at 128K tokens (32 new texts, Llama): against seven other layouts, and at most 5\% above no weight (Table~\ref{tab:newlong}) & \textbf{met} against six; DMC-style cuts $-2.9\%$ $[-5.9,+0.3]$, no weight $+3.8\%$ $[+0.8,+6.9]$: \textbf{not met}, not adopted \\
 &  & The same at 64K tokens (48 new texts, Llama) against the seven layouts & KL $-86.8$ to $-12.0\%$: 6 of 7 \textbf{met}; against DMC-style cuts $+9.0\%$: \textbf{not met} \\
 &  & The same on the new questions of R63: against groups by key distance & KL $-18.5$ and $-16.5\%$: \textbf{met} \\
R80 & confirmation & $4\times$ on Llama against the three controls and our cuts & KL $-91.7$ to $-51.0\%$: \textbf{met} \\
 &  & $4\times$ on both models against the three layouts with our scorer and merger (Table~\ref{tab:rate4}) & KL $-39.7$ to $-23.9\%$: \textbf{met} \\
R81 & confirmation & The square root at every length and rate as the only rule; it needed R79 at 128K tokens to be met & stopped, not adopted \\
R82 & confirmation & 17 further tasks of LongBench: lower mean KL than the three layouts and the three controls (Appendix~\ref{app:tasks}) & KL $-79.5$ to $-19.8\%$: \textbf{met} \\
R83 & confirmation & $16\times$, 1,400 new recall questions per model: higher recall than each of the three layouts, on retrieval and on short facts (Table~\ref{tab:recall16}) & 5 of 6 \textbf{met} \\
R84 & confirmation & Half of the entries: ours at $16\times$ against the three controls at $8\times$ on the new questions of R63; higher recall of short facts, at most 2 points less on retrieval (Table~\ref{tab:half}) & both \textbf{met} \\
R85 & confirmation & The same at the lower rate: ours at $8\times$ against the three controls at $4\times$ on the new questions of R63; at most 1 point less on short facts and 2 points on retrieval & short facts: \textbf{met}; retrieval: \textbf{met} on Llama, \textbf{not met} on Qwen \\
R86 & diagnosis & Where the KL on PassageCount comes from, the one task of R82 on which ours is not the lowest; the same examples (Appendix~\ref{app:tasks}) & no rule \\
\bottomrule
\end{tabular}}
\caption{Rounds on the groups, continued; notation as in Table~\ref{tab:history2}.}
\label{tab:history3}
\end{table*}

\paragraph{Rules that we lifted.} Three times a rule told us to stop, and we went on. (1) R23 was to end the development of our method if its main comparison failed. It failed, by 0.02 points on the task score. We went on and have treated its examples as development data since then. (2) R32 allowed no new variant before the submission deadline if it failed against KVzap. It failed on Qwen. After that, and after we had seen how much a perfect scorer could gain (R33), but before any result of R35 was read, we lifted this rule. Our scorer and the cuts with $f=\tfrac12$ were then developed on development data. (3) R53 allowed no second variant of its conflict if the first one missed its margin. It did, and we still used the same conflict for groups (R55 to R57). The verdicts of the three rounds stand as they are.

\paragraph{First and second use of the test data.} The data of R37 to R50 had not been used when the cuts were fixed. After R37, the examples of the main test were used again: all of them in R38, and a fixed subset of 420 in R40, R41, R43, R45 (except for the retrieval test) and R47. R50 reuses the 32 examples at 128K, and R54 those of R37, R39 and R45. These rounds are ablations and further checks of a method that no longer changed. The groups came later: they were developed on development data, but after the results of R37 to R50 were known. R58 to R60, R65, R68, R70, R71, R73, R74, R76, R79, R80 and R81 test them on the examples of these rounds, R79 also on the questions of R63, R84 and R85 only on those questions, and R71 and R72 use the 32 texts of R67 once more, so this evidence is weaker than that from a first use of the data. This is why we added R63, for which we drew new questions after the groups, their scorer and their mergers were final. R67, R78, R79, R82 and R83 use new texts as well.

\paragraph{Negative results.} \emph{Overlapping runs} (R34, cuts): letting a run also read the last half of the run before it raises KL by 24\% and lowers short-fact recall by 10 points. \emph{Moving budget between blocks} by demand changes KL by $-1.1$ to $+0.6\%$ in four variants, none significant (R35). \emph{Fixed budgets per layer}, which would allow layer-parallel compression, cost little with KVzap's scores (KL $+0.5\%$) but more with ours ($+3.5\%$, task score $-2.4$ points). \emph{Facts that a fixed border splits} do not lose more accuracy than others under the NCA-style layout (R34), so we make no claim about this mechanism. \emph{Unequal shares in R38}: our cuts lowered KL by 18.9\% on both models against runs of 16 tokens and by 8.8 and 2.9\% against runs of 32, but the shares of exact entries were 59--60 against 50\% and 78 against 75\%. R41 repeats the test at equal exact tokens and finds 6--8\%.

\paragraph{Execution.} Workers claimed examples through a shared directory, so each was computed once. After a driver error or lack of memory they were restarted with the same code, and unfinished examples were computed again. On one machine a process outside our control started copies of three of our scripts. We kept their output (7, 88 and 62 examples in R38, R41 and R43), since code, inputs and full-model outputs are identical; leaving out the 62 examples changes no KL difference by more than 0.3 points. During R58 we replaced our evaluation program by a faster one that computes the same formulas. The groups had been run with the old program, but most of the layouts that share their merger with the new one, so we ran the groups once more with the new program on the 420 and 240 examples of these comparisons. Their KL changed by $+0.2\%$ $[-0.9,+1.4]$ (Qwen) and $+0.6\%$ $[-1.1,+2.2]$ (Llama) on the main test and by $+0.1$ and $-1.1\%$ on the retrieval test, and no verdict depends on which rows are used. All layouts of Table~\ref{tab:newci} with our scorer were run with the new program. Most 128K examples ran under a wrapper that stores finished methods and restarts workers; on a shortened example it changed no value.

\section{More results for the pair-conflict cuts}
\label{app:cutsmore}
This section completes Appendix~\ref{app:cuts}, which defines the pair-conflict cuts and gives their main results. Everything here was run before we developed the groups, most of it on the main test when it was new. ``Our cuts'', ``our layout'' and ``our method'' always mean these cuts.

\subsection{Levels at $8\times$}
\begin{table}[t]
\centering\small
\fitcol{\begin{tabular}{lrrrrrr}
\toprule
 & Exact & KL & Agree & Score & Short & RULER \\
\midrule
\multicolumn{7}{l}{\textbf{Qwen3-8B}} \\
our cuts & 60 & 36.7 & 57.7 & 32.6 & 98.8 & 85.1 \\
our cuts, $f{=}\tfrac34$ & 78 & 37.2 & 56.8 & 32.8 & 98.9 & 83.6 \\
our cuts, KVzap's scores & 61 & 46.6 & 54.4 & 32.1 & 92.5 & -- \\
runs of 32, our scorer & 75 & 40.8 & 55.2 & 32.1 & 98.6 & 83.0 \\
\midrule
\multicolumn{7}{l}{\textbf{Llama-3.1-8B}} \\
our cuts & 59 & 28.9 & 59.0 & 36.6 & 99.4 & 81.2 \\
our cuts, $f{=}\tfrac34$ & 78 & 26.7 & 60.3 & 36.8 & 99.4 & 82.9 \\
our cuts, KVzap's scores & 57 & 34.4 & 55.7 & 36.8 & 97.2 & -- \\
runs of 32, our scorer & 75 & 27.5 & 59.4 & 36.6 & 99.3 & 82.5 \\
\bottomrule
\end{tabular}}
\caption{Our cuts on the 820 examples of the main test and the 240 of the retrieval test. Compare with Table~\ref{tab:main}. Exact: \% of the entries that are single tokens.}
\label{tab:cutmain}
\end{table}
Table~\ref{tab:cutmain} gives the levels behind the comparisons of Appendix~\ref{app:cuts}. On the retrieval test, the recall of our cuts is 2.7 to 14.8 points higher than that of each control of Table~\ref{tab:main}, and the rule for this test was met. Runs of 32 with our scorer keep more tokens exactly than our cuts. With $f=\tfrac34$ the KL of our cuts is lower than theirs on both models, by 8.8\% $[7.3,10.5]$ and 2.9\% $[1.6,4.2]$. We kept $f=\tfrac12$, which had been fixed on development data before the main test.

\subsection{The cuts alone, scorer and layout}
\label{app:cutsalone}
\begin{table}[t]
\centering\small
\fitcol{\begin{tabular}{lrrrrrr}
\toprule
 & \multicolumn{3}{c}{Qwen3-8B} & \multicolumn{3}{c}{Llama-3.1-8B} \\
Exact tokens & KL (\%) & Score & Short & KL (\%) & Score & Short \\
\midrule
none & $-21.2$ $[-24.5,-18.2]$ & $+0.5$ & $+7.8$* & $-10.8$ $[-13.5,-7.7]$ & $-0.4$ & $+3.7$* \\
KVzap's choice & $-11.6$ $[-15.5,-8.1]$ & $-0.1$ & $+2.9$* & $-0.3$ $[-3.5,+3.2]$ & $+0.7$ & $-0.5$ \\
\bottomrule
\end{tabular}}
\caption{An earlier round on other data: our cuts against DMC-style cuts with the same number of runs. Change of KL with 95\% intervals, and differences in task score and short-fact recall in points (* interval excludes zero). With KVzap's scores, each layout picks its own tokens.}
\label{tab:cutsearly}
\end{table}
\paragraph{The cuts alone.} In the comparison at equal exact tokens (Table~\ref{tab:cutsfull}), the exact share of both layouts agrees to 0.1 points. The task score of our cuts is 0.3--0.7 points higher on Qwen (not significant) and 0.9--2.0 points higher on Llama, significantly against the GraceKV-style and the DMC-style cuts; short-fact recall is level. The KL of equal-length runs is 2.4\% lower than that of GraceKV-style cuts on Qwen $[0.7,3.9]$ and level with it on Llama ($+0.7\%$ $[-0.9,+2.4]$). The second training seed changes the KL of our cuts by only $-0.3$ and $-0.5\%$. An earlier round compared our cuts and DMC-style cuts without exact tokens and with KVzap's choice of them (Table~\ref{tab:cutsearly}).

\begin{table}[t]
\centering\small
\fitcol{\begin{tabular}{llrrrrrr}
\toprule
 & & \multicolumn{3}{c}{Qwen3-8B} & \multicolumn{3}{c}{Llama-3.1-8B} \\
Layout & Scorer & Exact & KL & Short & Exact & KL & Short \\
\midrule
runs of 16 & KVzap & 50.6 & 62.9 & 82.7 & 50.4 & 55.5 & 82.9 \\
our cuts & KVzap & 61.9 & 48.0 & 94.6 & 56.7 & 38.1 & 97.3 \\
runs of 16 & ours & 50.2 & 46.2 & 97.8 & 50.4 & 36.1 & 98.4 \\
our cuts & ours & 60.6 & 36.5 & 98.8 & 59.2 & 29.3 & 99.4 \\
\bottomrule
\end{tabular}}
\caption{Two scorers crossed with two layouts on the same 420 examples per model. Every layout spends half of its budget on exact tokens. Exact: share of entries that are single tokens (\%). It is higher with our cuts, because some of their runs consist of one token.}
\label{tab:factorial}
\end{table}

\paragraph{Scorer and layout crossed.} In Table~\ref{tab:factorial}, our layout lowers KL by 24 and 31\% with KVzap's scores and by 21 and 19\% with ours (Qwen and Llama). Our scorer lowers it by 27 and 35\% on fixed runs and by 24 and 23\% on our cuts. Short-fact recall also rises in every case: with our layout by 12 and 14 points under KVzap's scores and by 0.9 points on both models under ours. The rule asked for all effects to be significant on both models and was met. The layouts hold the same number of entries but not of exact tokens, so this comparison measures whole layouts; Table~\ref{tab:cutsfull} measures the cuts alone. Each part helps less when the other is good, because both prevent the same damage: a good scorer takes the most-read tokens out of the runs, and a pair of tokens is harmless if one of them is hardly read.

\begin{table}[t]
\centering\small
\fitcol{\begin{tabular}{lrrrrrr}
\toprule
 & \multicolumn{3}{c}{Qwen3-8B} & \multicolumn{3}{c}{Llama-3.1-8B} \\
Variant & Exact & KL & Score & Exact & KL & Score \\
\midrule
our cuts & 60.6 & 36.5 & 34.5 & 59.2 & 29.3 & 39.8 \\
our cuts, $p{=}1$ & 50.5 & 43.2 & 32.8 & 50.5 & 34.8 & 36.9 \\
our cuts, $f{=}\tfrac34$ & 78.1 & 37.5 & 34.0 & 78.3 & 26.4 & 39.1 \\
DMC-style cuts, our scorer & 74.1 & 37.8 & 34.4 & 72.9 & 26.7 & 39.3 \\
\bottomrule
\end{tabular}}
\caption{Variants that choose their own number of exact tokens (420 examples per model).}
\label{tab:r45}
\end{table}

\paragraph{The factor $p$ is needed.} Without it ($p{=}1$ in Eq.~\ref{eq:cutconflict}) KL is higher (Table~\ref{tab:r45}); ours is lower by 15.4\% $[12.9,18.2]$ on Qwen and 15.7\% $[12.7,18.7]$ on Llama. The rule for this comparison was met. We could not show that both distances are needed: $\delta^K\delta^V$ has the best KL on development data, but its lead over $\delta^K+\delta^V$ ($-4.3\%$) is not significant.

\paragraph{Predicted reads instead of $p$.} Eq.~\eqref{eq:damage} suggests another weight: how strongly the two tokens will be read. We tested it for cuts on development data. The variant first takes out the exact tokens and then places the cuts by the conflict $\rho_i\rho_j\,\delta^K_{ij}\delta^V_{ij}$ between the remaining tokens, where $\rho=e^z$ is the read that our scorer predicts. With its own merger and the same share of exact entries, its KL is 4.4\% lower than ours on Qwen $[1.2,7.3]$ and 2.0\% lower on Llama $[-0.6,4.5]$; task scores and recall do not differ significantly. We had decided beforehand to change the method only for a gain of at least 6 and 8\%, so we did not. With cuts, predicted reads can thus take the place of the boundary predictor, but with little gain. For groups they do more: with predicted reads, groups have a clearly lower KL than cuts (\S\ref{sec:which}).

\paragraph{DMC-style cuts with their own number of exact tokens.} The DMC-style cuts leave more tokens alone in a run and so keep 73--74\% of their entries exact, against our 59--61\%. In this comparison our KL is 3.4\% lower on Qwen $[1.4,5.4]$ and 9.7\% higher on Llama $[7.1,12.5]$, with level task scores. Our variant with $f{=}\tfrac34$ keeps slightly more exact tokens than the DMC-style one and is level with it ($-0.8\%$ $[-4.7,+4.7]$ and $-1.2\%$ $[-3.5,+1.2]$); this last check was not planned. Compared with fixed runs under our scorer, the KL of DMC-style cuts is 9.4\% lower on Qwen $[4.4,15.9]$ and level on Llama ($-2.2\%$ $[-4.8,+0.3]$). Appendix~\ref{app:cutlong} repeats these comparisons at 128K tokens.

\paragraph{Share of exact tokens.} With $f=\tfrac14$ our KL is 9.7 and 7.4\% higher than with $f=\tfrac12$. With $f=\tfrac34$ it is level on Qwen ($+2.6\%$ $[-1.8,+8.8]$) and 10.0\% lower on Llama $[7.3,12.6]$. These numbers come from the 420 examples of Table~\ref{tab:r45}.

\begin{figure*}[t]
\centering
\includegraphics[width=\textwidth]{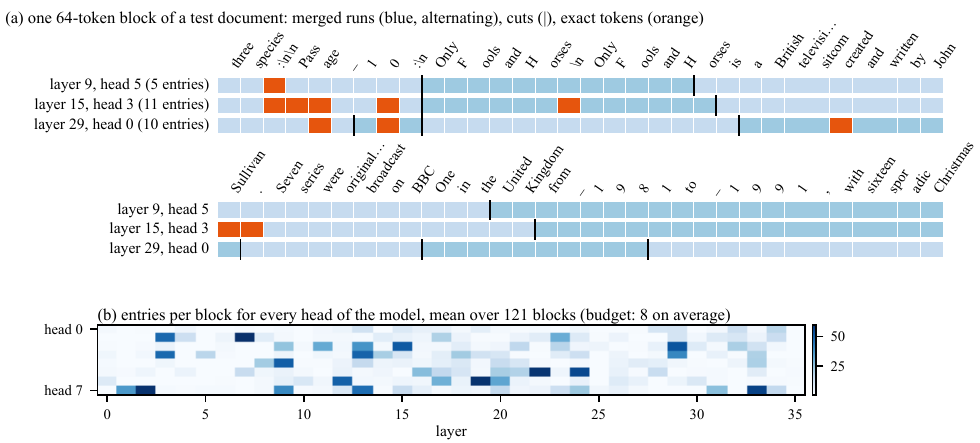}
\caption{A real layout of our cuts (HotpotQA document, Qwen3-8B, $8\times$). (a) One block as three heads store it. All three cut where the new passage begins (``Passage 10:'' / ``Only Fools and Horses''), but they receive different numbers of entries and keep different tokens. (b) Entries per block for all 288 heads. Some heads keep almost every token, many only one or two entries; the budget fixes the mean at 8.}
\label{fig:cuts}
\end{figure*}

\paragraph{What the layout looks like.} In the document of Figure~\ref{fig:cuts}, a head receives between 1.0 and 59.9 entries per block on average. Runs start right after a line break more often than elsewhere (9.2 against 4.7\%), but not more often at the start of a word than inside it (4.5 against 5.2\%). This describes one document and is not a tested claim.

\subsection{Longer texts}
\label{app:cutlong}
\begin{table}[t]
\centering\small
\fitcol{\begin{tabular}{lrrrcrrr}
\toprule
 & \multicolumn{3}{c}{Qwen3-8B} & & \multicolumn{3}{c}{Llama-3.1-8B} \\
\cmidrule{2-4}\cmidrule{6-8}
Text length & DMC & NCA & KVzap & & DMC & NCA & KVzap \\
\midrule
8K & $-39$ & $-35$ & $-71$ & & $-35$ & $-41$ & $-65$ \\
16K & $-42$ & $-39$ & $-74$ & & $-38$ & $-38$ & $-71$ \\
32K & $-34$ & $-27$ & $-71$ & & $-34$ & $-28$ & $-72$ \\
64K & & & & & $-33$ & $-59$ & $-87$ \\
128K & & & & & $-48$ & $-59$ & $-93$ \\
\bottomrule
\end{tabular}}
\caption{Change of KL (\%) of our cuts against the DMC-style, NCA-style and KVzap controls by text length. All intervals exclude zero. Scorer and mergers were trained on at most 4K tokens.}
\label{tab:cutslong}
\end{table}
\paragraph{Against the controls.} At every length the KL of our cuts is lower than that of each control (Table~\ref{tab:cutslong}). At 16K and 32K tokens the rule also asked for a task score whose interval stays above $-2$ points. The score is significantly higher in 5 of 12 comparisons and never significantly lower, but three intervals reach down to $-2.3$, so the rule was \emph{not} met. The rule at 64K and 128K asked for lower KL than each control and was met. Counted afterwards, KL at 64K is lower in 46 of 48 examples against the DMC-style control and in all 48 against the other two; at 128K it is lower in all 32 examples against each of the three.

\begin{table}[t]
\centering\small
\fitcol{\begin{tabular}{lrrrr}
\toprule
 & 8K & 32K & 64K & 128K \\
\midrule
our cuts vs.\ fixed runs & $+5.1$* & $-6.6$* & $-17.6$* & $-41.9$* \\
DMC-style cuts vs.\ fixed runs & $-2.2$\phantom{*} & $-7.9$\phantom{*} & -- & $-40.5$* \\
our cuts vs.\ DMC-style cuts & $+9.7$* & $+1.4$\phantom{*} & -- & $-2.4$* \\
\bottomrule
\end{tabular}}
\caption{Change of KL (\%) on Llama by text length when \emph{every} layout uses our scorer: negative means that the first layout is better, * that the interval excludes zero. Fixed runs are those of the NCA-style layout. DMC-style cuts were not run at 64K.}
\label{tab:layoutlong}
\end{table}

\paragraph{Runs have to follow the content.} Table~\ref{tab:layoutlong} compares the layouts when all use our scorer. Fixed runs fall behind as the text grows. The KL of our cuts is 5\% higher than theirs at 8K tokens, but 6.6\% lower at 32K $[0.5,14.8]$, 17.6\% lower at 64K $[13.7,21.0]$ and 41.9\% lower at 128K $[40.3,43.6]$. On the retrieval test, which has the task types of the longer texts, it was not lower at 5--8K tokens either (Table~\ref{tab:cutmain}), so the type of task does not explain the change. DMC-style cuts, which follow the content as well, lower KL by 40.5\% at 128K $[39.2,41.9]$, although they and the fixed runs keep about the same share of exact tokens (73 and 75\%). We did not predict this, and it rests on 32 examples of one model.

\paragraph{Against DMC-style cuts at 128K tokens.} We added this comparison after we had seen the other results on the same 32 examples, with a pass rule of its own (R50), which asked for lower KL of our layout and was met. Our KL is 2.4\% lower $[0.4,4.0]$ and our recall 8.1 points higher $[1.1,16.4]$; at 8K our KL was 9.7\% higher. The lead in KL is small and depends on the tasks. Our KL is lower in 25 of 32 examples but 3.6\% higher on HotpotQA, and if any one of the other three tasks is left out, the interval includes zero.

\paragraph{At 32K tokens on both models} (83 examples each) the KL of our cuts is 3.6\% $[0.5,7.5]$ (Qwen) and 6.6\% $[0.5,14.8]$ (Llama) lower than that of fixed runs; the rule was met. For DMC-style cuts the differences are $-2.0\%$ $[-4.7,+0.4]$ and $-7.9\%$ $[-17.0,+9.1]$, so their rule was \emph{not} met. Our cuts and DMC-style cuts are level ($-1.7\%$ $[-6.2,+1.7]$ and $+1.4\%$ $[-10.2,+9.8]$).

\subsection{Other rates}
\label{app:cutrate}
At $4\times$ on Qwen, the KL of our cuts is 36--70\% lower than that of the three controls and their task scores are 1--2 points higher (Table~\ref{tab:rate}). All methods recall 96--99.5\% of the short facts. The rule asked for significantly higher recall, which leaves no room here: the differences to the NCA-style layout and KVzap are $+0.3$ and $+0.4$ points. The rule was therefore \emph{not} met at this rate. At $16\times$ it was met on both models. KL is 31, 39 and 62\% (Qwen) and 29, 34 and 52\% (Llama) lower than for the DMC-style, NCA-style and KVzap controls. Recall is 91.8\% on Qwen against 28--37\%, and 95.7\% on Llama against 27--53\%.

\subsection{Reading only the top entries}
\label{app:topk}
\begin{table}[t]
\centering\small
\fitcol{\begin{tabular}{lrrrrrr}
\toprule
 & \multicolumn{3}{c}{Qwen3-8B} & \multicolumn{3}{c}{Llama-3.1-8B} \\
 & all & $k{=}256$ & $k{=}64$ & all & $k{=}256$ & $k{=}64$ \\
\midrule
Our cuts & 17.4 / 98.8 & 17.8 / 98.8 & 19.5 / 98.8 & 25.9 / 99.4 & 26.6 / 99.5 & 31.3 / 99.4 \\
DMC-style & 32.5 / 79.5 & 32.9 / 80.5 & 33.2 / 82.2 & 32.6 / 93.2 & 31.5 / 93.8 & 33.0 / 93.4 \\
NCA-style & 32.9 / 89.7 & 32.4 / 90.6 & 33.4 / 91.6 & 42.2 / 94.1 & 42.6 / 94.6 & 44.0 / 94.7 \\
\bottomrule
\end{tabular}}
\caption{KL$\times10^3$ / short-fact recall (\%) when each query head reads all entries or only its top $k$ (270 examples per model).}
\label{tab:topk}
\end{table}
Compressed sparse attention adds a second stage in which a query reads only some of the entries. Here we show our cuts; Appendix~\ref{app:topkg} has the same test for the groups. We simulate an ideal one: each query head reads the $k$ entries with the highest true attention scores, while the text is read and while the answer is generated (Table~\ref{tab:topk}; HotpotQA and short facts). Our KL is lower and our recall higher in seven of eight comparisons. The exception is the DMC-style control on Llama at $k=64$ (KL $-5.1\%$ $[-12.6,+3.6]$, recall $+6.0$). The rule required all eight and was not met. With 64 entries our KL rises by 12 and 21\%, that of the controls by at most 4\%, so a very small $k$ takes away part of our advantage.

\subsection{Merging or dropping the rest}
\label{app:cutsdrop}
With our cuts instead of dropping the tokens that are not kept (Appendix~\ref{app:drop}), KL is 59\% (Qwen) and 56\% (Llama) lower, short-fact recall 2.6 and 2.0 points higher, and the task score 0.6 (not significant) and 3.6 points higher. Recall on the retrieval test is 2.9 points higher on Qwen $[0.9,5.0]$ but 1.9 points lower on Llama $[-3.7,+0.0]$, where dropping reads the common words better. Our rule allowed at most 2 points of loss, including the interval, and was therefore \emph{not} met.

\subsection{Rounds R23 to R54}
\begin{table*}[!tp]
\centering\small
\fitwide{\begin{tabular}{p{1.3cm}p{1.9cm}p{8.6cm}p{6.0cm}}
\toprule
Round & Type & Question & Result \\
\midrule
R23 & confirmation & Our cuts without exact tokens against DMC-style cuts (Qwen3-8B with two seeds, Qwen3-1.7B, Llama) and against KVzap & KL and short facts better than with DMC-style cuts in all four runs; margin on the task score missed by 0.02 points (Qwen3-8B, first seed) and 1.5 (Llama): \textbf{not met}. KVzap: \textbf{not met} \\
--- & rule change & We went on although R23 told us to stop & see Appendix~\ref{app:history} \\
R24b & development & Is the product $\delta^K\delta^V$ needed, or does a sum or one factor suffice? & not shown \\
R25 & development & Merger trained with a conflict term & term has no effect: \textbf{not met}; retraining the merger lowers KL by 30\% for every layout and is kept \\
R26, R27 & development & Correction at read time; entries that store first-order moments & both stopped \\
R28 & confirmation & Our cuts against DMC-style cuts with retrained mergers, six models & KL $-13.8\%$ and short facts $+8.1$ over all models; condition on agreement per model \textbf{not met} \\
R29 & development & Exact tokens inside our cuts, merger not trained again & KL $-6.8\%$ at best, $-8\%$ required: \textbf{not met} \\
R30 & confirmation & Two tests in which no single token is important, our cuts against KVzap: who has signed a form; which of many votes is the most frequent & first \textbf{met}, second \textbf{not met} \\
R31 & development & Exact tokens chosen by KVzap's scores, now with a merger of their own (run in spite of R29) & KL $-10.1\%$: \textbf{met} \\
R32 & confirmation & The same against DMC-style and KVzap; next to these exact tokens, our cuts against DMC-style cuts & DMC-style: \textbf{met}; KVzap: \textbf{not met} on Qwen; cuts: \textbf{not met} on Llama \\
--- & rule change & We lifted our rule against new variants & see Appendix~\ref{app:history} \\
R33 & confirmation & The same against the NCA-style layout & \textbf{met}; with an oracle scorer KL would fall by 44\% \\
R34 & confirmation & Facts split by the border of a fixed run; the two tests of R30 against the NCA-style layout & \textbf{not met}, except for the first test \\
 & development & Overlapping runs & KL higher: \textbf{not met} \\
R35 & development & Budget moved between blocks; budget fixed per layer & moved: \textbf{not met}; fixed: \textbf{met}, but not with our scorer (R36) \\
R36 & development & Our own scorer; share $f$ of exact tokens & go, $f=\tfrac12$ (cuts) \\
\bottomrule
\end{tabular}}
\caption{Rounds R23 to R36, before the final form of our scorer. ``Met'' and ``not met'' refer to the pass rule that was fixed before the round.}
\label{tab:history}
\end{table*}

\begin{table*}[!tp]
\centering\small
\fitwide{\begin{tabular}{p{1.3cm}p{1.9cm}p{8.6cm}p{6.0cm}}
\toprule
Round & Type & Question & Result \\
\midrule
R37 & confirmation & Our cuts with our scorer against DMC-style, NCA-style and KVzap (Table~\ref{tab:mainci}) & \textbf{met}; against NCA-style with our scorer \textbf{not met} \\
R38 & confirmation & Our cuts against fixed runs at a nominally equal exact share, two pairs & \textbf{met}, but the shares turned out unequal; replaced by R41 \\
 & & How much KL changes when the text is shifted by a few tokens, the same two pairs & smaller with our cuts in one pair only: \textbf{not met} \\
R39 & confirmation & 16K and 32K tokens (Table~\ref{tab:cutslong}) & KL lower everywhere; margin on task scores missed in 3 of 12: \textbf{not met} \\
R40 & confirmation & $4\times$, $16\times$ and a second seed (Appendix~\ref{app:cutrate}) & $16\times$ and seed \textbf{met}; $4\times$ \textbf{not met} (no room in recall) \\
R41 & confirmation & Our cuts against equal-length and GraceKV-style cuts at the same exact tokens (Table~\ref{tab:cutsfull}); H2O- and SnapKV-style & \textbf{met} \\
R43 & confirmation & Scorer and layout crossed; Llama at $16\times$; reading only the top entries & first two \textbf{met}; top entries \textbf{not met} (7 of 8) \\
R45 & confirmation & RULER-style tasks; factor $p$; DMC-style cuts with their own exact tokens & first two \textbf{met}; DMC-style cuts \textbf{not met} \\
R46 & confirmation & 64K and 128K tokens on Llama; KVzip & KL lower at both lengths: \textbf{met}; KVzip without a pass rule \\
R47 & confirmation & Our cuts against DMC-style cuts at the same exact tokens, two seeds (Table~\ref{tab:cutsfull}) & better on Qwen, level on Llama: \textbf{not met} \\
R50 & confirmation & Our layout against DMC-style cuts with our scorer, Llama at 128K tokens (Table~\ref{tab:xlong}) & KL $-2.4\%$, recall $+8.1$ points: \textbf{met} \\
R52 & exploratory & Does the least possible damage predict the KL of a layout (Appendix~\ref{app:bound})? & hardly; the actual error of the merger does \\
R53 & development & Predicted reads instead of $p$ in the conflict & KL $-4.4$ and $-2.0\%$, less than required: \textbf{not met} \\
R54 & confirmation & Our scorer in every layout at 32K tokens; merging against dropping the rest (Appendix~\ref{app:drop}) & our cuts beat fixed runs: \textbf{met}; DMC-style cuts do: \textbf{not met}; merging beats dropping: \textbf{not met} (recall on Llama) \\
\bottomrule
\end{tabular}}
\caption{Rounds R37 to R54: pair-conflict cuts with our scorer; notation as in Table~\ref{tab:history}.}
\label{tab:historyb}
\end{table*}
Tables~\ref{tab:history} and~\ref{tab:historyb} list the rounds in which the pair-conflict cuts and our scorer were developed and tested. In R23 to R54, ``our cuts'' and ``our method'' are these cuts. Before R23, content-adaptive strides, learned boundaries and quotas per head had added little over DMC-style cuts, which led to the pair-conflict cuts. Appendix~\ref{app:history} describes the protocol.

\end{document}